\documentclass[a4paper,twoside]{article}

\usepackage{epsfig}
\usepackage{calc}
\usepackage{amssymb}
\usepackage{amstext}
\usepackage{amsmath}
\usepackage{amsthm}
\usepackage{multicol}
\usepackage{pslatex}
\usepackage{styles/scitepress/apalike}
\usepackage{algorithm2e}
\usepackage[bottom]{footmisc}
\usepackage[inline]{enumitem}
\usepackage{xcolor}
\usepackage{graphicx}
\usepackage{multirow}
\usepackage{booktabs,tabularx}
\usepackage{siunitx}

\IfFileExists{tables/numbers.tex}{
\providecommand{\pn}[3]{\ifcsname pn@#1@#2@#3\endcsname\csname pn@#1@#2@#3\endcsname\else\textcolor{red}{??}\fi}
\expandafter\def\csname pn@Ant@Dref@final\endcsname{5\,024}
\expandafter\def\csname pn@Ant@Dref@std\endcsname{471}
\expandafter\def\csname pn@Ant@Dref@weakest\endcsname{3\,930}
\expandafter\def\csname pn@Ant@Dref@best\endcsname{5\,457}
\expandafter\def\csname pn@Ant@Dref@at_small_time\endcsname{4\,439}
\expandafter\def\csname pn@Ant@Dref@final_1m\endcsname{4\,597}
\expandafter\def\csname pn@Ant@Dref@t_end\endcsname{3.79}
\expandafter\def\csname pn@Ant@Dref@at_dense_time\endcsname{5\,024}
\expandafter\def\csname pn@Ant@Dref@at_1h\endcsname{3\,264}
\expandafter\def\csname pn@Ant@Dref@at_2h\endcsname{4\,588}
\expandafter\def\csname pn@Ant@Dref@t_target\endcsname{3.58}
\expandafter\def\csname pn@Ant@Dref@speedup\endcsname{1.1}
\expandafter\def\csname pn@Ant@Dref@t_target95\endcsname{2.21}
\expandafter\def\csname pn@Ant@Dref@speedup95\endcsname{1.0}
\expandafter\def\csname pn@Ant@Dref@ms_update\endcsname{6.23}
\expandafter\def\csname pn@Ant@Dref@ms_step\endcsname{6.52}
\expandafter\def\csname pn@Ant@Dref@load_ratio\endcsname{2.1}
\expandafter\def\csname pn@Ant@Dref@steps_target\endcsname{1.89}
\expandafter\def\csname pn@Ant@Dref@eval_share\endcsname{4.3}
\expandafter\def\csname pn@Ant@Dref@env_share\endcsname{5.5}
\expandafter\def\csname pn@Ant@Dref@update_share\endcsname{90.2}
\expandafter\def\csname pn@Ant@Dref@masks_share\endcsname{0.0}
\expandafter\def\csname pn@Ant@Dref@pct\endcsname{+0}
\expandafter\def\csname pn@Ant@Dref@apct\endcsname{0}
\expandafter\def\csname pn@Ant@Dref@psmall\endcsname{0.650}
\expandafter\def\csname pn@Ant@Dsmall@final\endcsname{4\,699}
\expandafter\def\csname pn@Ant@Dsmall@std\endcsname{1\,134}
\expandafter\def\csname pn@Ant@Dsmall@weakest\endcsname{2\,327}
\expandafter\def\csname pn@Ant@Dsmall@best\endcsname{5\,450}
\expandafter\def\csname pn@Ant@Dsmall@at_small_time\endcsname{4\,699}
\expandafter\def\csname pn@Ant@Dsmall@final_1m\endcsname{4\,068}
\expandafter\def\csname pn@Ant@Dsmall@t_end\endcsname{1.71}
\expandafter\def\csname pn@Ant@Dsmall@at_dense_time\endcsname{4\,699}
\expandafter\def\csname pn@Ant@Dsmall@at_1h\endcsname{4\,354}
\expandafter\def\csname pn@Ant@Dsmall@at_2h\endcsname{4\,699}
\expandafter\def\csname pn@Ant@Dsmall@ms_update\endcsname{2.45}
\expandafter\def\csname pn@Ant@Dsmall@ms_step\endcsname{2.80}
\expandafter\def\csname pn@Ant@Dsmall@load_ratio\endcsname{1.9}
\expandafter\def\csname pn@Ant@Dsmall@eval_share\endcsname{9.2}
\expandafter\def\csname pn@Ant@Dsmall@env_share\endcsname{12.1}
\expandafter\def\csname pn@Ant@Dsmall@update_share\endcsname{78.6}
\expandafter\def\csname pn@Ant@Dsmall@masks_share\endcsname{0.0}
\expandafter\def\csname pn@Ant@Dsmall@pct\endcsname{$-$6}
\expandafter\def\csname pn@Ant@Dsmall@apct\endcsname{6}
\expandafter\def\csname pn@Ant@Dsmall@p\endcsname{0.473}
\expandafter\def\csname pn@Ant@Dsmall@pholm\endcsname{1.00}
\expandafter\def\csname pn@Ant@Dsmall@pholmrel\endcsname{=1.00}
\expandafter\def\csname pn@Ant@Cfast@final\endcsname{5\,363}
\expandafter\def\csname pn@Ant@Cfast@std\endcsname{356}
\expandafter\def\csname pn@Ant@Cfast@weakest\endcsname{4\,639}
\expandafter\def\csname pn@Ant@Cfast@best\endcsname{5\,769}
\expandafter\def\csname pn@Ant@Cfast@at_small_time\endcsname{4\,847}
\expandafter\def\csname pn@Ant@Cfast@final_1m\endcsname{4\,345}
\expandafter\def\csname pn@Ant@Cfast@t_end\endcsname{2.37}
\expandafter\def\csname pn@Ant@Cfast@at_dense_time\endcsname{5\,363}
\expandafter\def\csname pn@Ant@Cfast@at_1h\endcsname{4\,108}
\expandafter\def\csname pn@Ant@Cfast@at_2h\endcsname{5\,222}
\expandafter\def\csname pn@Ant@Cfast@t_target\endcsname{1.83}
\expandafter\def\csname pn@Ant@Cfast@speedup\endcsname{2.1}
\expandafter\def\csname pn@Ant@Cfast@t_target95\endcsname{1.52}
\expandafter\def\csname pn@Ant@Cfast@speedup95\endcsname{1.5}
\expandafter\def\csname pn@Ant@Cfast@ms_update\endcsname{3.24}
\expandafter\def\csname pn@Ant@Cfast@ms_step\endcsname{3.79}
\expandafter\def\csname pn@Ant@Cfast@steps_target\endcsname{1.55}
\expandafter\def\csname pn@Ant@Cfast@eval_share\endcsname{10.0}
\expandafter\def\csname pn@Ant@Cfast@env_share\endcsname{12.4}
\expandafter\def\csname pn@Ant@Cfast@update_share\endcsname{75.9}
\expandafter\def\csname pn@Ant@Cfast@masks_share\endcsname{1.7}
\expandafter\def\csname pn@Ant@Cfast@pct\endcsname{+7}
\expandafter\def\csname pn@Ant@Cfast@apct\endcsname{7}
\expandafter\def\csname pn@Ant@Cfast@psmall\endcsname{0.753}
\expandafter\def\csname pn@Ant@Cfast@p\endcsname{0.128}
\expandafter\def\csname pn@Ant@Cfast@pholm\endcsname{1.00}
\expandafter\def\csname pn@Ant@Cfast@pholmrel\endcsname{=1.00}
\expandafter\def\csname pn@Ant@Cmid@final\endcsname{5\,043}
\expandafter\def\csname pn@Ant@Cmid@std\endcsname{977}
\expandafter\def\csname pn@Ant@Cmid@weakest\endcsname{2\,844}
\expandafter\def\csname pn@Ant@Cmid@best\endcsname{5\,716}
\expandafter\def\csname pn@Ant@Cmid@at_small_time\endcsname{4\,946}
\expandafter\def\csname pn@Ant@Cmid@final_1m\endcsname{4\,542}
\expandafter\def\csname pn@Ant@Cmid@t_end\endcsname{1.90}
\expandafter\def\csname pn@Ant@Cmid@at_dense_time\endcsname{5\,043}
\expandafter\def\csname pn@Ant@Cmid@at_1h\endcsname{4\,603}
\expandafter\def\csname pn@Ant@Cmid@at_2h\endcsname{5\,043}
\expandafter\def\csname pn@Ant@Cmid@t_target\endcsname{1.83}
\expandafter\def\csname pn@Ant@Cmid@speedup\endcsname{2.1}
\expandafter\def\csname pn@Ant@Cmid@t_target95\endcsname{1.35}
\expandafter\def\csname pn@Ant@Cmid@speedup95\endcsname{1.6}
\expandafter\def\csname pn@Ant@Cmid@ms_update\endcsname{2.71}
\expandafter\def\csname pn@Ant@Cmid@ms_step\endcsname{3.11}
\expandafter\def\csname pn@Ant@Cmid@steps_target\endcsname{1.93}
\expandafter\def\csname pn@Ant@Cmid@eval_share\endcsname{9.9}
\expandafter\def\csname pn@Ant@Cmid@env_share\endcsname{11.8}
\expandafter\def\csname pn@Ant@Cmid@update_share\endcsname{77.4}
\expandafter\def\csname pn@Ant@Cmid@masks_share\endcsname{0.8}
\expandafter\def\csname pn@Ant@Cmid@pct\endcsname{+0}
\expandafter\def\csname pn@Ant@Cmid@apct\endcsname{0}
\expandafter\def\csname pn@Ant@Cmid@psmall\endcsname{0.657}
\expandafter\def\csname pn@Ant@Cmid@p\endcsname{0.960}
\expandafter\def\csname pn@Ant@Cmid@pholm\endcsname{1.00}
\expandafter\def\csname pn@Ant@Cmid@pholmrel\endcsname{=1.00}
\expandafter\def\csname pn@Ant@Cbig@final\endcsname{6\,153}
\expandafter\def\csname pn@Ant@Cbig@std\endcsname{248}
\expandafter\def\csname pn@Ant@Cbig@weakest\endcsname{5\,827}
\expandafter\def\csname pn@Ant@Cbig@best\endcsname{6\,524}
\expandafter\def\csname pn@Ant@Cbig@at_small_time\endcsname{4\,780}
\expandafter\def\csname pn@Ant@Cbig@final_1m\endcsname{5\,905}
\expandafter\def\csname pn@Ant@Cbig@t_end\endcsname{6.52}
\expandafter\def\csname pn@Ant@Cbig@at_dense_time\endcsname{5\,986}
\expandafter\def\csname pn@Ant@Cbig@at_1h\endcsname{2\,915}
\expandafter\def\csname pn@Ant@Cbig@at_2h\endcsname{5\,256}
\expandafter\def\csname pn@Ant@Cbig@t_target\endcsname{1.89}
\expandafter\def\csname pn@Ant@Cbig@speedup\endcsname{2.0}
\expandafter\def\csname pn@Ant@Cbig@t_target95\endcsname{1.69}
\expandafter\def\csname pn@Ant@Cbig@speedup95\endcsname{1.3}
\expandafter\def\csname pn@Ant@Cbig@ms_update\endcsname{10.94}
\expandafter\def\csname pn@Ant@Cbig@ms_step\endcsname{11.29}
\expandafter\def\csname pn@Ant@Cbig@steps_target\endcsname{0.59}
\expandafter\def\csname pn@Ant@Cbig@eval_share\endcsname{3.1}
\expandafter\def\csname pn@Ant@Cbig@env_share\endcsname{4.5}
\expandafter\def\csname pn@Ant@Cbig@update_share\endcsname{91.5}
\expandafter\def\csname pn@Ant@Cbig@masks_share\endcsname{0.8}
\expandafter\def\csname pn@Ant@Cbig@pct\endcsname{+22}
\expandafter\def\csname pn@Ant@Cbig@apct\endcsname{22}
\expandafter\def\csname pn@Ant@Cbig@psmall\endcsname{0.854}
\expandafter\def\csname pn@Ant@Cbig@p\endcsname{<0.001}
\expandafter\def\csname pn@Ant@Cbig@pholm\endcsname{<0.01}
\expandafter\def\csname pn@Ant@Cbig@pholmrel\endcsname{<0.01}
\expandafter\def\csname pn@HalfCheetah@Dref@final\endcsname{11\,314}
\expandafter\def\csname pn@HalfCheetah@Dref@std\endcsname{321}
\expandafter\def\csname pn@HalfCheetah@Dref@weakest\endcsname{10\,959}
\expandafter\def\csname pn@HalfCheetah@Dref@best\endcsname{11\,803}
\expandafter\def\csname pn@HalfCheetah@Dref@at_small_time\endcsname{8\,039}
\expandafter\def\csname pn@HalfCheetah@Dref@t_end\endcsname{1.52}
\expandafter\def\csname pn@HalfCheetah@Dref@at_dense_time\endcsname{11\,314}
\expandafter\def\csname pn@HalfCheetah@Dref@at_1h\endcsname{10\,107}
\expandafter\def\csname pn@HalfCheetah@Dref@at_2h\endcsname{11\,314}
\expandafter\def\csname pn@HalfCheetah@Dref@t_target95\endcsname{1.24}
\expandafter\def\csname pn@HalfCheetah@Dref@speedup95\endcsname{1.0}
\expandafter\def\csname pn@HalfCheetah@Dref@ms_update\endcsname{5.31}
\expandafter\def\csname pn@HalfCheetah@Dref@ms_step\endcsname{5.34}
\expandafter\def\csname pn@HalfCheetah@Dref@load_ratio\endcsname{2.5}
\expandafter\def\csname pn@HalfCheetah@Dref@eval_share\endcsname{2.2}
\expandafter\def\csname pn@HalfCheetah@Dref@env_share\endcsname{3.0}
\expandafter\def\csname pn@HalfCheetah@Dref@update_share\endcsname{94.8}
\expandafter\def\csname pn@HalfCheetah@Dref@masks_share\endcsname{0.0}
\expandafter\def\csname pn@HalfCheetah@Dref@pct\endcsname{+0}
\expandafter\def\csname pn@HalfCheetah@Dref@apct\endcsname{0}
\expandafter\def\csname pn@HalfCheetah@Dref@psmall\endcsname{<0.001}
\expandafter\def\csname pn@HalfCheetah@Dsmall@final\endcsname{10\,935}
\expandafter\def\csname pn@HalfCheetah@Dsmall@std\endcsname{448}
\expandafter\def\csname pn@HalfCheetah@Dsmall@weakest\endcsname{10\,302}
\expandafter\def\csname pn@HalfCheetah@Dsmall@best\endcsname{11\,713}
\expandafter\def\csname pn@HalfCheetah@Dsmall@at_small_time\endcsname{10\,935}
\expandafter\def\csname pn@HalfCheetah@Dsmall@t_end\endcsname{0.66}
\expandafter\def\csname pn@HalfCheetah@Dsmall@at_dense_time\endcsname{10\,935}
\expandafter\def\csname pn@HalfCheetah@Dsmall@at_1h\endcsname{10\,935}
\expandafter\def\csname pn@HalfCheetah@Dsmall@at_2h\endcsname{10\,935}
\expandafter\def\csname pn@HalfCheetah@Dsmall@t_target95\endcsname{0.62}
\expandafter\def\csname pn@HalfCheetah@Dsmall@speedup95\endcsname{2.0}
\expandafter\def\csname pn@HalfCheetah@Dsmall@ms_update\endcsname{2.14}
\expandafter\def\csname pn@HalfCheetah@Dsmall@ms_step\endcsname{2.24}
\expandafter\def\csname pn@HalfCheetah@Dsmall@load_ratio\endcsname{1.5}
\expandafter\def\csname pn@HalfCheetah@Dsmall@eval_share\endcsname{5.2}
\expandafter\def\csname pn@HalfCheetah@Dsmall@env_share\endcsname{6.7}
\expandafter\def\csname pn@HalfCheetah@Dsmall@update_share\endcsname{88.1}
\expandafter\def\csname pn@HalfCheetah@Dsmall@masks_share\endcsname{0.0}
\expandafter\def\csname pn@HalfCheetah@Dsmall@pct\endcsname{$-$3}
\expandafter\def\csname pn@HalfCheetah@Dsmall@apct\endcsname{3}
\expandafter\def\csname pn@HalfCheetah@Dsmall@p\endcsname{0.075}
\expandafter\def\csname pn@HalfCheetah@Dsmall@pholm\endcsname{0.97}
\expandafter\def\csname pn@HalfCheetah@Dsmall@pholmrel\endcsname{=0.97}
\expandafter\def\csname pn@HalfCheetah@Cfast@final\endcsname{6\,404}
\expandafter\def\csname pn@HalfCheetah@Cfast@std\endcsname{515}
\expandafter\def\csname pn@HalfCheetah@Cfast@weakest\endcsname{5\,318}
\expandafter\def\csname pn@HalfCheetah@Cfast@best\endcsname{7\,019}
\expandafter\def\csname pn@HalfCheetah@Cfast@at_small_time\endcsname{5\,777}
\expandafter\def\csname pn@HalfCheetah@Cfast@t_end\endcsname{0.92}
\expandafter\def\csname pn@HalfCheetah@Cfast@at_dense_time\endcsname{6\,404}
\expandafter\def\csname pn@HalfCheetah@Cfast@at_1h\endcsname{6\,404}
\expandafter\def\csname pn@HalfCheetah@Cfast@at_2h\endcsname{6\,404}
\expandafter\def\csname pn@HalfCheetah@Cfast@ms_update\endcsname{2.94}
\expandafter\def\csname pn@HalfCheetah@Cfast@ms_step\endcsname{3.16}
\expandafter\def\csname pn@HalfCheetah@Cfast@load_ratio\endcsname{4.9}
\expandafter\def\csname pn@HalfCheetah@Cfast@eval_share\endcsname{4.7}
\expandafter\def\csname pn@HalfCheetah@Cfast@env_share\endcsname{6.8}
\expandafter\def\csname pn@HalfCheetah@Cfast@update_share\endcsname{86.6}
\expandafter\def\csname pn@HalfCheetah@Cfast@masks_share\endcsname{1.9}
\expandafter\def\csname pn@HalfCheetah@Cfast@pct\endcsname{$-$43}
\expandafter\def\csname pn@HalfCheetah@Cfast@apct\endcsname{43}
\expandafter\def\csname pn@HalfCheetah@Cfast@psmall\endcsname{<0.001}
\expandafter\def\csname pn@HalfCheetah@Cfast@p\endcsname{<0.001}
\expandafter\def\csname pn@HalfCheetah@Cfast@pholm\endcsname{<0.01}
\expandafter\def\csname pn@HalfCheetah@Cfast@pholmrel\endcsname{<0.01}
\expandafter\def\csname pn@HalfCheetah@Cmid@final\endcsname{10\,308}
\expandafter\def\csname pn@HalfCheetah@Cmid@std\endcsname{965}
\expandafter\def\csname pn@HalfCheetah@Cmid@weakest\endcsname{8\,112}
\expandafter\def\csname pn@HalfCheetah@Cmid@best\endcsname{11\,318}
\expandafter\def\csname pn@HalfCheetah@Cmid@at_small_time\endcsname{10\,327}
\expandafter\def\csname pn@HalfCheetah@Cmid@t_end\endcsname{0.74}
\expandafter\def\csname pn@HalfCheetah@Cmid@at_dense_time\endcsname{10\,308}
\expandafter\def\csname pn@HalfCheetah@Cmid@at_1h\endcsname{10\,308}
\expandafter\def\csname pn@HalfCheetah@Cmid@at_2h\endcsname{10\,308}
\expandafter\def\csname pn@HalfCheetah@Cmid@ms_update\endcsname{2.36}
\expandafter\def\csname pn@HalfCheetah@Cmid@ms_step\endcsname{2.52}
\expandafter\def\csname pn@HalfCheetah@Cmid@load_ratio\endcsname{1.9}
\expandafter\def\csname pn@HalfCheetah@Cmid@eval_share\endcsname{5.6}
\expandafter\def\csname pn@HalfCheetah@Cmid@env_share\endcsname{7.1}
\expandafter\def\csname pn@HalfCheetah@Cmid@update_share\endcsname{86.3}
\expandafter\def\csname pn@HalfCheetah@Cmid@masks_share\endcsname{0.9}
\expandafter\def\csname pn@HalfCheetah@Cmid@pct\endcsname{$-$9}
\expandafter\def\csname pn@HalfCheetah@Cmid@apct\endcsname{9}
\expandafter\def\csname pn@HalfCheetah@Cmid@psmall\endcsname{0.012}
\expandafter\def\csname pn@HalfCheetah@Cmid@p\endcsname{0.022}
\expandafter\def\csname pn@HalfCheetah@Cmid@pholm\endcsname{0.35}
\expandafter\def\csname pn@HalfCheetah@Cmid@pholmrel\endcsname{=0.35}
\expandafter\def\csname pn@HalfCheetah@Cbig@final\endcsname{10\,359}
\expandafter\def\csname pn@HalfCheetah@Cbig@std\endcsname{328}
\expandafter\def\csname pn@HalfCheetah@Cbig@weakest\endcsname{9\,858}
\expandafter\def\csname pn@HalfCheetah@Cbig@best\endcsname{10\,814}
\expandafter\def\csname pn@HalfCheetah@Cbig@at_small_time\endcsname{4\,270}
\expandafter\def\csname pn@HalfCheetah@Cbig@t_end\endcsname{2.84}
\expandafter\def\csname pn@HalfCheetah@Cbig@at_dense_time\endcsname{7\,647}
\expandafter\def\csname pn@HalfCheetah@Cbig@at_1h\endcsname{5\,345}
\expandafter\def\csname pn@HalfCheetah@Cbig@at_2h\endcsname{9\,447}
\expandafter\def\csname pn@HalfCheetah@Cbig@ms_update\endcsname{9.96}
\expandafter\def\csname pn@HalfCheetah@Cbig@ms_step\endcsname{10.06}
\expandafter\def\csname pn@HalfCheetah@Cbig@load_ratio\endcsname{2.2}
\expandafter\def\csname pn@HalfCheetah@Cbig@eval_share\endcsname{1.6}
\expandafter\def\csname pn@HalfCheetah@Cbig@env_share\endcsname{2.6}
\expandafter\def\csname pn@HalfCheetah@Cbig@update_share\endcsname{94.9}
\expandafter\def\csname pn@HalfCheetah@Cbig@masks_share\endcsname{0.8}
\expandafter\def\csname pn@HalfCheetah@Cbig@pct\endcsname{$-$8}
\expandafter\def\csname pn@HalfCheetah@Cbig@apct\endcsname{8}
\expandafter\def\csname pn@HalfCheetah@Cbig@psmall\endcsname{<0.001}
\expandafter\def\csname pn@HalfCheetah@Cbig@p\endcsname{<0.001}
\expandafter\def\csname pn@HalfCheetah@Cbig@pholm\endcsname{<0.01}
\expandafter\def\csname pn@HalfCheetah@Cbig@pholmrel\endcsname{<0.01}
\expandafter\def\csname pn@Hopper@Dref@final\endcsname{3\,246}
\expandafter\def\csname pn@Hopper@Dref@std\endcsname{292}
\expandafter\def\csname pn@Hopper@Dref@weakest\endcsname{2\,875}
\expandafter\def\csname pn@Hopper@Dref@best\endcsname{3\,584}
\expandafter\def\csname pn@Hopper@Dref@at_small_time\endcsname{2\,756}
\expandafter\def\csname pn@Hopper@Dref@t_end\endcsname{1.53}
\expandafter\def\csname pn@Hopper@Dref@at_dense_time\endcsname{3\,246}
\expandafter\def\csname pn@Hopper@Dref@at_1h\endcsname{2\,952}
\expandafter\def\csname pn@Hopper@Dref@at_2h\endcsname{3\,246}
\expandafter\def\csname pn@Hopper@Dref@t_target\endcsname{1.53}
\expandafter\def\csname pn@Hopper@Dref@speedup\endcsname{1.0}
\expandafter\def\csname pn@Hopper@Dref@t_target95\endcsname{1.38}
\expandafter\def\csname pn@Hopper@Dref@speedup95\endcsname{1.0}
\expandafter\def\csname pn@Hopper@Dref@ms_update\endcsname{5.25}
\expandafter\def\csname pn@Hopper@Dref@ms_step\endcsname{5.35}
\expandafter\def\csname pn@Hopper@Dref@load_ratio\endcsname{1.9}
\expandafter\def\csname pn@Hopper@Dref@steps_target\endcsname{1.00}
\expandafter\def\csname pn@Hopper@Dref@eval_share\endcsname{2.6}
\expandafter\def\csname pn@Hopper@Dref@env_share\endcsname{4.2}
\expandafter\def\csname pn@Hopper@Dref@update_share\endcsname{93.2}
\expandafter\def\csname pn@Hopper@Dref@masks_share\endcsname{0.0}
\expandafter\def\csname pn@Hopper@Dref@pct\endcsname{+0}
\expandafter\def\csname pn@Hopper@Dref@apct\endcsname{0}
\expandafter\def\csname pn@Hopper@Dref@psmall\endcsname{0.045}
\expandafter\def\csname pn@Hopper@Dsmall@final\endcsname{3\,173}
\expandafter\def\csname pn@Hopper@Dsmall@std\endcsname{288}
\expandafter\def\csname pn@Hopper@Dsmall@weakest\endcsname{2\,732}
\expandafter\def\csname pn@Hopper@Dsmall@best\endcsname{3\,593}
\expandafter\def\csname pn@Hopper@Dsmall@at_small_time\endcsname{3\,173}
\expandafter\def\csname pn@Hopper@Dsmall@t_end\endcsname{0.68}
\expandafter\def\csname pn@Hopper@Dsmall@at_dense_time\endcsname{3\,173}
\expandafter\def\csname pn@Hopper@Dsmall@at_1h\endcsname{3\,173}
\expandafter\def\csname pn@Hopper@Dsmall@at_2h\endcsname{3\,173}
\expandafter\def\csname pn@Hopper@Dsmall@t_target\endcsname{0.52}
\expandafter\def\csname pn@Hopper@Dsmall@speedup\endcsname{3.0}
\expandafter\def\csname pn@Hopper@Dsmall@t_target95\endcsname{0.47}
\expandafter\def\csname pn@Hopper@Dsmall@speedup95\endcsname{2.9}
\expandafter\def\csname pn@Hopper@Dsmall@ms_update\endcsname{2.13}
\expandafter\def\csname pn@Hopper@Dsmall@ms_step\endcsname{2.31}
\expandafter\def\csname pn@Hopper@Dsmall@load_ratio\endcsname{1.6}
\expandafter\def\csname pn@Hopper@Dsmall@steps_target\endcsname{0.77}
\expandafter\def\csname pn@Hopper@Dsmall@eval_share\endcsname{5.6}
\expandafter\def\csname pn@Hopper@Dsmall@env_share\endcsname{9.3}
\expandafter\def\csname pn@Hopper@Dsmall@update_share\endcsname{85.0}
\expandafter\def\csname pn@Hopper@Dsmall@masks_share\endcsname{0.0}
\expandafter\def\csname pn@Hopper@Dsmall@pct\endcsname{$-$2}
\expandafter\def\csname pn@Hopper@Dsmall@apct\endcsname{2}
\expandafter\def\csname pn@Hopper@Dsmall@p\endcsname{0.622}
\expandafter\def\csname pn@Hopper@Dsmall@pholm\endcsname{1.00}
\expandafter\def\csname pn@Hopper@Dsmall@pholmrel\endcsname{=1.00}
\expandafter\def\csname pn@Hopper@Cfast@final\endcsname{1\,729}
\expandafter\def\csname pn@Hopper@Cfast@std\endcsname{532}
\expandafter\def\csname pn@Hopper@Cfast@weakest\endcsname{844}
\expandafter\def\csname pn@Hopper@Cfast@best\endcsname{2\,442}
\expandafter\def\csname pn@Hopper@Cfast@at_small_time\endcsname{1\,028}
\expandafter\def\csname pn@Hopper@Cfast@t_end\endcsname{0.91}
\expandafter\def\csname pn@Hopper@Cfast@at_dense_time\endcsname{1\,729}
\expandafter\def\csname pn@Hopper@Cfast@at_1h\endcsname{1\,729}
\expandafter\def\csname pn@Hopper@Cfast@at_2h\endcsname{1\,729}
\expandafter\def\csname pn@Hopper@Cfast@ms_update\endcsname{2.91}
\expandafter\def\csname pn@Hopper@Cfast@ms_step\endcsname{3.19}
\expandafter\def\csname pn@Hopper@Cfast@load_ratio\endcsname{3.4}
\expandafter\def\csname pn@Hopper@Cfast@eval_share\endcsname{2.9}
\expandafter\def\csname pn@Hopper@Cfast@env_share\endcsname{8.8}
\expandafter\def\csname pn@Hopper@Cfast@update_share\endcsname{86.4}
\expandafter\def\csname pn@Hopper@Cfast@masks_share\endcsname{1.9}
\expandafter\def\csname pn@Hopper@Cfast@pct\endcsname{$-$47}
\expandafter\def\csname pn@Hopper@Cfast@apct\endcsname{47}
\expandafter\def\csname pn@Hopper@Cfast@psmall\endcsname{<0.001}
\expandafter\def\csname pn@Hopper@Cfast@p\endcsname{<0.001}
\expandafter\def\csname pn@Hopper@Cfast@pholm\endcsname{<0.01}
\expandafter\def\csname pn@Hopper@Cfast@pholmrel\endcsname{<0.01}
\expandafter\def\csname pn@Hopper@Cmid@final\endcsname{2\,702}
\expandafter\def\csname pn@Hopper@Cmid@std\endcsname{504}
\expandafter\def\csname pn@Hopper@Cmid@weakest\endcsname{1\,831}
\expandafter\def\csname pn@Hopper@Cmid@best\endcsname{3\,057}
\expandafter\def\csname pn@Hopper@Cmid@at_small_time\endcsname{2\,510}
\expandafter\def\csname pn@Hopper@Cmid@t_end\endcsname{0.74}
\expandafter\def\csname pn@Hopper@Cmid@at_dense_time\endcsname{2\,702}
\expandafter\def\csname pn@Hopper@Cmid@at_1h\endcsname{2\,702}
\expandafter\def\csname pn@Hopper@Cmid@at_2h\endcsname{2\,702}
\expandafter\def\csname pn@Hopper@Cmid@ms_update\endcsname{2.34}
\expandafter\def\csname pn@Hopper@Cmid@ms_step\endcsname{2.57}
\expandafter\def\csname pn@Hopper@Cmid@load_ratio\endcsname{1.8}
\expandafter\def\csname pn@Hopper@Cmid@eval_share\endcsname{4.0}
\expandafter\def\csname pn@Hopper@Cmid@env_share\endcsname{9.8}
\expandafter\def\csname pn@Hopper@Cmid@update_share\endcsname{85.3}
\expandafter\def\csname pn@Hopper@Cmid@masks_share\endcsname{0.9}
\expandafter\def\csname pn@Hopper@Cmid@pct\endcsname{$-$17}
\expandafter\def\csname pn@Hopper@Cmid@apct\endcsname{17}
\expandafter\def\csname pn@Hopper@Cmid@psmall\endcsname{0.007}
\expandafter\def\csname pn@Hopper@Cmid@p\endcsname{0.023}
\expandafter\def\csname pn@Hopper@Cmid@pholm\endcsname{0.35}
\expandafter\def\csname pn@Hopper@Cmid@pholmrel\endcsname{=0.35}
\expandafter\def\csname pn@Hopper@Cbig@final\endcsname{2\,536}
\expandafter\def\csname pn@Hopper@Cbig@std\endcsname{259}
\expandafter\def\csname pn@Hopper@Cbig@weakest\endcsname{2\,170}
\expandafter\def\csname pn@Hopper@Cbig@best\endcsname{2\,848}
\expandafter\def\csname pn@Hopper@Cbig@at_small_time\endcsname{434}
\expandafter\def\csname pn@Hopper@Cbig@t_end\endcsname{2.84}
\expandafter\def\csname pn@Hopper@Cbig@at_dense_time\endcsname{1\,374}
\expandafter\def\csname pn@Hopper@Cbig@at_1h\endcsname{664}
\expandafter\def\csname pn@Hopper@Cbig@at_2h\endcsname{1\,982}
\expandafter\def\csname pn@Hopper@Cbig@ms_update\endcsname{9.92}
\expandafter\def\csname pn@Hopper@Cbig@ms_step\endcsname{10.11}
\expandafter\def\csname pn@Hopper@Cbig@load_ratio\endcsname{2.2}
\expandafter\def\csname pn@Hopper@Cbig@eval_share\endcsname{1.3}
\expandafter\def\csname pn@Hopper@Cbig@env_share\endcsname{3.4}
\expandafter\def\csname pn@Hopper@Cbig@update_share\endcsname{94.5}
\expandafter\def\csname pn@Hopper@Cbig@masks_share\endcsname{0.8}
\expandafter\def\csname pn@Hopper@Cbig@pct\endcsname{$-$22}
\expandafter\def\csname pn@Hopper@Cbig@apct\endcsname{22}
\expandafter\def\csname pn@Hopper@Cbig@psmall\endcsname{<0.001}
\expandafter\def\csname pn@Hopper@Cbig@p\endcsname{<0.001}
\expandafter\def\csname pn@Hopper@Cbig@pholm\endcsname{<0.01}
\expandafter\def\csname pn@Hopper@Cbig@pholmrel\endcsname{<0.01}
\expandafter\def\csname pn@Walker2d@Dref@final\endcsname{4\,296}
\expandafter\def\csname pn@Walker2d@Dref@std\endcsname{556}
\expandafter\def\csname pn@Walker2d@Dref@weakest\endcsname{3\,118}
\expandafter\def\csname pn@Walker2d@Dref@best\endcsname{4\,928}
\expandafter\def\csname pn@Walker2d@Dref@at_small_time\endcsname{2\,016}
\expandafter\def\csname pn@Walker2d@Dref@t_end\endcsname{1.57}
\expandafter\def\csname pn@Walker2d@Dref@at_dense_time\endcsname{4\,296}
\expandafter\def\csname pn@Walker2d@Dref@at_1h\endcsname{3\,537}
\expandafter\def\csname pn@Walker2d@Dref@at_2h\endcsname{4\,296}
\expandafter\def\csname pn@Walker2d@Dref@t_target\endcsname{1.56}
\expandafter\def\csname pn@Walker2d@Dref@speedup\endcsname{1.0}
\expandafter\def\csname pn@Walker2d@Dref@t_target95\endcsname{1.40}
\expandafter\def\csname pn@Walker2d@Dref@speedup95\endcsname{1.0}
\expandafter\def\csname pn@Walker2d@Dref@ms_update\endcsname{5.41}
\expandafter\def\csname pn@Walker2d@Dref@ms_step\endcsname{5.53}
\expandafter\def\csname pn@Walker2d@Dref@load_ratio\endcsname{2.2}
\expandafter\def\csname pn@Walker2d@Dref@steps_target\endcsname{0.99}
\expandafter\def\csname pn@Walker2d@Dref@eval_share\endcsname{2.4}
\expandafter\def\csname pn@Walker2d@Dref@env_share\endcsname{4.4}
\expandafter\def\csname pn@Walker2d@Dref@update_share\endcsname{93.2}
\expandafter\def\csname pn@Walker2d@Dref@masks_share\endcsname{0.0}
\expandafter\def\csname pn@Walker2d@Dref@pct\endcsname{+0}
\expandafter\def\csname pn@Walker2d@Dref@apct\endcsname{0}
\expandafter\def\csname pn@Walker2d@Dref@psmall\endcsname{<0.001}
\expandafter\def\csname pn@Walker2d@Dsmall@final\endcsname{3\,999}
\expandafter\def\csname pn@Walker2d@Dsmall@std\endcsname{417}
\expandafter\def\csname pn@Walker2d@Dsmall@weakest\endcsname{3\,591}
\expandafter\def\csname pn@Walker2d@Dsmall@best\endcsname{4\,741}
\expandafter\def\csname pn@Walker2d@Dsmall@at_small_time\endcsname{3\,999}
\expandafter\def\csname pn@Walker2d@Dsmall@t_end\endcsname{0.68}
\expandafter\def\csname pn@Walker2d@Dsmall@at_dense_time\endcsname{3\,999}
\expandafter\def\csname pn@Walker2d@Dsmall@at_1h\endcsname{3\,999}
\expandafter\def\csname pn@Walker2d@Dsmall@at_2h\endcsname{3\,999}
\expandafter\def\csname pn@Walker2d@Dsmall@ms_update\endcsname{2.13}
\expandafter\def\csname pn@Walker2d@Dsmall@ms_step\endcsname{2.32}
\expandafter\def\csname pn@Walker2d@Dsmall@load_ratio\endcsname{1.4}
\expandafter\def\csname pn@Walker2d@Dsmall@eval_share\endcsname{5.0}
\expandafter\def\csname pn@Walker2d@Dsmall@env_share\endcsname{9.9}
\expandafter\def\csname pn@Walker2d@Dsmall@update_share\endcsname{85.1}
\expandafter\def\csname pn@Walker2d@Dsmall@masks_share\endcsname{0.0}
\expandafter\def\csname pn@Walker2d@Dsmall@pct\endcsname{$-$7}
\expandafter\def\csname pn@Walker2d@Dsmall@apct\endcsname{7}
\expandafter\def\csname pn@Walker2d@Dsmall@p\endcsname{0.248}
\expandafter\def\csname pn@Walker2d@Dsmall@pholm\endcsname{1.00}
\expandafter\def\csname pn@Walker2d@Dsmall@pholmrel\endcsname{=1.00}
\expandafter\def\csname pn@Walker2d@Cfast@final\endcsname{3\,308}
\expandafter\def\csname pn@Walker2d@Cfast@std\endcsname{611}
\expandafter\def\csname pn@Walker2d@Cfast@weakest\endcsname{2\,377}
\expandafter\def\csname pn@Walker2d@Cfast@best\endcsname{4\,179}
\expandafter\def\csname pn@Walker2d@Cfast@at_small_time\endcsname{1\,395}
\expandafter\def\csname pn@Walker2d@Cfast@t_end\endcsname{0.95}
\expandafter\def\csname pn@Walker2d@Cfast@at_dense_time\endcsname{3\,308}
\expandafter\def\csname pn@Walker2d@Cfast@at_1h\endcsname{3\,308}
\expandafter\def\csname pn@Walker2d@Cfast@at_2h\endcsname{3\,308}
\expandafter\def\csname pn@Walker2d@Cfast@ms_update\endcsname{3.03}
\expandafter\def\csname pn@Walker2d@Cfast@ms_step\endcsname{3.33}
\expandafter\def\csname pn@Walker2d@Cfast@load_ratio\endcsname{5.2}
\expandafter\def\csname pn@Walker2d@Cfast@eval_share\endcsname{2.9}
\expandafter\def\csname pn@Walker2d@Cfast@env_share\endcsname{9.0}
\expandafter\def\csname pn@Walker2d@Cfast@update_share\endcsname{86.1}
\expandafter\def\csname pn@Walker2d@Cfast@masks_share\endcsname{1.9}
\expandafter\def\csname pn@Walker2d@Cfast@pct\endcsname{$-$23}
\expandafter\def\csname pn@Walker2d@Cfast@apct\endcsname{23}
\expandafter\def\csname pn@Walker2d@Cfast@psmall\endcsname{<0.001}
\expandafter\def\csname pn@Walker2d@Cfast@p\endcsname{0.005}
\expandafter\def\csname pn@Walker2d@Cfast@pholm\endcsname{0.09}
\expandafter\def\csname pn@Walker2d@Cfast@pholmrel\endcsname{=0.09}
\expandafter\def\csname pn@Walker2d@Cmid@final\endcsname{4\,285}
\expandafter\def\csname pn@Walker2d@Cmid@std\endcsname{571}
\expandafter\def\csname pn@Walker2d@Cmid@weakest\endcsname{3\,372}
\expandafter\def\csname pn@Walker2d@Cmid@best\endcsname{5\,025}
\expandafter\def\csname pn@Walker2d@Cmid@at_small_time\endcsname{4\,177}
\expandafter\def\csname pn@Walker2d@Cmid@t_end\endcsname{0.75}
\expandafter\def\csname pn@Walker2d@Cmid@at_dense_time\endcsname{4\,285}
\expandafter\def\csname pn@Walker2d@Cmid@at_1h\endcsname{4\,285}
\expandafter\def\csname pn@Walker2d@Cmid@at_2h\endcsname{4\,285}
\expandafter\def\csname pn@Walker2d@Cmid@t_target95\endcsname{0.63}
\expandafter\def\csname pn@Walker2d@Cmid@speedup95\endcsname{2.2}
\expandafter\def\csname pn@Walker2d@Cmid@ms_update\endcsname{2.34}
\expandafter\def\csname pn@Walker2d@Cmid@ms_step\endcsname{2.57}
\expandafter\def\csname pn@Walker2d@Cmid@load_ratio\endcsname{1.9}
\expandafter\def\csname pn@Walker2d@Cmid@eval_share\endcsname{4.6}
\expandafter\def\csname pn@Walker2d@Cmid@env_share\endcsname{10.0}
\expandafter\def\csname pn@Walker2d@Cmid@update_share\endcsname{84.5}
\expandafter\def\csname pn@Walker2d@Cmid@masks_share\endcsname{0.9}
\expandafter\def\csname pn@Walker2d@Cmid@pct\endcsname{$-$0}
\expandafter\def\csname pn@Walker2d@Cmid@apct\endcsname{0}
\expandafter\def\csname pn@Walker2d@Cmid@psmall\endcsname{0.432}
\expandafter\def\csname pn@Walker2d@Cmid@p\endcsname{0.968}
\expandafter\def\csname pn@Walker2d@Cmid@pholm\endcsname{1.00}
\expandafter\def\csname pn@Walker2d@Cmid@pholmrel\endcsname{=1.00}
\expandafter\def\csname pn@Walker2d@Cbig@final\endcsname{4\,555}
\expandafter\def\csname pn@Walker2d@Cbig@std\endcsname{550}
\expandafter\def\csname pn@Walker2d@Cbig@weakest\endcsname{3\,716}
\expandafter\def\csname pn@Walker2d@Cbig@best\endcsname{5\,295}
\expandafter\def\csname pn@Walker2d@Cbig@at_small_time\endcsname{390}
\expandafter\def\csname pn@Walker2d@Cbig@t_end\endcsname{2.88}
\expandafter\def\csname pn@Walker2d@Cbig@at_dense_time\endcsname{3\,037}
\expandafter\def\csname pn@Walker2d@Cbig@at_1h\endcsname{618}
\expandafter\def\csname pn@Walker2d@Cbig@at_2h\endcsname{4\,034}
\expandafter\def\csname pn@Walker2d@Cbig@t_target\endcsname{2.46}
\expandafter\def\csname pn@Walker2d@Cbig@speedup\endcsname{0.6}
\expandafter\def\csname pn@Walker2d@Cbig@t_target95\endcsname{2.05}
\expandafter\def\csname pn@Walker2d@Cbig@speedup95\endcsname{0.7}
\expandafter\def\csname pn@Walker2d@Cbig@ms_update\endcsname{9.99}
\expandafter\def\csname pn@Walker2d@Cbig@ms_step\endcsname{10.19}
\expandafter\def\csname pn@Walker2d@Cbig@load_ratio\endcsname{2.6}
\expandafter\def\csname pn@Walker2d@Cbig@steps_target\endcsname{0.86}
\expandafter\def\csname pn@Walker2d@Cbig@eval_share\endcsname{1.6}
\expandafter\def\csname pn@Walker2d@Cbig@env_share\endcsname{3.5}
\expandafter\def\csname pn@Walker2d@Cbig@update_share\endcsname{94.1}
\expandafter\def\csname pn@Walker2d@Cbig@masks_share\endcsname{0.8}
\expandafter\def\csname pn@Walker2d@Cbig@pct\endcsname{+6}
\expandafter\def\csname pn@Walker2d@Cbig@apct\endcsname{6}
\expandafter\def\csname pn@Walker2d@Cbig@psmall\endcsname{<0.001}
\expandafter\def\csname pn@Walker2d@Cbig@p\endcsname{0.366}
\expandafter\def\csname pn@Walker2d@Cbig@pholm\endcsname{1.00}
\expandafter\def\csname pn@Walker2d@Cbig@pholmrel\endcsname{=1.00}
\expandafter\def\csname pn@Swimmer@Dref@final\endcsname{87}
\expandafter\def\csname pn@Swimmer@Dref@std\endcsname{34}
\expandafter\def\csname pn@Swimmer@Dref@weakest\endcsname{51}
\expandafter\def\csname pn@Swimmer@Dref@best\endcsname{149}
\expandafter\def\csname pn@Swimmer@Dref@at_small_time\endcsname{45}
\expandafter\def\csname pn@Swimmer@Dref@t_end\endcsname{1.53}
\expandafter\def\csname pn@Swimmer@Dref@at_dense_time\endcsname{87}
\expandafter\def\csname pn@Swimmer@Dref@at_1h\endcsname{65}
\expandafter\def\csname pn@Swimmer@Dref@at_2h\endcsname{87}
\expandafter\def\csname pn@Swimmer@Dref@t_target95\endcsname{1.39}
\expandafter\def\csname pn@Swimmer@Dref@speedup95\endcsname{1.0}
\expandafter\def\csname pn@Swimmer@Dref@ms_update\endcsname{5.27}
\expandafter\def\csname pn@Swimmer@Dref@ms_step\endcsname{5.34}
\expandafter\def\csname pn@Swimmer@Dref@load_ratio\endcsname{1.9}
\expandafter\def\csname pn@Swimmer@Dref@eval_share\endcsname{2.9}
\expandafter\def\csname pn@Swimmer@Dref@env_share\endcsname{3.6}
\expandafter\def\csname pn@Swimmer@Dref@update_share\endcsname{93.6}
\expandafter\def\csname pn@Swimmer@Dref@masks_share\endcsname{0.0}
\expandafter\def\csname pn@Swimmer@Dref@pct\endcsname{+0}
\expandafter\def\csname pn@Swimmer@Dref@apct\endcsname{0}
\expandafter\def\csname pn@Swimmer@Dref@psmall\endcsname{0.459}
\expandafter\def\csname pn@Swimmer@Dsmall@final\endcsname{50}
\expandafter\def\csname pn@Swimmer@Dsmall@std\endcsname{4}
\expandafter\def\csname pn@Swimmer@Dsmall@weakest\endcsname{47}
\expandafter\def\csname pn@Swimmer@Dsmall@best\endcsname{60}
\expandafter\def\csname pn@Swimmer@Dsmall@at_small_time\endcsname{50}
\expandafter\def\csname pn@Swimmer@Dsmall@t_end\endcsname{0.67}
\expandafter\def\csname pn@Swimmer@Dsmall@at_dense_time\endcsname{50}
\expandafter\def\csname pn@Swimmer@Dsmall@at_1h\endcsname{50}
\expandafter\def\csname pn@Swimmer@Dsmall@at_2h\endcsname{50}
\expandafter\def\csname pn@Swimmer@Dsmall@ms_update\endcsname{2.12}
\expandafter\def\csname pn@Swimmer@Dsmall@ms_step\endcsname{2.26}
\expandafter\def\csname pn@Swimmer@Dsmall@load_ratio\endcsname{1.6}
\expandafter\def\csname pn@Swimmer@Dsmall@eval_share\endcsname{6.5}
\expandafter\def\csname pn@Swimmer@Dsmall@env_share\endcsname{8.0}
\expandafter\def\csname pn@Swimmer@Dsmall@update_share\endcsname{85.5}
\expandafter\def\csname pn@Swimmer@Dsmall@masks_share\endcsname{0.0}
\expandafter\def\csname pn@Swimmer@Dsmall@pct\endcsname{$-$43}
\expandafter\def\csname pn@Swimmer@Dsmall@apct\endcsname{43}
\expandafter\def\csname pn@Swimmer@Dsmall@p\endcsname{0.017}
\expandafter\def\csname pn@Swimmer@Dsmall@pholm\endcsname{0.29}
\expandafter\def\csname pn@Swimmer@Dsmall@pholmrel\endcsname{=0.29}
\expandafter\def\csname pn@Swimmer@Cfast@final\endcsname{43}
\expandafter\def\csname pn@Swimmer@Cfast@std\endcsname{16}
\expandafter\def\csname pn@Swimmer@Cfast@weakest\endcsname{30}
\expandafter\def\csname pn@Swimmer@Cfast@best\endcsname{80}
\expandafter\def\csname pn@Swimmer@Cfast@at_small_time\endcsname{33}
\expandafter\def\csname pn@Swimmer@Cfast@t_end\endcsname{0.92}
\expandafter\def\csname pn@Swimmer@Cfast@at_dense_time\endcsname{43}
\expandafter\def\csname pn@Swimmer@Cfast@at_1h\endcsname{43}
\expandafter\def\csname pn@Swimmer@Cfast@at_2h\endcsname{43}
\expandafter\def\csname pn@Swimmer@Cfast@ms_update\endcsname{2.89}
\expandafter\def\csname pn@Swimmer@Cfast@ms_step\endcsname{3.12}
\expandafter\def\csname pn@Swimmer@Cfast@load_ratio\endcsname{3.9}
\expandafter\def\csname pn@Swimmer@Cfast@eval_share\endcsname{5.7}
\expandafter\def\csname pn@Swimmer@Cfast@env_share\endcsname{7.3}
\expandafter\def\csname pn@Swimmer@Cfast@update_share\endcsname{85.1}
\expandafter\def\csname pn@Swimmer@Cfast@masks_share\endcsname{1.9}
\expandafter\def\csname pn@Swimmer@Cfast@pct\endcsname{$-$51}
\expandafter\def\csname pn@Swimmer@Cfast@apct\endcsname{51}
\expandafter\def\csname pn@Swimmer@Cfast@psmall\endcsname{<0.001}
\expandafter\def\csname pn@Swimmer@Cfast@p\endcsname{0.008}
\expandafter\def\csname pn@Swimmer@Cfast@pholm\endcsname{0.14}
\expandafter\def\csname pn@Swimmer@Cfast@pholmrel\endcsname{=0.14}
\expandafter\def\csname pn@Swimmer@Cmid@final\endcsname{153}
\expandafter\def\csname pn@Swimmer@Cmid@std\endcsname{97}
\expandafter\def\csname pn@Swimmer@Cmid@weakest\endcsname{80}
\expandafter\def\csname pn@Swimmer@Cmid@best\endcsname{331}
\expandafter\def\csname pn@Swimmer@Cmid@at_small_time\endcsname{154}
\expandafter\def\csname pn@Swimmer@Cmid@t_end\endcsname{0.75}
\expandafter\def\csname pn@Swimmer@Cmid@at_dense_time\endcsname{153}
\expandafter\def\csname pn@Swimmer@Cmid@at_1h\endcsname{153}
\expandafter\def\csname pn@Swimmer@Cmid@at_2h\endcsname{153}
\expandafter\def\csname pn@Swimmer@Cmid@t_target\endcsname{0.44}
\expandafter\def\csname pn@Swimmer@Cmid@speedup\endcsname{3.5}
\expandafter\def\csname pn@Swimmer@Cmid@t_target95\endcsname{0.42}
\expandafter\def\csname pn@Swimmer@Cmid@speedup95\endcsname{3.3}
\expandafter\def\csname pn@Swimmer@Cmid@ms_update\endcsname{2.32}
\expandafter\def\csname pn@Swimmer@Cmid@ms_step\endcsname{2.51}
\expandafter\def\csname pn@Swimmer@Cmid@load_ratio\endcsname{1.5}
\expandafter\def\csname pn@Swimmer@Cmid@steps_target\endcsname{0.60}
\expandafter\def\csname pn@Swimmer@Cmid@eval_share\endcsname{6.9}
\expandafter\def\csname pn@Swimmer@Cmid@env_share\endcsname{8.2}
\expandafter\def\csname pn@Swimmer@Cmid@update_share\endcsname{84.0}
\expandafter\def\csname pn@Swimmer@Cmid@masks_share\endcsname{0.9}
\expandafter\def\csname pn@Swimmer@Cmid@pct\endcsname{+76}
\expandafter\def\csname pn@Swimmer@Cmid@apct\endcsname{76}
\expandafter\def\csname pn@Swimmer@Cmid@psmall\endcsname{0.027}
\expandafter\def\csname pn@Swimmer@Cmid@p\endcsname{0.104}
\expandafter\def\csname pn@Swimmer@Cmid@pholm\endcsname{1.00}
\expandafter\def\csname pn@Swimmer@Cmid@pholmrel\endcsname{=1.00}
\expandafter\def\csname pn@Swimmer@Cbig@final\endcsname{54}
\expandafter\def\csname pn@Swimmer@Cbig@std\endcsname{12}
\expandafter\def\csname pn@Swimmer@Cbig@weakest\endcsname{40}
\expandafter\def\csname pn@Swimmer@Cbig@best\endcsname{73}
\expandafter\def\csname pn@Swimmer@Cbig@at_small_time\endcsname{20}
\expandafter\def\csname pn@Swimmer@Cbig@t_end\endcsname{3.20}
\expandafter\def\csname pn@Swimmer@Cbig@at_dense_time\endcsname{37}
\expandafter\def\csname pn@Swimmer@Cbig@at_1h\endcsname{32}
\expandafter\def\csname pn@Swimmer@Cbig@at_2h\endcsname{41}
\expandafter\def\csname pn@Swimmer@Cbig@ms_update\endcsname{11.22}
\expandafter\def\csname pn@Swimmer@Cbig@ms_step\endcsname{11.33}
\expandafter\def\csname pn@Swimmer@Cbig@load_ratio\endcsname{2.3}
\expandafter\def\csname pn@Swimmer@Cbig@eval_share\endcsname{1.8}
\expandafter\def\csname pn@Swimmer@Cbig@env_share\endcsname{2.6}
\expandafter\def\csname pn@Swimmer@Cbig@update_share\endcsname{94.9}
\expandafter\def\csname pn@Swimmer@Cbig@masks_share\endcsname{0.8}
\expandafter\def\csname pn@Swimmer@Cbig@pct\endcsname{$-$38}
\expandafter\def\csname pn@Swimmer@Cbig@apct\endcsname{38}
\expandafter\def\csname pn@Swimmer@Cbig@psmall\endcsname{<0.001}
\expandafter\def\csname pn@Swimmer@Cbig@p\endcsname{0.030}
\expandafter\def\csname pn@Swimmer@Cbig@pholm\endcsname{0.43}
\expandafter\def\csname pn@Swimmer@Cbig@pholmrel\endcsname{=0.43}
\expandafter\def\csname pn@Humanoid@Dref@final\endcsname{4\,765}
\expandafter\def\csname pn@Humanoid@Dref@std\endcsname{491}
\expandafter\def\csname pn@Humanoid@Dref@weakest\endcsname{3\,999}
\expandafter\def\csname pn@Humanoid@Dref@best\endcsname{5\,523}
\expandafter\def\csname pn@Humanoid@Dref@at_small_time\endcsname{3\,594}
\expandafter\def\csname pn@Humanoid@Dref@t_end\endcsname{2.79}
\expandafter\def\csname pn@Humanoid@Dref@at_dense_time\endcsname{4\,765}
\expandafter\def\csname pn@Humanoid@Dref@at_1h\endcsname{2\,610}
\expandafter\def\csname pn@Humanoid@Dref@at_2h\endcsname{4\,518}
\expandafter\def\csname pn@Humanoid@Dref@t_target\endcsname{2.41}
\expandafter\def\csname pn@Humanoid@Dref@speedup\endcsname{1.2}
\expandafter\def\csname pn@Humanoid@Dref@t_target95\endcsname{2.06}
\expandafter\def\csname pn@Humanoid@Dref@speedup95\endcsname{1.0}
\expandafter\def\csname pn@Humanoid@Dref@ms_update\endcsname{9.32}
\expandafter\def\csname pn@Humanoid@Dref@ms_step\endcsname{9.70}
\expandafter\def\csname pn@Humanoid@Dref@load_ratio\endcsname{2.1}
\expandafter\def\csname pn@Humanoid@Dref@steps_target\endcsname{0.87}
\expandafter\def\csname pn@Humanoid@Dref@eval_share\endcsname{3.5}
\expandafter\def\csname pn@Humanoid@Dref@env_share\endcsname{6.1}
\expandafter\def\csname pn@Humanoid@Dref@update_share\endcsname{90.5}
\expandafter\def\csname pn@Humanoid@Dref@masks_share\endcsname{0.0}
\expandafter\def\csname pn@Humanoid@Dref@pct\endcsname{+0}
\expandafter\def\csname pn@Humanoid@Dref@apct\endcsname{0}
\expandafter\def\csname pn@Humanoid@Dref@psmall\endcsname{0.002}
\expandafter\def\csname pn@Humanoid@Dsmall@final\endcsname{4\,397}
\expandafter\def\csname pn@Humanoid@Dsmall@std\endcsname{250}
\expandafter\def\csname pn@Humanoid@Dsmall@weakest\endcsname{4\,068}
\expandafter\def\csname pn@Humanoid@Dsmall@best\endcsname{4\,853}
\expandafter\def\csname pn@Humanoid@Dsmall@at_small_time\endcsname{4\,397}
\expandafter\def\csname pn@Humanoid@Dsmall@t_end\endcsname{1.17}
\expandafter\def\csname pn@Humanoid@Dsmall@at_dense_time\endcsname{4\,397}
\expandafter\def\csname pn@Humanoid@Dsmall@at_1h\endcsname{4\,116}
\expandafter\def\csname pn@Humanoid@Dsmall@at_2h\endcsname{4\,397}
\expandafter\def\csname pn@Humanoid@Dsmall@t_target95\endcsname{1.11}
\expandafter\def\csname pn@Humanoid@Dsmall@speedup95\endcsname{1.9}
\expandafter\def\csname pn@Humanoid@Dsmall@ms_update\endcsname{3.39}
\expandafter\def\csname pn@Humanoid@Dsmall@ms_step\endcsname{3.92}
\expandafter\def\csname pn@Humanoid@Dsmall@load_ratio\endcsname{2.4}
\expandafter\def\csname pn@Humanoid@Dsmall@eval_share\endcsname{7.0}
\expandafter\def\csname pn@Humanoid@Dsmall@env_share\endcsname{14.7}
\expandafter\def\csname pn@Humanoid@Dsmall@update_share\endcsname{78.3}
\expandafter\def\csname pn@Humanoid@Dsmall@masks_share\endcsname{0.0}
\expandafter\def\csname pn@Humanoid@Dsmall@pct\endcsname{$-$8}
\expandafter\def\csname pn@Humanoid@Dsmall@apct\endcsname{8}
\expandafter\def\csname pn@Humanoid@Dsmall@p\endcsname{0.087}
\expandafter\def\csname pn@Humanoid@Dsmall@pholm\endcsname{1.00}
\expandafter\def\csname pn@Humanoid@Dsmall@pholmrel\endcsname{=1.00}
\expandafter\def\csname pn@Humanoid@Cfast@final\endcsname{4\,286}
\expandafter\def\csname pn@Humanoid@Cfast@std\endcsname{1\,698}
\expandafter\def\csname pn@Humanoid@Cfast@weakest\endcsname{113}
\expandafter\def\csname pn@Humanoid@Cfast@best\endcsname{5\,144}
\expandafter\def\csname pn@Humanoid@Cfast@at_small_time\endcsname{3\,979}
\expandafter\def\csname pn@Humanoid@Cfast@t_end\endcsname{1.51}
\expandafter\def\csname pn@Humanoid@Cfast@at_dense_time\endcsname{4\,286}
\expandafter\def\csname pn@Humanoid@Cfast@at_1h\endcsname{3\,378}
\expandafter\def\csname pn@Humanoid@Cfast@at_2h\endcsname{4\,286}
\expandafter\def\csname pn@Humanoid@Cfast@ms_update\endcsname{4.40}
\expandafter\def\csname pn@Humanoid@Cfast@ms_step\endcsname{5.15}
\expandafter\def\csname pn@Humanoid@Cfast@load_ratio\endcsname{3.4}
\expandafter\def\csname pn@Humanoid@Cfast@final_wo_stuck\endcsname{4\,882}
\expandafter\def\csname pn@Humanoid@Cfast@std_wo_stuck\endcsname{215}
\expandafter\def\csname pn@Humanoid@Cfast@eval_share\endcsname{4.9}
\expandafter\def\csname pn@Humanoid@Cfast@env_share\endcsname{14.0}
\expandafter\def\csname pn@Humanoid@Cfast@update_share\endcsname{79.2}
\expandafter\def\csname pn@Humanoid@Cfast@masks_share\endcsname{1.8}
\expandafter\def\csname pn@Humanoid@Cfast@pct\endcsname{$-$10}
\expandafter\def\csname pn@Humanoid@Cfast@apct\endcsname{10}
\expandafter\def\csname pn@Humanoid@Cfast@psmall\endcsname{0.496}
\expandafter\def\csname pn@Humanoid@Cfast@p\endcsname{0.465}
\expandafter\def\csname pn@Humanoid@Cfast@pholm\endcsname{1.00}
\expandafter\def\csname pn@Humanoid@Cfast@pholmrel\endcsname{=1.00}
\expandafter\def\csname pn@Humanoid@Cmid@final\endcsname{4\,753}
\expandafter\def\csname pn@Humanoid@Cmid@std\endcsname{259}
\expandafter\def\csname pn@Humanoid@Cmid@weakest\endcsname{4\,354}
\expandafter\def\csname pn@Humanoid@Cmid@best\endcsname{5\,017}
\expandafter\def\csname pn@Humanoid@Cmid@at_small_time\endcsname{4\,644}
\expandafter\def\csname pn@Humanoid@Cmid@t_end\endcsname{1.29}
\expandafter\def\csname pn@Humanoid@Cmid@at_dense_time\endcsname{4\,753}
\expandafter\def\csname pn@Humanoid@Cmid@at_1h\endcsname{4\,450}
\expandafter\def\csname pn@Humanoid@Cmid@at_2h\endcsname{4\,753}
\expandafter\def\csname pn@Humanoid@Cmid@t_target95\endcsname{1.04}
\expandafter\def\csname pn@Humanoid@Cmid@speedup95\endcsname{2.0}
\expandafter\def\csname pn@Humanoid@Cmid@ms_update\endcsname{3.66}
\expandafter\def\csname pn@Humanoid@Cmid@ms_step\endcsname{4.27}
\expandafter\def\csname pn@Humanoid@Cmid@load_ratio\endcsname{2.6}
\expandafter\def\csname pn@Humanoid@Cmid@eval_share\endcsname{8.2}
\expandafter\def\csname pn@Humanoid@Cmid@env_share\endcsname{14.1}
\expandafter\def\csname pn@Humanoid@Cmid@update_share\endcsname{76.7}
\expandafter\def\csname pn@Humanoid@Cmid@masks_share\endcsname{1.0}
\expandafter\def\csname pn@Humanoid@Cmid@pct\endcsname{$-$0}
\expandafter\def\csname pn@Humanoid@Cmid@apct\endcsname{0}
\expandafter\def\csname pn@Humanoid@Cmid@psmall\endcsname{0.088}
\expandafter\def\csname pn@Humanoid@Cmid@p\endcsname{0.951}
\expandafter\def\csname pn@Humanoid@Cmid@pholm\endcsname{1.00}
\expandafter\def\csname pn@Humanoid@Cmid@pholmrel\endcsname{=1.00}
\expandafter\def\csname pn@Humanoid@Cbig@final\endcsname{5\,062}
\expandafter\def\csname pn@Humanoid@Cbig@std\endcsname{181}
\expandafter\def\csname pn@Humanoid@Cbig@weakest\endcsname{4\,682}
\expandafter\def\csname pn@Humanoid@Cbig@best\endcsname{5\,289}
\expandafter\def\csname pn@Humanoid@Cbig@at_small_time\endcsname{821}
\expandafter\def\csname pn@Humanoid@Cbig@t_end\endcsname{4.18}
\expandafter\def\csname pn@Humanoid@Cbig@at_dense_time\endcsname{4\,791}
\expandafter\def\csname pn@Humanoid@Cbig@at_1h\endcsname{531}
\expandafter\def\csname pn@Humanoid@Cbig@at_2h\endcsname{4\,638}
\expandafter\def\csname pn@Humanoid@Cbig@t_target\endcsname{2.72}
\expandafter\def\csname pn@Humanoid@Cbig@speedup\endcsname{1.0}
\expandafter\def\csname pn@Humanoid@Cbig@t_target95\endcsname{1.86}
\expandafter\def\csname pn@Humanoid@Cbig@speedup95\endcsname{1.1}
\expandafter\def\csname pn@Humanoid@Cbig@ms_update\endcsname{14.06}
\expandafter\def\csname pn@Humanoid@Cbig@ms_step\endcsname{14.67}
\expandafter\def\csname pn@Humanoid@Cbig@load_ratio\endcsname{3.1}
\expandafter\def\csname pn@Humanoid@Cbig@steps_target\endcsname{0.66}
\expandafter\def\csname pn@Humanoid@Cbig@eval_share\endcsname{2.5}
\expandafter\def\csname pn@Humanoid@Cbig@env_share\endcsname{5.5}
\expandafter\def\csname pn@Humanoid@Cbig@update_share\endcsname{91.1}
\expandafter\def\csname pn@Humanoid@Cbig@masks_share\endcsname{0.8}
\expandafter\def\csname pn@Humanoid@Cbig@pct\endcsname{+6}
\expandafter\def\csname pn@Humanoid@Cbig@apct\endcsname{6}
\expandafter\def\csname pn@Humanoid@Cbig@psmall\endcsname{<0.001}
\expandafter\def\csname pn@Humanoid@Cbig@p\endcsname{0.143}
\expandafter\def\csname pn@Humanoid@Cbig@pholm\endcsname{1.00}
\expandafter\def\csname pn@Humanoid@Cbig@pholmrel\endcsname{=1.00}
\expandafter\def\csname pn@Ant_all@Dref@final\endcsname{5\,024}
\expandafter\def\csname pn@Ant_all@Dref@std\endcsname{471}
\expandafter\def\csname pn@Ant_all@Dref@weakest\endcsname{3\,930}
\expandafter\def\csname pn@Ant_all@Dref@best\endcsname{5\,457}
\expandafter\def\csname pn@Ant_all@Dref@final_1m\endcsname{4\,597}
\expandafter\def\csname pn@Ant_all@Dref@t_end\endcsname{3.79}
\expandafter\def\csname pn@Ant_all@Dref@at_dense_time\endcsname{5\,024}
\expandafter\def\csname pn@Ant_all@Dref@at_1h\endcsname{3\,264}
\expandafter\def\csname pn@Ant_all@Dref@at_2h\endcsname{4\,588}
\expandafter\def\csname pn@Ant_all@Dref@t_target\endcsname{3.58}
\expandafter\def\csname pn@Ant_all@Dref@speedup\endcsname{1.1}
\expandafter\def\csname pn@Ant_all@Dref@t_target95\endcsname{2.21}
\expandafter\def\csname pn@Ant_all@Dref@speedup95\endcsname{1.0}
\expandafter\def\csname pn@Ant_all@Dref@ms_update\endcsname{6.23}
\expandafter\def\csname pn@Ant_all@Dref@ms_step\endcsname{6.52}
\expandafter\def\csname pn@Ant_all@Dref@load_ratio\endcsname{2.1}
\expandafter\def\csname pn@Ant_all@Dref@steps_target\endcsname{1.89}
\expandafter\def\csname pn@Ant_all@Dref@eval_share\endcsname{4.3}
\expandafter\def\csname pn@Ant_all@Dref@env_share\endcsname{5.5}
\expandafter\def\csname pn@Ant_all@Dref@update_share\endcsname{90.2}
\expandafter\def\csname pn@Ant_all@Dref@masks_share\endcsname{0.0}
\expandafter\def\csname pn@Ant_all@Dref@pct\endcsname{+0}
\expandafter\def\csname pn@Ant_all@Dref@apct\endcsname{0}
\expandafter\def\csname pn@Ant_all@Dsmall@final\endcsname{4\,699}
\expandafter\def\csname pn@Ant_all@Dsmall@std\endcsname{1\,134}
\expandafter\def\csname pn@Ant_all@Dsmall@weakest\endcsname{2\,327}
\expandafter\def\csname pn@Ant_all@Dsmall@best\endcsname{5\,450}
\expandafter\def\csname pn@Ant_all@Dsmall@final_1m\endcsname{4\,068}
\expandafter\def\csname pn@Ant_all@Dsmall@t_end\endcsname{1.71}
\expandafter\def\csname pn@Ant_all@Dsmall@at_dense_time\endcsname{4\,699}
\expandafter\def\csname pn@Ant_all@Dsmall@at_1h\endcsname{4\,354}
\expandafter\def\csname pn@Ant_all@Dsmall@at_2h\endcsname{4\,699}
\expandafter\def\csname pn@Ant_all@Dsmall@ms_update\endcsname{2.45}
\expandafter\def\csname pn@Ant_all@Dsmall@ms_step\endcsname{2.80}
\expandafter\def\csname pn@Ant_all@Dsmall@load_ratio\endcsname{1.9}
\expandafter\def\csname pn@Ant_all@Dsmall@eval_share\endcsname{9.2}
\expandafter\def\csname pn@Ant_all@Dsmall@env_share\endcsname{12.1}
\expandafter\def\csname pn@Ant_all@Dsmall@update_share\endcsname{78.6}
\expandafter\def\csname pn@Ant_all@Dsmall@masks_share\endcsname{0.0}
\expandafter\def\csname pn@Ant_all@Dsmall@pct\endcsname{$-$6}
\expandafter\def\csname pn@Ant_all@Dsmall@apct\endcsname{6}
\expandafter\def\csname pn@Ant_all@Cfast@final\endcsname{5\,363}
\expandafter\def\csname pn@Ant_all@Cfast@std\endcsname{356}
\expandafter\def\csname pn@Ant_all@Cfast@weakest\endcsname{4\,639}
\expandafter\def\csname pn@Ant_all@Cfast@best\endcsname{5\,769}
\expandafter\def\csname pn@Ant_all@Cfast@final_1m\endcsname{4\,345}
\expandafter\def\csname pn@Ant_all@Cfast@t_end\endcsname{2.37}
\expandafter\def\csname pn@Ant_all@Cfast@at_dense_time\endcsname{5\,363}
\expandafter\def\csname pn@Ant_all@Cfast@at_1h\endcsname{4\,108}
\expandafter\def\csname pn@Ant_all@Cfast@at_2h\endcsname{5\,222}
\expandafter\def\csname pn@Ant_all@Cfast@t_target\endcsname{1.83}
\expandafter\def\csname pn@Ant_all@Cfast@speedup\endcsname{2.1}
\expandafter\def\csname pn@Ant_all@Cfast@t_target95\endcsname{1.52}
\expandafter\def\csname pn@Ant_all@Cfast@speedup95\endcsname{1.5}
\expandafter\def\csname pn@Ant_all@Cfast@ms_update\endcsname{3.24}
\expandafter\def\csname pn@Ant_all@Cfast@ms_step\endcsname{3.79}
\expandafter\def\csname pn@Ant_all@Cfast@steps_target\endcsname{1.55}
\expandafter\def\csname pn@Ant_all@Cfast@eval_share\endcsname{10.0}
\expandafter\def\csname pn@Ant_all@Cfast@env_share\endcsname{12.4}
\expandafter\def\csname pn@Ant_all@Cfast@update_share\endcsname{75.9}
\expandafter\def\csname pn@Ant_all@Cfast@masks_share\endcsname{1.7}
\expandafter\def\csname pn@Ant_all@Cfast@pct\endcsname{+7}
\expandafter\def\csname pn@Ant_all@Cfast@apct\endcsname{7}
\expandafter\def\csname pn@Ant_all@Cmid@final\endcsname{5\,043}
\expandafter\def\csname pn@Ant_all@Cmid@std\endcsname{977}
\expandafter\def\csname pn@Ant_all@Cmid@weakest\endcsname{2\,844}
\expandafter\def\csname pn@Ant_all@Cmid@best\endcsname{5\,716}
\expandafter\def\csname pn@Ant_all@Cmid@final_1m\endcsname{4\,542}
\expandafter\def\csname pn@Ant_all@Cmid@t_end\endcsname{1.90}
\expandafter\def\csname pn@Ant_all@Cmid@at_dense_time\endcsname{5\,043}
\expandafter\def\csname pn@Ant_all@Cmid@at_1h\endcsname{4\,603}
\expandafter\def\csname pn@Ant_all@Cmid@at_2h\endcsname{5\,043}
\expandafter\def\csname pn@Ant_all@Cmid@t_target\endcsname{1.83}
\expandafter\def\csname pn@Ant_all@Cmid@speedup\endcsname{2.1}
\expandafter\def\csname pn@Ant_all@Cmid@t_target95\endcsname{1.35}
\expandafter\def\csname pn@Ant_all@Cmid@speedup95\endcsname{1.6}
\expandafter\def\csname pn@Ant_all@Cmid@ms_update\endcsname{2.71}
\expandafter\def\csname pn@Ant_all@Cmid@ms_step\endcsname{3.11}
\expandafter\def\csname pn@Ant_all@Cmid@steps_target\endcsname{1.93}
\expandafter\def\csname pn@Ant_all@Cmid@eval_share\endcsname{9.9}
\expandafter\def\csname pn@Ant_all@Cmid@env_share\endcsname{11.8}
\expandafter\def\csname pn@Ant_all@Cmid@update_share\endcsname{77.4}
\expandafter\def\csname pn@Ant_all@Cmid@masks_share\endcsname{0.8}
\expandafter\def\csname pn@Ant_all@Cmid@pct\endcsname{+0}
\expandafter\def\csname pn@Ant_all@Cmid@apct\endcsname{0}
\expandafter\def\csname pn@Ant_all@Cbig@final\endcsname{6\,153}
\expandafter\def\csname pn@Ant_all@Cbig@std\endcsname{248}
\expandafter\def\csname pn@Ant_all@Cbig@weakest\endcsname{5\,827}
\expandafter\def\csname pn@Ant_all@Cbig@best\endcsname{6\,524}
\expandafter\def\csname pn@Ant_all@Cbig@final_1m\endcsname{5\,905}
\expandafter\def\csname pn@Ant_all@Cbig@t_end\endcsname{6.52}
\expandafter\def\csname pn@Ant_all@Cbig@at_dense_time\endcsname{5\,986}
\expandafter\def\csname pn@Ant_all@Cbig@at_1h\endcsname{2\,915}
\expandafter\def\csname pn@Ant_all@Cbig@at_2h\endcsname{5\,256}
\expandafter\def\csname pn@Ant_all@Cbig@t_target\endcsname{1.89}
\expandafter\def\csname pn@Ant_all@Cbig@speedup\endcsname{2.0}
\expandafter\def\csname pn@Ant_all@Cbig@t_target95\endcsname{1.69}
\expandafter\def\csname pn@Ant_all@Cbig@speedup95\endcsname{1.3}
\expandafter\def\csname pn@Ant_all@Cbig@ms_update\endcsname{10.94}
\expandafter\def\csname pn@Ant_all@Cbig@ms_step\endcsname{11.29}
\expandafter\def\csname pn@Ant_all@Cbig@steps_target\endcsname{0.59}
\expandafter\def\csname pn@Ant_all@Cbig@eval_share\endcsname{3.1}
\expandafter\def\csname pn@Ant_all@Cbig@env_share\endcsname{4.5}
\expandafter\def\csname pn@Ant_all@Cbig@update_share\endcsname{91.5}
\expandafter\def\csname pn@Ant_all@Cbig@masks_share\endcsname{0.8}
\expandafter\def\csname pn@Ant_all@Cbig@pct\endcsname{+22}
\expandafter\def\csname pn@Ant_all@Cbig@apct\endcsname{22}
\expandafter\def\csname pn@Ant_all@n1x8w1x8H2048BS256rr1@final\endcsname{3\,830}
\expandafter\def\csname pn@Ant_all@n1x8w1x8H2048BS256rr1@std\endcsname{501}
\expandafter\def\csname pn@Ant_all@n1x8w1x8H2048BS256rr1@weakest\endcsname{3\,184}
\expandafter\def\csname pn@Ant_all@n1x8w1x8H2048BS256rr1@best\endcsname{4\,396}
\expandafter\def\csname pn@Ant_all@n1x8w1x8H2048BS256rr1@final_1m\endcsname{2\,853}
\expandafter\def\csname pn@Ant_all@n1x8w1x8H2048BS256rr1@t_end\endcsname{2.23}
\expandafter\def\csname pn@Ant_all@n1x8w1x8H2048BS256rr1@at_dense_time\endcsname{3\,830}
\expandafter\def\csname pn@Ant_all@n1x8w1x8H2048BS256rr1@at_1h\endcsname{2\,629}
\expandafter\def\csname pn@Ant_all@n1x8w1x8H2048BS256rr1@at_2h\endcsname{3\,602}
\expandafter\def\csname pn@Ant_all@n1x8w1x8H2048BS256rr1@ms_update\endcsname{3.20}
\expandafter\def\csname pn@Ant_all@n1x8w1x8H2048BS256rr1@ms_step\endcsname{3.61}
\expandafter\def\csname pn@Ant_all@n1x8w1x8H2048BS256rr1@eval_share\endcsname{8.5}
\expandafter\def\csname pn@Ant_all@n1x8w1x8H2048BS256rr1@env_share\endcsname{10.7}
\expandafter\def\csname pn@Ant_all@n1x8w1x8H2048BS256rr1@update_share\endcsname{80.0}
\expandafter\def\csname pn@Ant_all@n1x8w1x8H2048BS256rr1@masks_share\endcsname{0.7}
\expandafter\def\csname pn@Ant_all@n1x8w1x8H2048BS256rr1@pct\endcsname{$-$24}
\expandafter\def\csname pn@Ant_all@n1x8w1x8H2048BS256rr1@apct\endcsname{24}
\expandafter\def\csname pn@Ant_all@n1x8w1x8H2048BS64rr2@final\endcsname{4\,423}
\expandafter\def\csname pn@Ant_all@n1x8w1x8H2048BS64rr2@std\endcsname{508}
\expandafter\def\csname pn@Ant_all@n1x8w1x8H2048BS64rr2@weakest\endcsname{3\,775}
\expandafter\def\csname pn@Ant_all@n1x8w1x8H2048BS64rr2@best\endcsname{5\,190}
\expandafter\def\csname pn@Ant_all@n1x8w1x8H2048BS64rr2@final_1m\endcsname{3\,525}
\expandafter\def\csname pn@Ant_all@n1x8w1x8H2048BS64rr2@t_end\endcsname{2.38}
\expandafter\def\csname pn@Ant_all@n1x8w1x8H2048BS64rr2@at_dense_time\endcsname{4\,423}
\expandafter\def\csname pn@Ant_all@n1x8w1x8H2048BS64rr2@at_1h\endcsname{3\,126}
\expandafter\def\csname pn@Ant_all@n1x8w1x8H2048BS64rr2@at_2h\endcsname{4\,250}
\expandafter\def\csname pn@Ant_all@n1x8w1x8H2048BS64rr2@ms_update\endcsname{1.74}
\expandafter\def\csname pn@Ant_all@n1x8w1x8H2048BS64rr2@ms_step\endcsname{3.90}
\expandafter\def\csname pn@Ant_all@n1x8w1x8H2048BS64rr2@eval_share\endcsname{8.2}
\expandafter\def\csname pn@Ant_all@n1x8w1x8H2048BS64rr2@env_share\endcsname{9.9}
\expandafter\def\csname pn@Ant_all@n1x8w1x8H2048BS64rr2@update_share\endcsname{80.6}
\expandafter\def\csname pn@Ant_all@n1x8w1x8H2048BS64rr2@masks_share\endcsname{1.3}
\expandafter\def\csname pn@Ant_all@n1x8w1x8H2048BS64rr2@pct\endcsname{$-$12}
\expandafter\def\csname pn@Ant_all@n1x8w1x8H2048BS64rr2@apct\endcsname{12}
\expandafter\def\csname pn@Ant_all@n2x8w1x16H2048BS256rr1@final\endcsname{4\,867}
\expandafter\def\csname pn@Ant_all@n2x8w1x16H2048BS256rr1@std\endcsname{368}
\expandafter\def\csname pn@Ant_all@n2x8w1x16H2048BS256rr1@weakest\endcsname{4\,240}
\expandafter\def\csname pn@Ant_all@n2x8w1x16H2048BS256rr1@best\endcsname{5\,255}
\expandafter\def\csname pn@Ant_all@n2x8w1x16H2048BS256rr1@final_1m\endcsname{4\,154}
\expandafter\def\csname pn@Ant_all@n2x8w1x16H2048BS256rr1@t_end\endcsname{4.17}
\expandafter\def\csname pn@Ant_all@n2x8w1x16H2048BS256rr1@at_dense_time\endcsname{4\,584}
\expandafter\def\csname pn@Ant_all@n2x8w1x16H2048BS256rr1@at_1h\endcsname{2\,320}
\expandafter\def\csname pn@Ant_all@n2x8w1x16H2048BS256rr1@at_2h\endcsname{4\,149}
\expandafter\def\csname pn@Ant_all@n2x8w1x16H2048BS256rr1@t_target95\endcsname{2.99}
\expandafter\def\csname pn@Ant_all@n2x8w1x16H2048BS256rr1@speedup95\endcsname{0.7}
\expandafter\def\csname pn@Ant_all@n2x8w1x16H2048BS256rr1@ms_update\endcsname{6.82}
\expandafter\def\csname pn@Ant_all@n2x8w1x16H2048BS256rr1@ms_step\endcsname{7.39}
\expandafter\def\csname pn@Ant_all@n2x8w1x16H2048BS256rr1@eval_share\endcsname{4.9}
\expandafter\def\csname pn@Ant_all@n2x8w1x16H2048BS256rr1@env_share\endcsname{7.4}
\expandafter\def\csname pn@Ant_all@n2x8w1x16H2048BS256rr1@update_share\endcsname{86.7}
\expandafter\def\csname pn@Ant_all@n2x8w1x16H2048BS256rr1@masks_share\endcsname{0.9}
\expandafter\def\csname pn@Ant_all@n2x8w1x16H2048BS256rr1@pct\endcsname{$-$3}
\expandafter\def\csname pn@Ant_all@n2x8w1x16H2048BS256rr1@apct\endcsname{3}
\expandafter\def\csname pn@Ant_all@n2x8w1x16H2048BS64rr1@final\endcsname{4\,630}
\expandafter\def\csname pn@Ant_all@n2x8w1x16H2048BS64rr1@std\endcsname{311}
\expandafter\def\csname pn@Ant_all@n2x8w1x16H2048BS64rr1@weakest\endcsname{4\,102}
\expandafter\def\csname pn@Ant_all@n2x8w1x16H2048BS64rr1@best\endcsname{5\,034}
\expandafter\def\csname pn@Ant_all@n2x8w1x16H2048BS64rr1@final_1m\endcsname{3\,266}
\expandafter\def\csname pn@Ant_all@n2x8w1x16H2048BS64rr1@t_end\endcsname{2.04}
\expandafter\def\csname pn@Ant_all@n2x8w1x16H2048BS64rr1@at_dense_time\endcsname{4\,630}
\expandafter\def\csname pn@Ant_all@n2x8w1x16H2048BS64rr1@at_1h\endcsname{3\,226}
\expandafter\def\csname pn@Ant_all@n2x8w1x16H2048BS64rr1@at_2h\endcsname{4\,494}
\expandafter\def\csname pn@Ant_all@n2x8w1x16H2048BS64rr1@ms_update\endcsname{2.76}
\expandafter\def\csname pn@Ant_all@n2x8w1x16H2048BS64rr1@ms_step\endcsname{3.29}
\expandafter\def\csname pn@Ant_all@n2x8w1x16H2048BS64rr1@eval_share\endcsname{10.7}
\expandafter\def\csname pn@Ant_all@n2x8w1x16H2048BS64rr1@env_share\endcsname{13.2}
\expandafter\def\csname pn@Ant_all@n2x8w1x16H2048BS64rr1@update_share\endcsname{74.1}
\expandafter\def\csname pn@Ant_all@n2x8w1x16H2048BS64rr1@masks_share\endcsname{1.9}
\expandafter\def\csname pn@Ant_all@n2x8w1x16H2048BS64rr1@pct\endcsname{$-$8}
\expandafter\def\csname pn@Ant_all@n2x8w1x16H2048BS64rr1@apct\endcsname{8}
\expandafter\def\csname pn@Ant_all@n2x8w1x8H1024BS32rr2@final\endcsname{4\,329}
\expandafter\def\csname pn@Ant_all@n2x8w1x8H1024BS32rr2@std\endcsname{517}
\expandafter\def\csname pn@Ant_all@n2x8w1x8H1024BS32rr2@weakest\endcsname{3\,328}
\expandafter\def\csname pn@Ant_all@n2x8w1x8H1024BS32rr2@best\endcsname{4\,954}
\expandafter\def\csname pn@Ant_all@n2x8w1x8H1024BS32rr2@final_1m\endcsname{3\,712}
\expandafter\def\csname pn@Ant_all@n2x8w1x8H1024BS32rr2@t_end\endcsname{2.13}
\expandafter\def\csname pn@Ant_all@n2x8w1x8H1024BS32rr2@at_dense_time\endcsname{4\,329}
\expandafter\def\csname pn@Ant_all@n2x8w1x8H1024BS32rr2@at_1h\endcsname{3\,598}
\expandafter\def\csname pn@Ant_all@n2x8w1x8H1024BS32rr2@at_2h\endcsname{4\,194}
\expandafter\def\csname pn@Ant_all@n2x8w1x8H1024BS32rr2@ms_update\endcsname{1.52}
\expandafter\def\csname pn@Ant_all@n2x8w1x8H1024BS32rr2@ms_step\endcsname{3.46}
\expandafter\def\csname pn@Ant_all@n2x8w1x8H1024BS32rr2@eval_share\endcsname{9.1}
\expandafter\def\csname pn@Ant_all@n2x8w1x8H1024BS32rr2@env_share\endcsname{11.0}
\expandafter\def\csname pn@Ant_all@n2x8w1x8H1024BS32rr2@update_share\endcsname{78.9}
\expandafter\def\csname pn@Ant_all@n2x8w1x8H1024BS32rr2@masks_share\endcsname{1.0}
\expandafter\def\csname pn@Ant_all@n2x8w1x8H1024BS32rr2@pct\endcsname{$-$14}
\expandafter\def\csname pn@Ant_all@n2x8w1x8H1024BS32rr2@apct\endcsname{14}
\expandafter\def\csname pn@Ant_all@n2x8w1x8H2048BS32rr2@final\endcsname{5\,567}
\expandafter\def\csname pn@Ant_all@n2x8w1x8H2048BS32rr2@std\endcsname{339}
\expandafter\def\csname pn@Ant_all@n2x8w1x8H2048BS32rr2@weakest\endcsname{4\,961}
\expandafter\def\csname pn@Ant_all@n2x8w1x8H2048BS32rr2@best\endcsname{6\,051}
\expandafter\def\csname pn@Ant_all@n2x8w1x8H2048BS32rr2@final_1m\endcsname{5\,019}
\expandafter\def\csname pn@Ant_all@n2x8w1x8H2048BS32rr2@t_end\endcsname{3.69}
\expandafter\def\csname pn@Ant_all@n2x8w1x8H2048BS32rr2@at_dense_time\endcsname{5\,609}
\expandafter\def\csname pn@Ant_all@n2x8w1x8H2048BS32rr2@at_1h\endcsname{3\,447}
\expandafter\def\csname pn@Ant_all@n2x8w1x8H2048BS32rr2@at_2h\endcsname{5\,013}
\expandafter\def\csname pn@Ant_all@n2x8w1x8H2048BS32rr2@t_target\endcsname{1.87}
\expandafter\def\csname pn@Ant_all@n2x8w1x8H2048BS32rr2@speedup\endcsname{2.0}
\expandafter\def\csname pn@Ant_all@n2x8w1x8H2048BS32rr2@t_target95\endcsname{1.68}
\expandafter\def\csname pn@Ant_all@n2x8w1x8H2048BS32rr2@speedup95\endcsname{1.3}
\expandafter\def\csname pn@Ant_all@n2x8w1x8H2048BS32rr2@ms_update\endcsname{2.72}
\expandafter\def\csname pn@Ant_all@n2x8w1x8H2048BS32rr2@ms_step\endcsname{6.12}
\expandafter\def\csname pn@Ant_all@n2x8w1x8H2048BS32rr2@steps_target\endcsname{1.02}
\expandafter\def\csname pn@Ant_all@n2x8w1x8H2048BS32rr2@eval_share\endcsname{6.6}
\expandafter\def\csname pn@Ant_all@n2x8w1x8H2048BS32rr2@env_share\endcsname{9.2}
\expandafter\def\csname pn@Ant_all@n2x8w1x8H2048BS32rr2@update_share\endcsname{82.1}
\expandafter\def\csname pn@Ant_all@n2x8w1x8H2048BS32rr2@masks_share\endcsname{2.0}
\expandafter\def\csname pn@Ant_all@n2x8w1x8H2048BS32rr2@pct\endcsname{+11}
\expandafter\def\csname pn@Ant_all@n2x8w1x8H2048BS32rr2@apct\endcsname{11}
\expandafter\def\csname pn@Ant_all@n4x8w1x8H512BS256rr1@final\endcsname{4\,881}
\expandafter\def\csname pn@Ant_all@n4x8w1x8H512BS256rr1@std\endcsname{353}
\expandafter\def\csname pn@Ant_all@n4x8w1x8H512BS256rr1@weakest\endcsname{4\,306}
\expandafter\def\csname pn@Ant_all@n4x8w1x8H512BS256rr1@best\endcsname{5\,318}
\expandafter\def\csname pn@Ant_all@n4x8w1x8H512BS256rr1@final_1m\endcsname{3\,947}
\expandafter\def\csname pn@Ant_all@n4x8w1x8H512BS256rr1@t_end\endcsname{2.20}
\expandafter\def\csname pn@Ant_all@n4x8w1x8H512BS256rr1@at_dense_time\endcsname{4\,881}
\expandafter\def\csname pn@Ant_all@n4x8w1x8H512BS256rr1@at_1h\endcsname{3\,870}
\expandafter\def\csname pn@Ant_all@n4x8w1x8H512BS256rr1@at_2h\endcsname{4\,789}
\expandafter\def\csname pn@Ant_all@n4x8w1x8H512BS256rr1@t_target95\endcsname{1.99}
\expandafter\def\csname pn@Ant_all@n4x8w1x8H512BS256rr1@speedup95\endcsname{1.1}
\expandafter\def\csname pn@Ant_all@n4x8w1x8H512BS256rr1@ms_update\endcsname{3.21}
\expandafter\def\csname pn@Ant_all@n4x8w1x8H512BS256rr1@ms_step\endcsname{3.60}
\expandafter\def\csname pn@Ant_all@n4x8w1x8H512BS256rr1@eval_share\endcsname{9.0}
\expandafter\def\csname pn@Ant_all@n4x8w1x8H512BS256rr1@env_share\endcsname{10.6}
\expandafter\def\csname pn@Ant_all@n4x8w1x8H512BS256rr1@update_share\endcsname{80.0}
\expandafter\def\csname pn@Ant_all@n4x8w1x8H512BS256rr1@masks_share\endcsname{0.4}
\expandafter\def\csname pn@Ant_all@n4x8w1x8H512BS256rr1@pct\endcsname{$-$3}
\expandafter\def\csname pn@Ant_all@n4x8w1x8H512BS256rr1@apct\endcsname{3}
\expandafter\def\csname pn@Ant_all@n4x8w1x8H512BS64rr1@final\endcsname{4\,089}
\expandafter\def\csname pn@Ant_all@n4x8w1x8H512BS64rr1@std\endcsname{382}
\expandafter\def\csname pn@Ant_all@n4x8w1x8H512BS64rr1@weakest\endcsname{3\,588}
\expandafter\def\csname pn@Ant_all@n4x8w1x8H512BS64rr1@best\endcsname{4\,816}
\expandafter\def\csname pn@Ant_all@n4x8w1x8H512BS64rr1@final_1m\endcsname{3\,175}
\expandafter\def\csname pn@Ant_all@n4x8w1x8H512BS64rr1@t_end\endcsname{1.40}
\expandafter\def\csname pn@Ant_all@n4x8w1x8H512BS64rr1@at_dense_time\endcsname{4\,089}
\expandafter\def\csname pn@Ant_all@n4x8w1x8H512BS64rr1@at_1h\endcsname{3\,702}
\expandafter\def\csname pn@Ant_all@n4x8w1x8H512BS64rr1@at_2h\endcsname{4\,089}
\expandafter\def\csname pn@Ant_all@n4x8w1x8H512BS64rr1@ms_update\endcsname{1.75}
\expandafter\def\csname pn@Ant_all@n4x8w1x8H512BS64rr1@ms_step\endcsname{2.16}
\expandafter\def\csname pn@Ant_all@n4x8w1x8H512BS64rr1@eval_share\endcsname{14.0}
\expandafter\def\csname pn@Ant_all@n4x8w1x8H512BS64rr1@env_share\endcsname{16.6}
\expandafter\def\csname pn@Ant_all@n4x8w1x8H512BS64rr1@update_share\endcsname{68.8}
\expandafter\def\csname pn@Ant_all@n4x8w1x8H512BS64rr1@masks_share\endcsname{0.6}
\expandafter\def\csname pn@Ant_all@n4x8w1x8H512BS64rr1@pct\endcsname{$-$19}
\expandafter\def\csname pn@Ant_all@n4x8w1x8H512BS64rr1@apct\endcsname{19}
\expandafter\def\csname pn@Ant_all@n2x8w2x8H2048BS64rr1@final\endcsname{5\,379}
\expandafter\def\csname pn@Ant_all@n2x8w2x8H2048BS64rr1@std\endcsname{973}
\expandafter\def\csname pn@Ant_all@n2x8w2x8H2048BS64rr1@weakest\endcsname{3\,330}
\expandafter\def\csname pn@Ant_all@n2x8w2x8H2048BS64rr1@best\endcsname{6\,021}
\expandafter\def\csname pn@Ant_all@n2x8w2x8H2048BS64rr1@final_1m\endcsname{4\,790}
\expandafter\def\csname pn@Ant_all@n2x8w2x8H2048BS64rr1@t_end\endcsname{2.92}
\expandafter\def\csname pn@Ant_all@n2x8w2x8H2048BS64rr1@at_dense_time\endcsname{5\,379}
\expandafter\def\csname pn@Ant_all@n2x8w2x8H2048BS64rr1@at_1h\endcsname{4\,064}
\expandafter\def\csname pn@Ant_all@n2x8w2x8H2048BS64rr1@at_2h\endcsname{4\,984}
\expandafter\def\csname pn@Ant_all@n2x8w2x8H2048BS64rr1@t_target\endcsname{1.74}
\expandafter\def\csname pn@Ant_all@n2x8w2x8H2048BS64rr1@speedup\endcsname{2.2}
\expandafter\def\csname pn@Ant_all@n2x8w2x8H2048BS64rr1@t_target95\endcsname{1.35}
\expandafter\def\csname pn@Ant_all@n2x8w2x8H2048BS64rr1@speedup95\endcsname{1.6}
\expandafter\def\csname pn@Ant_all@n2x8w2x8H2048BS64rr1@ms_update\endcsname{4.39}
\expandafter\def\csname pn@Ant_all@n2x8w2x8H2048BS64rr1@ms_step\endcsname{4.88}
\expandafter\def\csname pn@Ant_all@n2x8w2x8H2048BS64rr1@steps_target\endcsname{1.20}
\expandafter\def\csname pn@Ant_all@n2x8w2x8H2048BS64rr1@eval_share\endcsname{6.7}
\expandafter\def\csname pn@Ant_all@n2x8w2x8H2048BS64rr1@env_share\endcsname{8.8}
\expandafter\def\csname pn@Ant_all@n2x8w2x8H2048BS64rr1@update_share\endcsname{82.7}
\expandafter\def\csname pn@Ant_all@n2x8w2x8H2048BS64rr1@masks_share\endcsname{1.7}
\expandafter\def\csname pn@Ant_all@n2x8w2x8H2048BS64rr1@pct\endcsname{+7}
\expandafter\def\csname pn@Ant_all@n2x8w2x8H2048BS64rr1@apct\endcsname{7}
\expandafter\def\csname pn@Ant_all@n4x8w2x8H512BS64rr2@final\endcsname{3\,990}
\expandafter\def\csname pn@Ant_all@n4x8w2x8H512BS64rr2@std\endcsname{1\,205}
\expandafter\def\csname pn@Ant_all@n4x8w2x8H512BS64rr2@weakest\endcsname{2\,631}
\expandafter\def\csname pn@Ant_all@n4x8w2x8H512BS64rr2@best\endcsname{5\,507}
\expandafter\def\csname pn@Ant_all@n4x8w2x8H512BS64rr2@final_1m\endcsname{3\,586}
\expandafter\def\csname pn@Ant_all@n4x8w2x8H512BS64rr2@t_end\endcsname{2.68}
\expandafter\def\csname pn@Ant_all@n4x8w2x8H512BS64rr2@at_dense_time\endcsname{3\,990}
\expandafter\def\csname pn@Ant_all@n4x8w2x8H512BS64rr2@at_1h\endcsname{3\,227}
\expandafter\def\csname pn@Ant_all@n4x8w2x8H512BS64rr2@at_2h\endcsname{3\,804}
\expandafter\def\csname pn@Ant_all@n4x8w2x8H512BS64rr2@ms_update\endcsname{2.08}
\expandafter\def\csname pn@Ant_all@n4x8w2x8H512BS64rr2@ms_step\endcsname{4.54}
\expandafter\def\csname pn@Ant_all@n4x8w2x8H512BS64rr2@eval_share\endcsname{7.2}
\expandafter\def\csname pn@Ant_all@n4x8w2x8H512BS64rr2@env_share\endcsname{8.3}
\expandafter\def\csname pn@Ant_all@n4x8w2x8H512BS64rr2@update_share\endcsname{83.8}
\expandafter\def\csname pn@Ant_all@n4x8w2x8H512BS64rr2@masks_share\endcsname{0.8}
\expandafter\def\csname pn@Ant_all@n4x8w2x8H512BS64rr2@pct\endcsname{$-$21}
\expandafter\def\csname pn@Ant_all@n4x8w2x8H512BS64rr2@apct\endcsname{21}
\expandafter\def\csname pn@Ant_all@n4x8w2x8H512BS64rr4@final\endcsname{4\,962}
\expandafter\def\csname pn@Ant_all@n4x8w2x8H512BS64rr4@std\endcsname{1\,005}
\expandafter\def\csname pn@Ant_all@n4x8w2x8H512BS64rr4@weakest\endcsname{3\,298}
\expandafter\def\csname pn@Ant_all@n4x8w2x8H512BS64rr4@best\endcsname{5\,962}
\expandafter\def\csname pn@Ant_all@n4x8w2x8H512BS64rr4@final_1m\endcsname{4\,660}
\expandafter\def\csname pn@Ant_all@n4x8w2x8H512BS64rr4@t_end\endcsname{4.97}
\expandafter\def\csname pn@Ant_all@n4x8w2x8H512BS64rr4@at_dense_time\endcsname{5\,031}
\expandafter\def\csname pn@Ant_all@n4x8w2x8H512BS64rr4@at_1h\endcsname{3\,571}
\expandafter\def\csname pn@Ant_all@n4x8w2x8H512BS64rr4@at_2h\endcsname{4\,631}
\expandafter\def\csname pn@Ant_all@n4x8w2x8H512BS64rr4@t_target\endcsname{3.81}
\expandafter\def\csname pn@Ant_all@n4x8w2x8H512BS64rr4@speedup\endcsname{1.0}
\expandafter\def\csname pn@Ant_all@n4x8w2x8H512BS64rr4@t_target95\endcsname{2.65}
\expandafter\def\csname pn@Ant_all@n4x8w2x8H512BS64rr4@speedup95\endcsname{0.8}
\expandafter\def\csname pn@Ant_all@n4x8w2x8H512BS64rr4@ms_update\endcsname{2.05}
\expandafter\def\csname pn@Ant_all@n4x8w2x8H512BS64rr4@ms_step\endcsname{8.58}
\expandafter\def\csname pn@Ant_all@n4x8w2x8H512BS64rr4@steps_target\endcsname{1.54}
\expandafter\def\csname pn@Ant_all@n4x8w2x8H512BS64rr4@eval_share\endcsname{3.7}
\expandafter\def\csname pn@Ant_all@n4x8w2x8H512BS64rr4@env_share\endcsname{4.5}
\expandafter\def\csname pn@Ant_all@n4x8w2x8H512BS64rr4@update_share\endcsname{91.0}
\expandafter\def\csname pn@Ant_all@n4x8w2x8H512BS64rr4@masks_share\endcsname{0.7}
\expandafter\def\csname pn@Ant_all@n4x8w2x8H512BS64rr4@pct\endcsname{$-$1}
\expandafter\def\csname pn@Ant_all@n4x8w2x8H512BS64rr4@apct\endcsname{1}
\expandafter\def\csname pn@Ant_all@n4x8w2x8H512BS32rr2@final\endcsname{4\,426}
\expandafter\def\csname pn@Ant_all@n4x8w2x8H512BS32rr2@std\endcsname{980}
\expandafter\def\csname pn@Ant_all@n4x8w2x8H512BS32rr2@weakest\endcsname{3\,499}
\expandafter\def\csname pn@Ant_all@n4x8w2x8H512BS32rr2@best\endcsname{5\,754}
\expandafter\def\csname pn@Ant_all@n4x8w2x8H512BS32rr2@final_1m\endcsname{3\,914}
\expandafter\def\csname pn@Ant_all@n4x8w2x8H512BS32rr2@t_end\endcsname{2.35}
\expandafter\def\csname pn@Ant_all@n4x8w2x8H512BS32rr2@at_dense_time\endcsname{4\,426}
\expandafter\def\csname pn@Ant_all@n4x8w2x8H512BS32rr2@at_1h\endcsname{3\,803}
\expandafter\def\csname pn@Ant_all@n4x8w2x8H512BS32rr2@at_2h\endcsname{4\,184}
\expandafter\def\csname pn@Ant_all@n4x8w2x8H512BS32rr2@ms_update\endcsname{1.75}
\expandafter\def\csname pn@Ant_all@n4x8w2x8H512BS32rr2@ms_step\endcsname{3.89}
\expandafter\def\csname pn@Ant_all@n4x8w2x8H512BS32rr2@eval_share\endcsname{8.2}
\expandafter\def\csname pn@Ant_all@n4x8w2x8H512BS32rr2@env_share\endcsname{9.6}
\expandafter\def\csname pn@Ant_all@n4x8w2x8H512BS32rr2@update_share\endcsname{81.3}
\expandafter\def\csname pn@Ant_all@n4x8w2x8H512BS32rr2@masks_share\endcsname{0.9}
\expandafter\def\csname pn@Ant_all@n4x8w2x8H512BS32rr2@pct\endcsname{$-$12}
\expandafter\def\csname pn@Ant_all@n4x8w2x8H512BS32rr2@apct\endcsname{12}
\expandafter\def\csname pn@Ant_all@n2x8w1x8H2048BS256rr1@final\endcsname{5\,822}
\expandafter\def\csname pn@Ant_all@n2x8w1x8H2048BS256rr1@std\endcsname{153}
\expandafter\def\csname pn@Ant_all@n2x8w1x8H2048BS256rr1@weakest\endcsname{5\,555}
\expandafter\def\csname pn@Ant_all@n2x8w1x8H2048BS256rr1@best\endcsname{5\,982}
\expandafter\def\csname pn@Ant_all@n2x8w1x8H2048BS256rr1@final_1m\endcsname{5\,034}
\expandafter\def\csname pn@Ant_all@n2x8w1x8H2048BS256rr1@steps_target\endcsname{0.89}
\expandafter\def\csname pn@Ant_all@n2x8w1x8H2048BS256rr1@pct\endcsname{+16}
\expandafter\def\csname pn@Ant_all@n2x8w1x8H2048BS256rr1@apct\endcsname{16}
\expandafter\def\csname pn@Ant_all@n4x8w1x8H1024BS256rr1@final\endcsname{5\,804}
\expandafter\def\csname pn@Ant_all@n4x8w1x8H1024BS256rr1@std\endcsname{425}
\expandafter\def\csname pn@Ant_all@n4x8w1x8H1024BS256rr1@weakest\endcsname{4\,837}
\expandafter\def\csname pn@Ant_all@n4x8w1x8H1024BS256rr1@best\endcsname{6\,278}
\expandafter\def\csname pn@Ant_all@n4x8w1x8H1024BS256rr1@final_1m\endcsname{5\,244}
\expandafter\def\csname pn@Ant_all@n4x8w1x8H1024BS256rr1@steps_target\endcsname{0.78}
\expandafter\def\csname pn@Ant_all@n4x8w1x8H1024BS256rr1@pct\endcsname{+16}
\expandafter\def\csname pn@Ant_all@n4x8w1x8H1024BS256rr1@apct\endcsname{16}
\expandafter\def\csname pn@Ant_all@n2x8w2x8H1024BS256rr1@final\endcsname{5\,322}
\expandafter\def\csname pn@Ant_all@n2x8w2x8H1024BS256rr1@std\endcsname{549}
\expandafter\def\csname pn@Ant_all@n2x8w2x8H1024BS256rr1@weakest\endcsname{4\,501}
\expandafter\def\csname pn@Ant_all@n2x8w2x8H1024BS256rr1@best\endcsname{6\,049}
\expandafter\def\csname pn@Ant_all@n2x8w2x8H1024BS256rr1@final_1m\endcsname{4\,711}
\expandafter\def\csname pn@Ant_all@n2x8w2x8H1024BS256rr1@steps_target\endcsname{1.38}
\expandafter\def\csname pn@Ant_all@n2x8w2x8H1024BS256rr1@pct\endcsname{+6}
\expandafter\def\csname pn@Ant_all@n2x8w2x8H1024BS256rr1@apct\endcsname{6}
\expandafter\def\csname pn@Ant_all@n2x8w1x8H4096BS256rr1@final\endcsname{6\,382}
\expandafter\def\csname pn@Ant_all@n2x8w1x8H4096BS256rr1@std\endcsname{379}
\expandafter\def\csname pn@Ant_all@n2x8w1x8H4096BS256rr1@weakest\endcsname{5\,502}
\expandafter\def\csname pn@Ant_all@n2x8w1x8H4096BS256rr1@best\endcsname{6\,668}
\expandafter\def\csname pn@Ant_all@n2x8w1x8H4096BS256rr1@final_1m\endcsname{5\,875}
\expandafter\def\csname pn@Ant_all@n2x8w1x8H4096BS256rr1@steps_target\endcsname{0.58}
\expandafter\def\csname pn@Ant_all@n2x8w1x8H4096BS256rr1@pct\endcsname{+27}
\expandafter\def\csname pn@Ant_all@n2x8w1x8H4096BS256rr1@apct\endcsname{27}
\expandafter\def\csname pn@Ant_all@n3x16w1x8H4096BS256rr1@final\endcsname{6\,162}
\expandafter\def\csname pn@Ant_all@n3x16w1x8H4096BS256rr1@std\endcsname{139}
\expandafter\def\csname pn@Ant_all@n3x16w1x8H4096BS256rr1@weakest\endcsname{5\,846}
\expandafter\def\csname pn@Ant_all@n3x16w1x8H4096BS256rr1@best\endcsname{6\,294}
\expandafter\def\csname pn@Ant_all@n3x16w1x8H4096BS256rr1@final_1m\endcsname{5\,716}
\expandafter\def\csname pn@Ant_all@n3x16w1x8H4096BS256rr1@steps_target\endcsname{0.59}
\expandafter\def\csname pn@Ant_all@n3x16w1x8H4096BS256rr1@pct\endcsname{+23}
\expandafter\def\csname pn@Ant_all@n3x16w1x8H4096BS256rr1@apct\endcsname{23}
\expandafter\def\csname pn@Ant_all@n2x8w1x16H4096BS256rr1@final\endcsname{5\,720}
\expandafter\def\csname pn@Ant_all@n2x8w1x16H4096BS256rr1@std\endcsname{379}
\expandafter\def\csname pn@Ant_all@n2x8w1x16H4096BS256rr1@weakest\endcsname{5\,190}
\expandafter\def\csname pn@Ant_all@n2x8w1x16H4096BS256rr1@best\endcsname{6\,265}
\expandafter\def\csname pn@Ant_all@n2x8w1x16H4096BS256rr1@final_1m\endcsname{5\,138}
\expandafter\def\csname pn@Ant_all@n2x8w1x16H4096BS256rr1@steps_target\endcsname{0.83}
\expandafter\def\csname pn@Ant_all@n2x8w1x16H4096BS256rr1@pct\endcsname{+14}
\expandafter\def\csname pn@Ant_all@n2x8w1x16H4096BS256rr1@apct\endcsname{14}
\expandafter\def\csname pn@Ant_all@n4x8w4x8H512BS256rr1@final\endcsname{5\,586}
\expandafter\def\csname pn@Ant_all@n4x8w4x8H512BS256rr1@std\endcsname{396}
\expandafter\def\csname pn@Ant_all@n4x8w4x8H512BS256rr1@weakest\endcsname{4\,778}
\expandafter\def\csname pn@Ant_all@n4x8w4x8H512BS256rr1@best\endcsname{6\,018}
\expandafter\def\csname pn@Ant_all@n4x8w4x8H512BS256rr1@final_1m\endcsname{5\,346}
\expandafter\def\csname pn@Ant_all@n4x8w4x8H512BS256rr1@steps_target\endcsname{0.70}
\expandafter\def\csname pn@Ant_all@n4x8w4x8H512BS256rr1@pct\endcsname{+11}
\expandafter\def\csname pn@Ant_all@n4x8w4x8H512BS256rr1@apct\endcsname{11}
\expandafter\def\csname pn@Ant_all@n4x8w2x8H512BS256rr1@final\endcsname{4\,864}
\expandafter\def\csname pn@Ant_all@n4x8w2x8H512BS256rr1@std\endcsname{1\,227}
\expandafter\def\csname pn@Ant_all@n4x8w2x8H512BS256rr1@weakest\endcsname{2\,863}
\expandafter\def\csname pn@Ant_all@n4x8w2x8H512BS256rr1@best\endcsname{6\,055}
\expandafter\def\csname pn@Ant_all@n4x8w2x8H512BS256rr1@final_1m\endcsname{4\,460}
\expandafter\def\csname pn@Ant_all@n4x8w2x8H512BS256rr1@pct\endcsname{$-$3}
\expandafter\def\csname pn@Ant_all@n4x8w2x8H512BS256rr1@apct\endcsname{3}
\expandafter\def\csname pn@masks@all@max\endcsname{2.0}
\expandafter\def\csname pn@rel@Dref@min\endcsname{100}
\expandafter\def\csname pn@rel@Dref@max\endcsname{100}
\expandafter\def\csname pn@trel@Dref@min\endcsname{1.00}
\expandafter\def\csname pn@trel@Dref@max\endcsname{1.00}
\expandafter\def\csname pn@rel@Dsmall@min\endcsname{92}
\expandafter\def\csname pn@rel@Dsmall@max\endcsname{98}
\expandafter\def\csname pn@trel@Dsmall@min\endcsname{0.42}
\expandafter\def\csname pn@trel@Dsmall@max\endcsname{0.45}
\expandafter\def\csname pn@rel@Cfast@min\endcsname{53}
\expandafter\def\csname pn@rel@Cfast@max\endcsname{107}
\expandafter\def\csname pn@trel@Cfast@min\endcsname{0.54}
\expandafter\def\csname pn@trel@Cfast@max\endcsname{0.63}
\expandafter\def\csname pn@rel@Cmid@min\endcsname{83}
\expandafter\def\csname pn@rel@Cmid@max\endcsname{100}
\expandafter\def\csname pn@trel@Cmid@min\endcsname{0.46}
\expandafter\def\csname pn@trel@Cmid@max\endcsname{0.50}
\expandafter\def\csname pn@rel@Cbig@min\endcsname{78}
\expandafter\def\csname pn@rel@Cbig@max\endcsname{122}
\expandafter\def\csname pn@trel@Cbig@min\endcsname{1.50}
\expandafter\def\csname pn@trel@Cbig@max\endcsname{1.87}
\expandafter\def\csname pn@frozen@dense@runs\endcsname{0}
\expandafter\def\csname pn@frozen@dense@total\endcsname{96}
\expandafter\def\csname pn@frozen@dense@stuck\endcsname{0}
\expandafter\def\csname pn@frozen@sparse@runs\endcsname{4}
\expandafter\def\csname pn@frozen@sparse@total\endcsname{144}
\expandafter\def\csname pn@frozen@sparse@stuck\endcsname{1}
\expandafter\def\csname pn@frozen@sparse@maxk\endcsname{60}
\expandafter\def\csname pn@frozen@sparse@from\endcsname{100}
\expandafter\def\csname pn@frozen@sparse@until\endcsname{890}
\expandafter\def\csname pn@frozen@sparse@distinct\endcsname{2}
\expandafter\def\csname pn@frozen@sparse@runs\endcsname{4}
\expandafter\def\csname pn@frozen@dense@runs\endcsname{0}
\expandafter\def\csname pn@frozen@fisher@p\endcsname{0.15}
\expandafter\def\csname pn@frozen@sparse@humanoid\endcsname{3}
\expandafter\def\csname pn@frozen2@sparse@runs\endcsname{9}
\expandafter\def\csname pn@frozen2@dense@runs\endcsname{0}
\expandafter\def\csname pn@frozen2@fisher@p\endcsname{0.01}
\expandafter\def\csname pn@frozen2@sparse@humanoid\endcsname{8}
\expandafter\def\csname pn@alone@cv@min\endcsname{0.5}
\expandafter\def\csname pn@alone@cv@max\endcsname{6.0}
\expandafter\def\csname pn@alone@range@max\endcsname{18}
\expandafter\def\csname pn@alone@configs@n\endcsname{14}
\expandafter\def\csname pn@load@Dref@min\endcsname{1.9}
\expandafter\def\csname pn@load@Dref@max\endcsname{2.5}
\expandafter\def\csname pn@load@Dsmall@min\endcsname{1.4}
\expandafter\def\csname pn@load@Dsmall@max\endcsname{2.4}
\expandafter\def\csname pn@load@Cfast@min\endcsname{3.4}
\expandafter\def\csname pn@load@Cfast@max\endcsname{5.2}
\expandafter\def\csname pn@load@Cmid@min\endcsname{1.5}
\expandafter\def\csname pn@load@Cmid@max\endcsname{2.6}
\expandafter\def\csname pn@load@Cbig@min\endcsname{2.2}
\expandafter\def\csname pn@load@Cbig@max\endcsname{3.1}
\expandafter\def\csname pn@pat@H1024@wx\endcsname{1.9}
\expandafter\def\csname pn@pat@H2048@wx\endcsname{2.5}
\expandafter\def\csname pn@pat@H4096@wx\endcsname{2.5}
\expandafter\def\csname pn@pat@H1024@vsdense\endcsname{0.5}
\expandafter\def\csname pn@pat@H2048@vsdense\endcsname{1.3}
\expandafter\def\csname pn@pat@H4096@vsdense\endcsname{4.5}
\expandafter\def\csname pn@pat@H1024w18p14@ms\endcsname{3.47}
\expandafter\def\csname pn@pat@H1024w18p2561024@ms\endcsname{3.48}
\expandafter\def\csname pn@pat@H1024w18p28@ms\endcsname{3.49}
\expandafter\def\csname pn@pat@H1024w18p416@ms\endcsname{3.47}
\expandafter\def\csname pn@pat@H1024w18p832@ms\endcsname{3.49}
\expandafter\def\csname pn@pat@H1024w18pdense@ms\endcsname{3.48}
\expandafter\def\csname pn@pat@H1024wdensep14@ms\endcsname{6.80}
\expandafter\def\csname pn@pat@H1024wdensep2561024@ms\endcsname{6.72}
\expandafter\def\csname pn@pat@H1024wdensep28@ms\endcsname{6.75}
\expandafter\def\csname pn@pat@H1024wdensep416@ms\endcsname{6.75}
\expandafter\def\csname pn@pat@H1024wdensep832@ms\endcsname{6.74}
\expandafter\def\csname pn@pat@H1024wdensepdense@ms\endcsname{6.72}
\expandafter\def\csname pn@pat@H2048w18p14@ms\endcsname{8.42}
\expandafter\def\csname pn@pat@H2048w18p28@ms\endcsname{8.54}
\expandafter\def\csname pn@pat@H2048w18p416@ms\endcsname{8.49}
\expandafter\def\csname pn@pat@H2048w18p5122048@ms\endcsname{8.50}
\expandafter\def\csname pn@pat@H2048w18p832@ms\endcsname{8.58}
\expandafter\def\csname pn@pat@H2048w18pdense@ms\endcsname{8.40}
\expandafter\def\csname pn@pat@H2048wdensep14@ms\endcsname{21.07}
\expandafter\def\csname pn@pat@H2048wdensep28@ms\endcsname{20.94}
\expandafter\def\csname pn@pat@H2048wdensep416@ms\endcsname{21.02}
\expandafter\def\csname pn@pat@H2048wdensep5122048@ms\endcsname{20.93}
\expandafter\def\csname pn@pat@H2048wdensep832@ms\endcsname{21.08}
\expandafter\def\csname pn@pat@H2048wdensepdense@ms\endcsname{20.86}
\expandafter\def\csname pn@pat@H4096w18p10244096@ms\endcsname{30.60}
\expandafter\def\csname pn@pat@H4096w18p14@ms\endcsname{30.70}
\expandafter\def\csname pn@pat@H4096w18p28@ms\endcsname{30.46}
\expandafter\def\csname pn@pat@H4096w18p416@ms\endcsname{30.15}
\expandafter\def\csname pn@pat@H4096w18p832@ms\endcsname{29.79}
\expandafter\def\csname pn@pat@H4096w18pdense@ms\endcsname{30.26}
\expandafter\def\csname pn@pat@H4096wdensep10244096@ms\endcsname{75.91}
\expandafter\def\csname pn@pat@H4096wdensep14@ms\endcsname{76.57}
\expandafter\def\csname pn@pat@H4096wdensep28@ms\endcsname{76.24}
\expandafter\def\csname pn@pat@H4096wdensep416@ms\endcsname{75.02}
\expandafter\def\csname pn@pat@H4096wdensep832@ms\endcsname{76.18}
\expandafter\def\csname pn@pat@H4096wdensepdense@ms\endcsname{76.88}
}{}
\IfFileExists{revision1/tables/speed_numbers.tex}{
\expandafter\def\csname pn@speed@dH1024n8w8B256@ms\endcsname{70.41}
\expandafter\def\csname pn@speed@dH1024n8w8B256@msamort\endcsname{70.41}
\expandafter\def\csname pn@speed@dH1024n8w8B256@maskspct\endcsname{0.0}
\expandafter\def\csname pn@speed@dH1024n8w8B256@vsdense\endcsname{1.00}
\expandafter\def\csname pn@speed@dH1024n8w8B256@vslive\endcsname{1.00}
\expandafter\def\csname pn@speed@dH1024n8w8B64@ms\endcsname{24.93}
\expandafter\def\csname pn@speed@dH1024n8w8B64@msamort\endcsname{24.93}
\expandafter\def\csname pn@speed@dH1024n8w8B64@maskspct\endcsname{0.0}
\expandafter\def\csname pn@speed@dH1024n8w8B64@vsdense\endcsname{1.00}
\expandafter\def\csname pn@speed@dH1024n8w8B64@vslive\endcsname{1.00}
\expandafter\def\csname pn@speed@dH128n8w8B256@ms\endcsname{2.72}
\expandafter\def\csname pn@speed@dH128n8w8B256@msamort\endcsname{2.72}
\expandafter\def\csname pn@speed@dH128n8w8B256@maskspct\endcsname{0.0}
\expandafter\def\csname pn@speed@dH128n8w8B256@vsdense\endcsname{1.00}
\expandafter\def\csname pn@speed@dH128n8w8B256@vslive\endcsname{1.00}
\expandafter\def\csname pn@speed@dH128n8w8B64@ms\endcsname{1.37}
\expandafter\def\csname pn@speed@dH128n8w8B64@msamort\endcsname{1.37}
\expandafter\def\csname pn@speed@dH128n8w8B64@maskspct\endcsname{0.0}
\expandafter\def\csname pn@speed@dH128n8w8B64@vsdense\endcsname{1.00}
\expandafter\def\csname pn@speed@dH128n8w8B64@vslive\endcsname{1.00}
\expandafter\def\csname pn@speed@dH2048n8w8B256@ms\endcsname{281.43}
\expandafter\def\csname pn@speed@dH2048n8w8B256@msamort\endcsname{281.43}
\expandafter\def\csname pn@speed@dH2048n8w8B256@maskspct\endcsname{0.0}
\expandafter\def\csname pn@speed@dH2048n8w8B256@vsdense\endcsname{1.00}
\expandafter\def\csname pn@speed@dH2048n8w8B256@vslive\endcsname{1.00}
\expandafter\def\csname pn@speed@dH2048n8w8B64@ms\endcsname{114.85}
\expandafter\def\csname pn@speed@dH2048n8w8B64@msamort\endcsname{114.85}
\expandafter\def\csname pn@speed@dH2048n8w8B64@maskspct\endcsname{0.0}
\expandafter\def\csname pn@speed@dH2048n8w8B64@vsdense\endcsname{1.00}
\expandafter\def\csname pn@speed@dH2048n8w8B64@vslive\endcsname{1.00}
\expandafter\def\csname pn@speed@dH256n8w8B256@ms\endcsname{6.22}
\expandafter\def\csname pn@speed@dH256n8w8B256@msamort\endcsname{6.22}
\expandafter\def\csname pn@speed@dH256n8w8B256@maskspct\endcsname{0.0}
\expandafter\def\csname pn@speed@dH256n8w8B256@vsdense\endcsname{1.00}
\expandafter\def\csname pn@speed@dH256n8w8B256@vslive\endcsname{1.00}
\expandafter\def\csname pn@speed@dH256n8w8B64@ms\endcsname{2.42}
\expandafter\def\csname pn@speed@dH256n8w8B64@msamort\endcsname{2.42}
\expandafter\def\csname pn@speed@dH256n8w8B64@maskspct\endcsname{0.0}
\expandafter\def\csname pn@speed@dH256n8w8B64@vsdense\endcsname{1.00}
\expandafter\def\csname pn@speed@dH256n8w8B64@vslive\endcsname{1.00}
\expandafter\def\csname pn@speed@dH512n8w8B256@ms\endcsname{19.43}
\expandafter\def\csname pn@speed@dH512n8w8B256@msamort\endcsname{19.43}
\expandafter\def\csname pn@speed@dH512n8w8B256@maskspct\endcsname{0.0}
\expandafter\def\csname pn@speed@dH512n8w8B256@vsdense\endcsname{1.00}
\expandafter\def\csname pn@speed@dH512n8w8B256@vslive\endcsname{1.00}
\expandafter\def\csname pn@speed@dH512n8w8B64@ms\endcsname{6.37}
\expandafter\def\csname pn@speed@dH512n8w8B64@msamort\endcsname{6.37}
\expandafter\def\csname pn@speed@dH512n8w8B64@maskspct\endcsname{0.0}
\expandafter\def\csname pn@speed@dH512n8w8B64@vsdense\endcsname{1.00}
\expandafter\def\csname pn@speed@dH512n8w8B64@vslive\endcsname{1.00}
\expandafter\def\csname pn@speed@dH64n8w8B256@ms\endcsname{1.59}
\expandafter\def\csname pn@speed@dH64n8w8B256@msamort\endcsname{1.59}
\expandafter\def\csname pn@speed@dH64n8w8B256@maskspct\endcsname{0.0}
\expandafter\def\csname pn@speed@dH64n8w8B256@vsdense\endcsname{1.00}
\expandafter\def\csname pn@speed@dH64n8w8B256@vslive\endcsname{1.00}
\expandafter\def\csname pn@speed@dH64n8w8B64@ms\endcsname{1.04}
\expandafter\def\csname pn@speed@dH64n8w8B64@msamort\endcsname{1.04}
\expandafter\def\csname pn@speed@dH64n8w8B64@maskspct\endcsname{0.0}
\expandafter\def\csname pn@speed@dH64n8w8B64@vsdense\endcsname{1.00}
\expandafter\def\csname pn@speed@dH64n8w8B64@vslive\endcsname{1.00}
\expandafter\def\csname pn@speed@nH1024n1w8B256@ms\endcsname{2.73}
\expandafter\def\csname pn@speed@nH1024n1w8B256@msamort\endcsname{2.73}
\expandafter\def\csname pn@speed@nH1024n1w8B256@maskspct\endcsname{0.3}
\expandafter\def\csname pn@speed@nH1024n1w8B256@vsdense\endcsname{25.76}
\expandafter\def\csname pn@speed@nH1024n1w8B256@vslive\endcsname{1.00}
\expandafter\def\csname pn@speed@nH1024n1w8B64@ms\endcsname{1.37}
\expandafter\def\csname pn@speed@nH1024n1w8B64@msamort\endcsname{1.38}
\expandafter\def\csname pn@speed@nH1024n1w8B64@maskspct\endcsname{0.5}
\expandafter\def\csname pn@speed@nH1024n1w8B64@vsdense\endcsname{18.06}
\expandafter\def\csname pn@speed@nH1024n1w8B64@vslive\endcsname{1.00}
\expandafter\def\csname pn@speed@nH1024n2w8B256@ms\endcsname{6.24}
\expandafter\def\csname pn@speed@nH1024n2w8B256@msamort\endcsname{6.26}
\expandafter\def\csname pn@speed@nH1024n2w8B256@maskspct\endcsname{0.2}
\expandafter\def\csname pn@speed@nH1024n2w8B256@vsdense\endcsname{11.25}
\expandafter\def\csname pn@speed@nH1024n2w8B256@vslive\endcsname{1.00}
\expandafter\def\csname pn@speed@nH1024n2w8B64@ms\endcsname{2.43}
\expandafter\def\csname pn@speed@nH1024n2w8B64@msamort\endcsname{2.44}
\expandafter\def\csname pn@speed@nH1024n2w8B64@maskspct\endcsname{0.5}
\expandafter\def\csname pn@speed@nH1024n2w8B64@vsdense\endcsname{10.22}
\expandafter\def\csname pn@speed@nH1024n2w8B64@vslive\endcsname{1.00}
\expandafter\def\csname pn@speed@nH1024n4w8B256@ms\endcsname{19.35}
\expandafter\def\csname pn@speed@nH1024n4w8B256@msamort\endcsname{19.37}
\expandafter\def\csname pn@speed@nH1024n4w8B256@maskspct\endcsname{0.1}
\expandafter\def\csname pn@speed@nH1024n4w8B256@vsdense\endcsname{3.63}
\expandafter\def\csname pn@speed@nH1024n4w8B256@vslive\endcsname{1.00}
\expandafter\def\csname pn@speed@nH1024n4w8B64@ms\endcsname{6.40}
\expandafter\def\csname pn@speed@nH1024n4w8B64@msamort\endcsname{6.43}
\expandafter\def\csname pn@speed@nH1024n4w8B64@maskspct\endcsname{0.4}
\expandafter\def\csname pn@speed@nH1024n4w8B64@vsdense\endcsname{3.88}
\expandafter\def\csname pn@speed@nH1024n4w8B64@vslive\endcsname{1.01}
\expandafter\def\csname pn@speed@nH2048n1w8B256@ms\endcsname{6.23}
\expandafter\def\csname pn@speed@nH2048n1w8B256@msamort\endcsname{6.26}
\expandafter\def\csname pn@speed@nH2048n1w8B256@maskspct\endcsname{0.3}
\expandafter\def\csname pn@speed@nH2048n1w8B256@vsdense\endcsname{44.99}
\expandafter\def\csname pn@speed@nH2048n1w8B256@vslive\endcsname{1.00}
\expandafter\def\csname pn@speed@nH2048n1w8B64@ms\endcsname{2.44}
\expandafter\def\csname pn@speed@nH2048n1w8B64@msamort\endcsname{2.46}
\expandafter\def\csname pn@speed@nH2048n1w8B64@maskspct\endcsname{0.9}
\expandafter\def\csname pn@speed@nH2048n1w8B64@vsdense\endcsname{46.68}
\expandafter\def\csname pn@speed@nH2048n1w8B64@vslive\endcsname{1.01}
\expandafter\def\csname pn@speed@nH2048n2w8B256@ms\endcsname{19.29}
\expandafter\def\csname pn@speed@nH2048n2w8B256@msamort\endcsname{19.33}
\expandafter\def\csname pn@speed@nH2048n2w8B256@maskspct\endcsname{0.2}
\expandafter\def\csname pn@speed@nH2048n2w8B256@vsdense\endcsname{14.56}
\expandafter\def\csname pn@speed@nH2048n2w8B256@vslive\endcsname{0.99}
\expandafter\def\csname pn@speed@nH2048n2w8B64@ms\endcsname{6.37}
\expandafter\def\csname pn@speed@nH2048n2w8B64@msamort\endcsname{6.42}
\expandafter\def\csname pn@speed@nH2048n2w8B64@maskspct\endcsname{0.7}
\expandafter\def\csname pn@speed@nH2048n2w8B64@vsdense\endcsname{17.90}
\expandafter\def\csname pn@speed@nH2048n2w8B64@vslive\endcsname{1.00}
\expandafter\def\csname pn@speed@nH2048n4w8B256@ms\endcsname{70.74}
\expandafter\def\csname pn@speed@nH2048n4w8B256@msamort\endcsname{70.84}
\expandafter\def\csname pn@speed@nH2048n4w8B256@maskspct\endcsname{0.1}
\expandafter\def\csname pn@speed@nH2048n4w8B256@vsdense\endcsname{3.97}
\expandafter\def\csname pn@speed@nH2048n4w8B256@vslive\endcsname{1.00}
\expandafter\def\csname pn@speed@nH2048n4w8B64@ms\endcsname{24.52}
\expandafter\def\csname pn@speed@nH2048n4w8B64@msamort\endcsname{24.62}
\expandafter\def\csname pn@speed@nH2048n4w8B64@maskspct\endcsname{0.4}
\expandafter\def\csname pn@speed@nH2048n4w8B64@vsdense\endcsname{4.67}
\expandafter\def\csname pn@speed@nH2048n4w8B64@vslive\endcsname{0.98}
\expandafter\def\csname pn@speed@nH256n2w8B256@ms\endcsname{1.60}
\expandafter\def\csname pn@speed@nH256n2w8B256@msamort\endcsname{1.60}
\expandafter\def\csname pn@speed@nH256n2w8B256@maskspct\endcsname{0.2}
\expandafter\def\csname pn@speed@nH256n2w8B256@vsdense\endcsname{3.88}
\expandafter\def\csname pn@speed@nH256n2w8B256@vslive\endcsname{1.00}
\expandafter\def\csname pn@speed@nH256n2w8B64@ms\endcsname{1.04}
\expandafter\def\csname pn@speed@nH256n2w8B64@msamort\endcsname{1.04}
\expandafter\def\csname pn@speed@nH256n2w8B64@maskspct\endcsname{0.2}
\expandafter\def\csname pn@speed@nH256n2w8B64@vsdense\endcsname{2.32}
\expandafter\def\csname pn@speed@nH256n2w8B64@vslive\endcsname{1.00}
\expandafter\def\csname pn@speed@nH256n4w8B256@ms\endcsname{2.71}
\expandafter\def\csname pn@speed@nH256n4w8B256@msamort\endcsname{2.71}
\expandafter\def\csname pn@speed@nH256n4w8B256@maskspct\endcsname{0.1}
\expandafter\def\csname pn@speed@nH256n4w8B256@vsdense\endcsname{2.29}
\expandafter\def\csname pn@speed@nH256n4w8B256@vslive\endcsname{1.00}
\expandafter\def\csname pn@speed@nH256n4w8B64@ms\endcsname{1.37}
\expandafter\def\csname pn@speed@nH256n4w8B64@msamort\endcsname{1.37}
\expandafter\def\csname pn@speed@nH256n4w8B64@maskspct\endcsname{0.2}
\expandafter\def\csname pn@speed@nH256n4w8B64@vsdense\endcsname{1.76}
\expandafter\def\csname pn@speed@nH256n4w8B64@vslive\endcsname{1.00}
\expandafter\def\csname pn@speed@nH512n1w8B256@ms\endcsname{1.59}
\expandafter\def\csname pn@speed@nH512n1w8B256@msamort\endcsname{1.60}
\expandafter\def\csname pn@speed@nH512n1w8B256@maskspct\endcsname{0.2}
\expandafter\def\csname pn@speed@nH512n1w8B256@vsdense\endcsname{12.16}
\expandafter\def\csname pn@speed@nH512n1w8B256@vslive\endcsname{1.00}
\expandafter\def\csname pn@speed@nH512n1w8B64@ms\endcsname{1.04}
\expandafter\def\csname pn@speed@nH512n1w8B64@msamort\endcsname{1.04}
\expandafter\def\csname pn@speed@nH512n1w8B64@maskspct\endcsname{0.3}
\expandafter\def\csname pn@speed@nH512n1w8B64@vsdense\endcsname{6.10}
\expandafter\def\csname pn@speed@nH512n1w8B64@vslive\endcsname{1.00}
\expandafter\def\csname pn@speed@nH512n2w8B256@ms\endcsname{2.71}
\expandafter\def\csname pn@speed@nH512n2w8B256@msamort\endcsname{2.71}
\expandafter\def\csname pn@speed@nH512n2w8B256@maskspct\endcsname{0.2}
\expandafter\def\csname pn@speed@nH512n2w8B256@vsdense\endcsname{7.16}
\expandafter\def\csname pn@speed@nH512n2w8B256@vslive\endcsname{1.00}
\expandafter\def\csname pn@speed@nH512n2w8B64@ms\endcsname{1.37}
\expandafter\def\csname pn@speed@nH512n2w8B64@msamort\endcsname{1.38}
\expandafter\def\csname pn@speed@nH512n2w8B64@maskspct\endcsname{0.3}
\expandafter\def\csname pn@speed@nH512n2w8B64@vsdense\endcsname{4.63}
\expandafter\def\csname pn@speed@nH512n2w8B64@vslive\endcsname{1.00}
\expandafter\def\csname pn@speed@nH512n4w8B256@ms\endcsname{6.21}
\expandafter\def\csname pn@speed@nH512n4w8B256@msamort\endcsname{6.22}
\expandafter\def\csname pn@speed@nH512n4w8B256@maskspct\endcsname{0.1}
\expandafter\def\csname pn@speed@nH512n4w8B256@vsdense\endcsname{3.12}
\expandafter\def\csname pn@speed@nH512n4w8B256@vslive\endcsname{1.00}
\expandafter\def\csname pn@speed@nH512n4w8B64@ms\endcsname{2.42}
\expandafter\def\csname pn@speed@nH512n4w8B64@msamort\endcsname{2.43}
\expandafter\def\csname pn@speed@nH512n4w8B64@maskspct\endcsname{0.3}
\expandafter\def\csname pn@speed@nH512n4w8B64@vsdense\endcsname{2.62}
\expandafter\def\csname pn@speed@nH512n4w8B64@vslive\endcsname{1.00}
\expandafter\def\csname pn@speed@nwH1024n1w1B256@ms\endcsname{2.00}
\expandafter\def\csname pn@speed@nwH1024n1w1B256@msamort\endcsname{2.01}
\expandafter\def\csname pn@speed@nwH1024n1w1B256@maskspct\endcsname{0.6}
\expandafter\def\csname pn@speed@nwH1024n1w1B256@vsdense\endcsname{35.03}
\expandafter\def\csname pn@speed@nwH1024n1w1B256@vslive\endcsname{0.74}
\expandafter\def\csname pn@speed@nwH1024n1w1B256@wgain\endcsname{1.36}
\expandafter\def\csname pn@speed@nwH1024n1w1B64@ms\endcsname{1.31}
\expandafter\def\csname pn@speed@nwH1024n1w1B64@msamort\endcsname{1.33}
\expandafter\def\csname pn@speed@nwH1024n1w1B64@maskspct\endcsname{0.9}
\expandafter\def\csname pn@speed@nwH1024n1w1B64@vsdense\endcsname{18.79}
\expandafter\def\csname pn@speed@nwH1024n1w1B64@vslive\endcsname{0.96}
\expandafter\def\csname pn@speed@nwH1024n1w1B64@wgain\endcsname{1.04}
\expandafter\def\csname pn@speed@nwH1024n1w2B256@ms\endcsname{2.33}
\expandafter\def\csname pn@speed@nwH1024n1w2B256@msamort\endcsname{2.34}
\expandafter\def\csname pn@speed@nwH1024n1w2B256@maskspct\endcsname{0.6}
\expandafter\def\csname pn@speed@nwH1024n1w2B256@vsdense\endcsname{30.04}
\expandafter\def\csname pn@speed@nwH1024n1w2B256@vslive\endcsname{0.86}
\expandafter\def\csname pn@speed@nwH1024n1w2B256@wgain\endcsname{1.17}
\expandafter\def\csname pn@speed@nwH1024n1w2B64@ms\endcsname{1.41}
\expandafter\def\csname pn@speed@nwH1024n1w2B64@msamort\endcsname{1.43}
\expandafter\def\csname pn@speed@nwH1024n1w2B64@maskspct\endcsname{1.0}
\expandafter\def\csname pn@speed@nwH1024n1w2B64@vsdense\endcsname{17.46}
\expandafter\def\csname pn@speed@nwH1024n1w2B64@vslive\endcsname{1.03}
\expandafter\def\csname pn@speed@nwH1024n1w2B64@wgain\endcsname{0.97}
\expandafter\def\csname pn@speed@nwH1024n1w4B256@ms\endcsname{2.85}
\expandafter\def\csname pn@speed@nwH1024n1w4B256@msamort\endcsname{2.87}
\expandafter\def\csname pn@speed@nwH1024n1w4B256@maskspct\endcsname{0.6}
\expandafter\def\csname pn@speed@nwH1024n1w4B256@vsdense\endcsname{24.54}
\expandafter\def\csname pn@speed@nwH1024n1w4B256@vslive\endcsname{1.05}
\expandafter\def\csname pn@speed@nwH1024n1w4B256@wgain\endcsname{0.96}
\expandafter\def\csname pn@speed@nwH1024n1w4B64@ms\endcsname{1.61}
\expandafter\def\csname pn@speed@nwH1024n1w4B64@msamort\endcsname{1.63}
\expandafter\def\csname pn@speed@nwH1024n1w4B64@maskspct\endcsname{1.0}
\expandafter\def\csname pn@speed@nwH1024n1w4B64@vsdense\endcsname{15.32}
\expandafter\def\csname pn@speed@nwH1024n1w4B64@vslive\endcsname{1.18}
\expandafter\def\csname pn@speed@nwH1024n1w4B64@wgain\endcsname{0.85}
\expandafter\def\csname pn@speed@nwH1024n2w1B256@ms\endcsname{3.36}
\expandafter\def\csname pn@speed@nwH1024n2w1B256@msamort\endcsname{3.38}
\expandafter\def\csname pn@speed@nwH1024n2w1B256@maskspct\endcsname{0.7}
\expandafter\def\csname pn@speed@nwH1024n2w1B256@vsdense\endcsname{20.81}
\expandafter\def\csname pn@speed@nwH1024n2w1B256@vslive\endcsname{0.54}
\expandafter\def\csname pn@speed@nwH1024n2w1B256@wgain\endcsname{1.86}
\expandafter\def\csname pn@speed@nwH1024n2w1B64@ms\endcsname{1.74}
\expandafter\def\csname pn@speed@nwH1024n2w1B64@msamort\endcsname{1.76}
\expandafter\def\csname pn@speed@nwH1024n2w1B64@maskspct\endcsname{1.3}
\expandafter\def\csname pn@speed@nwH1024n2w1B64@vsdense\endcsname{14.16}
\expandafter\def\csname pn@speed@nwH1024n2w1B64@vslive\endcsname{0.72}
\expandafter\def\csname pn@speed@nwH1024n2w1B64@wgain\endcsname{1.40}
\expandafter\def\csname pn@speed@nwH1024n2w2B256@ms\endcsname{4.42}
\expandafter\def\csname pn@speed@nwH1024n2w2B256@msamort\endcsname{4.46}
\expandafter\def\csname pn@speed@nwH1024n2w2B256@maskspct\endcsname{0.7}
\expandafter\def\csname pn@speed@nwH1024n2w2B256@vsdense\endcsname{15.80}
\expandafter\def\csname pn@speed@nwH1024n2w2B256@vslive\endcsname{0.71}
\expandafter\def\csname pn@speed@nwH1024n2w2B256@wgain\endcsname{1.41}
\expandafter\def\csname pn@speed@nwH1024n2w2B64@ms\endcsname{2.04}
\expandafter\def\csname pn@speed@nwH1024n2w2B64@msamort\endcsname{2.07}
\expandafter\def\csname pn@speed@nwH1024n2w2B64@maskspct\endcsname{1.6}
\expandafter\def\csname pn@speed@nwH1024n2w2B64@vsdense\endcsname{12.02}
\expandafter\def\csname pn@speed@nwH1024n2w2B64@vslive\endcsname{0.84}
\expandafter\def\csname pn@speed@nwH1024n2w2B64@wgain\endcsname{1.19}
\expandafter\def\csname pn@speed@nwH1024n2w4B256@ms\endcsname{6.43}
\expandafter\def\csname pn@speed@nwH1024n2w4B256@msamort\endcsname{6.47}
\expandafter\def\csname pn@speed@nwH1024n2w4B256@maskspct\endcsname{0.6}
\expandafter\def\csname pn@speed@nwH1024n2w4B256@vsdense\endcsname{10.88}
\expandafter\def\csname pn@speed@nwH1024n2w4B256@vslive\endcsname{1.03}
\expandafter\def\csname pn@speed@nwH1024n2w4B256@wgain\endcsname{0.97}
\expandafter\def\csname pn@speed@nwH1024n2w4B64@ms\endcsname{2.68}
\expandafter\def\csname pn@speed@nwH1024n2w4B64@msamort\endcsname{2.72}
\expandafter\def\csname pn@speed@nwH1024n2w4B64@maskspct\endcsname{1.5}
\expandafter\def\csname pn@speed@nwH1024n2w4B64@vsdense\endcsname{9.16}
\expandafter\def\csname pn@speed@nwH1024n2w4B64@vslive\endcsname{1.11}
\expandafter\def\csname pn@speed@nwH1024n2w4B64@wgain\endcsname{0.91}
\expandafter\def\csname pn@speed@nwH1024n4w1B256@ms\endcsname{8.38}
\expandafter\def\csname pn@speed@nwH1024n4w1B256@msamort\endcsname{8.44}
\expandafter\def\csname pn@speed@nwH1024n4w1B256@maskspct\endcsname{0.7}
\expandafter\def\csname pn@speed@nwH1024n4w1B256@vsdense\endcsname{8.34}
\expandafter\def\csname pn@speed@nwH1024n4w1B256@vslive\endcsname{0.43}
\expandafter\def\csname pn@speed@nwH1024n4w1B256@wgain\endcsname{2.31}
\expandafter\def\csname pn@speed@nwH1024n4w1B64@ms\endcsname{3.28}
\expandafter\def\csname pn@speed@nwH1024n4w1B64@msamort\endcsname{3.34}
\expandafter\def\csname pn@speed@nwH1024n4w1B64@maskspct\endcsname{1.8}
\expandafter\def\csname pn@speed@nwH1024n4w1B64@vsdense\endcsname{7.47}
\expandafter\def\csname pn@speed@nwH1024n4w1B64@vslive\endcsname{0.51}
\expandafter\def\csname pn@speed@nwH1024n4w1B64@wgain\endcsname{1.96}
\expandafter\def\csname pn@speed@nwH1024n4w2B256@ms\endcsname{11.04}
\expandafter\def\csname pn@speed@nwH1024n4w2B256@msamort\endcsname{11.14}
\expandafter\def\csname pn@speed@nwH1024n4w2B256@maskspct\endcsname{0.8}
\expandafter\def\csname pn@speed@nwH1024n4w2B256@vsdense\endcsname{6.32}
\expandafter\def\csname pn@speed@nwH1024n4w2B256@vslive\endcsname{0.57}
\expandafter\def\csname pn@speed@nwH1024n4w2B256@wgain\endcsname{1.75}
\expandafter\def\csname pn@speed@nwH1024n4w2B64@ms\endcsname{4.39}
\expandafter\def\csname pn@speed@nwH1024n4w2B64@msamort\endcsname{4.48}
\expandafter\def\csname pn@speed@nwH1024n4w2B64@maskspct\endcsname{2.0}
\expandafter\def\csname pn@speed@nwH1024n4w2B64@vsdense\endcsname{5.56}
\expandafter\def\csname pn@speed@nwH1024n4w2B64@vslive\endcsname{0.69}
\expandafter\def\csname pn@speed@nwH1024n4w2B64@wgain\endcsname{1.46}
\expandafter\def\csname pn@speed@nwH1024n4w4B256@ms\endcsname{17.88}
\expandafter\def\csname pn@speed@nwH1024n4w4B256@msamort\endcsname{18.00}
\expandafter\def\csname pn@speed@nwH1024n4w4B256@maskspct\endcsname{0.7}
\expandafter\def\csname pn@speed@nwH1024n4w4B256@vsdense\endcsname{3.91}
\expandafter\def\csname pn@speed@nwH1024n4w4B256@vslive\endcsname{0.92}
\expandafter\def\csname pn@speed@nwH1024n4w4B256@wgain\endcsname{1.08}
\expandafter\def\csname pn@speed@nwH1024n4w4B64@ms\endcsname{6.61}
\expandafter\def\csname pn@speed@nwH1024n4w4B64@msamort\endcsname{6.73}
\expandafter\def\csname pn@speed@nwH1024n4w4B64@maskspct\endcsname{1.8}
\expandafter\def\csname pn@speed@nwH1024n4w4B64@vsdense\endcsname{3.70}
\expandafter\def\csname pn@speed@nwH1024n4w4B64@vslive\endcsname{1.04}
\expandafter\def\csname pn@speed@nwH1024n4w4B64@wgain\endcsname{0.97}
\expandafter\def\csname pn@speed@nwH2048n1w1B256@ms\endcsname{3.36}
\expandafter\def\csname pn@speed@nwH2048n1w1B256@msamort\endcsname{3.39}
\expandafter\def\csname pn@speed@nwH2048n1w1B256@maskspct\endcsname{1.0}
\expandafter\def\csname pn@speed@nwH2048n1w1B256@vsdense\endcsname{82.90}
\expandafter\def\csname pn@speed@nwH2048n1w1B256@vslive\endcsname{0.54}
\expandafter\def\csname pn@speed@nwH2048n1w1B256@wgain\endcsname{1.86}
\expandafter\def\csname pn@speed@nwH2048n1w1B64@ms\endcsname{1.74}
\expandafter\def\csname pn@speed@nwH2048n1w1B64@msamort\endcsname{1.77}
\expandafter\def\csname pn@speed@nwH2048n1w1B64@maskspct\endcsname{2.0}
\expandafter\def\csname pn@speed@nwH2048n1w1B64@vsdense\endcsname{64.71}
\expandafter\def\csname pn@speed@nwH2048n1w1B64@vslive\endcsname{0.72}
\expandafter\def\csname pn@speed@nwH2048n1w1B64@wgain\endcsname{1.40}
\expandafter\def\csname pn@speed@nwH2048n1w2B256@ms\endcsname{4.13}
\expandafter\def\csname pn@speed@nwH2048n1w2B256@msamort\endcsname{4.17}
\expandafter\def\csname pn@speed@nwH2048n1w2B256@maskspct\endcsname{1.1}
\expandafter\def\csname pn@speed@nwH2048n1w2B256@vsdense\endcsname{67.44}
\expandafter\def\csname pn@speed@nwH2048n1w2B256@vslive\endcsname{0.66}
\expandafter\def\csname pn@speed@nwH2048n1w2B256@wgain\endcsname{1.51}
\expandafter\def\csname pn@speed@nwH2048n1w2B64@ms\endcsname{2.04}
\expandafter\def\csname pn@speed@nwH2048n1w2B64@msamort\endcsname{2.08}
\expandafter\def\csname pn@speed@nwH2048n1w2B64@maskspct\endcsname{2.1}
\expandafter\def\csname pn@speed@nwH2048n1w2B64@vsdense\endcsname{55.13}
\expandafter\def\csname pn@speed@nwH2048n1w2B64@vslive\endcsname{0.84}
\expandafter\def\csname pn@speed@nwH2048n1w2B64@wgain\endcsname{1.20}
\expandafter\def\csname pn@speed@nwH2048n1w4B256@ms\endcsname{5.97}
\expandafter\def\csname pn@speed@nwH2048n1w4B256@msamort\endcsname{6.02}
\expandafter\def\csname pn@speed@nwH2048n1w4B256@maskspct\endcsname{0.9}
\expandafter\def\csname pn@speed@nwH2048n1w4B256@vsdense\endcsname{46.76}
\expandafter\def\csname pn@speed@nwH2048n1w4B256@vslive\endcsname{0.96}
\expandafter\def\csname pn@speed@nwH2048n1w4B256@wgain\endcsname{1.04}
\expandafter\def\csname pn@speed@nwH2048n1w4B64@ms\endcsname{2.68}
\expandafter\def\csname pn@speed@nwH2048n1w4B64@msamort\endcsname{2.73}
\expandafter\def\csname pn@speed@nwH2048n1w4B64@maskspct\endcsname{1.9}
\expandafter\def\csname pn@speed@nwH2048n1w4B64@vsdense\endcsname{42.11}
\expandafter\def\csname pn@speed@nwH2048n1w4B64@vslive\endcsname{1.11}
\expandafter\def\csname pn@speed@nwH2048n1w4B64@wgain\endcsname{0.91}
\expandafter\def\csname pn@speed@nwH2048n2w1B256@ms\endcsname{7.89}
\expandafter\def\csname pn@speed@nwH2048n2w1B256@msamort\endcsname{7.97}
\expandafter\def\csname pn@speed@nwH2048n2w1B256@maskspct\endcsname{1.0}
\expandafter\def\csname pn@speed@nwH2048n2w1B256@vsdense\endcsname{35.31}
\expandafter\def\csname pn@speed@nwH2048n2w1B256@vslive\endcsname{0.41}
\expandafter\def\csname pn@speed@nwH2048n2w1B256@wgain\endcsname{2.44}
\expandafter\def\csname pn@speed@nwH2048n2w1B64@ms\endcsname{3.32}
\expandafter\def\csname pn@speed@nwH2048n2w1B64@msamort\endcsname{3.39}
\expandafter\def\csname pn@speed@nwH2048n2w1B64@maskspct\endcsname{2.3}
\expandafter\def\csname pn@speed@nwH2048n2w1B64@vsdense\endcsname{33.83}
\expandafter\def\csname pn@speed@nwH2048n2w1B64@vslive\endcsname{0.52}
\expandafter\def\csname pn@speed@nwH2048n2w1B64@wgain\endcsname{1.92}
\expandafter\def\csname pn@speed@nwH2048n2w2B256@ms\endcsname{11.30}
\expandafter\def\csname pn@speed@nwH2048n2w2B256@msamort\endcsname{11.41}
\expandafter\def\csname pn@speed@nwH2048n2w2B256@maskspct\endcsname{1.0}
\expandafter\def\csname pn@speed@nwH2048n2w2B256@vsdense\endcsname{24.66}
\expandafter\def\csname pn@speed@nwH2048n2w2B256@vslive\endcsname{0.58}
\expandafter\def\csname pn@speed@nwH2048n2w2B256@wgain\endcsname{1.71}
\expandafter\def\csname pn@speed@nwH2048n2w2B64@ms\endcsname{4.40}
\expandafter\def\csname pn@speed@nwH2048n2w2B64@msamort\endcsname{4.51}
\expandafter\def\csname pn@speed@nwH2048n2w2B64@maskspct\endcsname{2.5}
\expandafter\def\csname pn@speed@nwH2048n2w2B64@vsdense\endcsname{25.44}
\expandafter\def\csname pn@speed@nwH2048n2w2B64@vslive\endcsname{0.69}
\expandafter\def\csname pn@speed@nwH2048n2w2B64@wgain\endcsname{1.45}
\expandafter\def\csname pn@speed@nwH2048n2w4B256@ms\endcsname{20.85}
\expandafter\def\csname pn@speed@nwH2048n2w4B256@msamort\endcsname{20.99}
\expandafter\def\csname pn@speed@nwH2048n2w4B256@maskspct\endcsname{0.7}
\expandafter\def\csname pn@speed@nwH2048n2w4B256@vsdense\endcsname{13.41}
\expandafter\def\csname pn@speed@nwH2048n2w4B256@vslive\endcsname{1.07}
\expandafter\def\csname pn@speed@nwH2048n2w4B256@wgain\endcsname{0.93}
\expandafter\def\csname pn@speed@nwH2048n2w4B64@ms\endcsname{6.67}
\expandafter\def\csname pn@speed@nwH2048n2w4B64@msamort\endcsname{6.81}
\expandafter\def\csname pn@speed@nwH2048n2w4B64@maskspct\endcsname{2.0}
\expandafter\def\csname pn@speed@nwH2048n2w4B64@vsdense\endcsname{16.87}
\expandafter\def\csname pn@speed@nwH2048n2w4B64@vslive\endcsname{1.05}
\expandafter\def\csname pn@speed@nwH2048n2w4B64@wgain\endcsname{0.96}
\expandafter\def\csname pn@speed@nwH2048n4w1B256@ms\endcsname{30.43}
\expandafter\def\csname pn@speed@nwH2048n4w1B256@msamort\endcsname{30.64}
\expandafter\def\csname pn@speed@nwH2048n4w1B256@maskspct\endcsname{0.7}
\expandafter\def\csname pn@speed@nwH2048n4w1B256@vsdense\endcsname{9.18}
\expandafter\def\csname pn@speed@nwH2048n4w1B256@vslive\endcsname{0.43}
\expandafter\def\csname pn@speed@nwH2048n4w1B256@wgain\endcsname{2.32}
\expandafter\def\csname pn@speed@nwH2048n4w1B64@ms\endcsname{12.97}
\expandafter\def\csname pn@speed@nwH2048n4w1B64@msamort\endcsname{13.19}
\expandafter\def\csname pn@speed@nwH2048n4w1B64@maskspct\endcsname{1.6}
\expandafter\def\csname pn@speed@nwH2048n4w1B64@vsdense\endcsname{8.71}
\expandafter\def\csname pn@speed@nwH2048n4w1B64@vslive\endcsname{0.52}
\expandafter\def\csname pn@speed@nwH2048n4w1B64@wgain\endcsname{1.89}
\expandafter\def\csname pn@speed@nwH2048n4w2B256@ms\endcsname{44.80}
\expandafter\def\csname pn@speed@nwH2048n4w2B256@msamort\endcsname{45.13}
\expandafter\def\csname pn@speed@nwH2048n4w2B256@maskspct\endcsname{0.7}
\expandafter\def\csname pn@speed@nwH2048n4w2B256@vsdense\endcsname{6.24}
\expandafter\def\csname pn@speed@nwH2048n4w2B256@vslive\endcsname{0.64}
\expandafter\def\csname pn@speed@nwH2048n4w2B256@wgain\endcsname{1.58}
\expandafter\def\csname pn@speed@nwH2048n4w2B64@ms\endcsname{16.49}
\expandafter\def\csname pn@speed@nwH2048n4w2B64@msamort\endcsname{16.82}
\expandafter\def\csname pn@speed@nwH2048n4w2B64@maskspct\endcsname{2.0}
\expandafter\def\csname pn@speed@nwH2048n4w2B64@vsdense\endcsname{6.83}
\expandafter\def\csname pn@speed@nwH2048n4w2B64@vslive\endcsname{0.66}
\expandafter\def\csname pn@speed@nwH2048n4w2B64@wgain\endcsname{1.49}
\expandafter\def\csname pn@speed@nwH2048n4w4B256@ms\endcsname{64.62}
\expandafter\def\csname pn@speed@nwH2048n4w4B256@msamort\endcsname{65.05}
\expandafter\def\csname pn@speed@nwH2048n4w4B256@maskspct\endcsname{0.7}
\expandafter\def\csname pn@speed@nwH2048n4w4B256@vsdense\endcsname{4.33}
\expandafter\def\csname pn@speed@nwH2048n4w4B256@vslive\endcsname{0.92}
\expandafter\def\csname pn@speed@nwH2048n4w4B256@wgain\endcsname{1.09}
\expandafter\def\csname pn@speed@nwH2048n4w4B64@ms\endcsname{24.96}
\expandafter\def\csname pn@speed@nwH2048n4w4B64@msamort\endcsname{25.39}
\expandafter\def\csname pn@speed@nwH2048n4w4B64@maskspct\endcsname{1.7}
\expandafter\def\csname pn@speed@nwH2048n4w4B64@vsdense\endcsname{4.52}
\expandafter\def\csname pn@speed@nwH2048n4w4B64@vslive\endcsname{1.00}
\expandafter\def\csname pn@speed@nwH2048n4w4B64@wgain\endcsname{0.98}
\expandafter\def\csname pn@speed@nwH256n2w1B256@ms\endcsname{1.56}
\expandafter\def\csname pn@speed@nwH256n2w1B256@msamort\endcsname{1.56}
\expandafter\def\csname pn@speed@nwH256n2w1B256@maskspct\endcsname{0.3}
\expandafter\def\csname pn@speed@nwH256n2w1B256@vsdense\endcsname{3.98}
\expandafter\def\csname pn@speed@nwH256n2w1B256@vslive\endcsname{0.98}
\expandafter\def\csname pn@speed@nwH256n2w1B256@wgain\endcsname{1.03}
\expandafter\def\csname pn@speed@nwH256n2w1B64@ms\endcsname{1.16}
\expandafter\def\csname pn@speed@nwH256n2w1B64@msamort\endcsname{1.16}
\expandafter\def\csname pn@speed@nwH256n2w1B64@maskspct\endcsname{0.4}
\expandafter\def\csname pn@speed@nwH256n2w1B64@vsdense\endcsname{2.08}
\expandafter\def\csname pn@speed@nwH256n2w1B64@vslive\endcsname{1.12}
\expandafter\def\csname pn@speed@nwH256n2w1B64@wgain\endcsname{0.90}
\expandafter\def\csname pn@speed@nwH256n2w2B256@ms\endcsname{1.66}
\expandafter\def\csname pn@speed@nwH256n2w2B256@msamort\endcsname{1.67}
\expandafter\def\csname pn@speed@nwH256n2w2B256@maskspct\endcsname{0.3}
\expandafter\def\csname pn@speed@nwH256n2w2B256@vsdense\endcsname{3.73}
\expandafter\def\csname pn@speed@nwH256n2w2B256@vslive\endcsname{1.04}
\expandafter\def\csname pn@speed@nwH256n2w2B256@wgain\endcsname{0.96}
\expandafter\def\csname pn@speed@nwH256n2w2B64@ms\endcsname{1.20}
\expandafter\def\csname pn@speed@nwH256n2w2B64@msamort\endcsname{1.20}
\expandafter\def\csname pn@speed@nwH256n2w2B64@maskspct\endcsname{0.5}
\expandafter\def\csname pn@speed@nwH256n2w2B64@vsdense\endcsname{2.01}
\expandafter\def\csname pn@speed@nwH256n2w2B64@vslive\endcsname{1.15}
\expandafter\def\csname pn@speed@nwH256n2w2B64@wgain\endcsname{0.87}
\expandafter\def\csname pn@speed@nwH256n2w4B256@ms\endcsname{1.85}
\expandafter\def\csname pn@speed@nwH256n2w4B256@msamort\endcsname{1.86}
\expandafter\def\csname pn@speed@nwH256n2w4B256@maskspct\endcsname{0.4}
\expandafter\def\csname pn@speed@nwH256n2w4B256@vsdense\endcsname{3.34}
\expandafter\def\csname pn@speed@nwH256n2w4B256@vslive\endcsname{1.16}
\expandafter\def\csname pn@speed@nwH256n2w4B256@wgain\endcsname{0.86}
\expandafter\def\csname pn@speed@nwH256n2w4B64@ms\endcsname{1.27}
\expandafter\def\csname pn@speed@nwH256n2w4B64@msamort\endcsname{1.28}
\expandafter\def\csname pn@speed@nwH256n2w4B64@maskspct\endcsname{0.5}
\expandafter\def\csname pn@speed@nwH256n2w4B64@vsdense\endcsname{1.90}
\expandafter\def\csname pn@speed@nwH256n2w4B64@vslive\endcsname{1.22}
\expandafter\def\csname pn@speed@nwH256n2w4B64@wgain\endcsname{0.82}
\expandafter\def\csname pn@speed@nwH256n4w1B256@ms\endcsname{2.00}
\expandafter\def\csname pn@speed@nwH256n4w1B256@msamort\endcsname{2.00}
\expandafter\def\csname pn@speed@nwH256n4w1B256@maskspct\endcsname{0.4}
\expandafter\def\csname pn@speed@nwH256n4w1B256@vsdense\endcsname{3.10}
\expandafter\def\csname pn@speed@nwH256n4w1B256@vslive\endcsname{0.74}
\expandafter\def\csname pn@speed@nwH256n4w1B256@wgain\endcsname{1.36}
\expandafter\def\csname pn@speed@nwH256n4w1B64@ms\endcsname{1.31}
\expandafter\def\csname pn@speed@nwH256n4w1B64@msamort\endcsname{1.32}
\expandafter\def\csname pn@speed@nwH256n4w1B64@maskspct\endcsname{0.6}
\expandafter\def\csname pn@speed@nwH256n4w1B64@vsdense\endcsname{1.83}
\expandafter\def\csname pn@speed@nwH256n4w1B64@vslive\endcsname{0.96}
\expandafter\def\csname pn@speed@nwH256n4w1B64@wgain\endcsname{1.04}
\expandafter\def\csname pn@speed@nwH256n4w2B256@ms\endcsname{2.33}
\expandafter\def\csname pn@speed@nwH256n4w2B256@msamort\endcsname{2.34}
\expandafter\def\csname pn@speed@nwH256n4w2B256@maskspct\endcsname{0.4}
\expandafter\def\csname pn@speed@nwH256n4w2B256@vsdense\endcsname{2.65}
\expandafter\def\csname pn@speed@nwH256n4w2B256@vslive\endcsname{0.86}
\expandafter\def\csname pn@speed@nwH256n4w2B256@wgain\endcsname{1.16}
\expandafter\def\csname pn@speed@nwH256n4w2B64@ms\endcsname{1.41}
\expandafter\def\csname pn@speed@nwH256n4w2B64@msamort\endcsname{1.42}
\expandafter\def\csname pn@speed@nwH256n4w2B64@maskspct\endcsname{0.7}
\expandafter\def\csname pn@speed@nwH256n4w2B64@vsdense\endcsname{1.70}
\expandafter\def\csname pn@speed@nwH256n4w2B64@vslive\endcsname{1.03}
\expandafter\def\csname pn@speed@nwH256n4w2B64@wgain\endcsname{0.97}
\expandafter\def\csname pn@speed@nwH256n4w4B256@ms\endcsname{3.11}
\expandafter\def\csname pn@speed@nwH256n4w4B256@msamort\endcsname{3.12}
\expandafter\def\csname pn@speed@nwH256n4w4B256@maskspct\endcsname{0.4}
\expandafter\def\csname pn@speed@nwH256n4w4B256@vsdense\endcsname{1.99}
\expandafter\def\csname pn@speed@nwH256n4w4B256@vslive\endcsname{1.14}
\expandafter\def\csname pn@speed@nwH256n4w4B256@wgain\endcsname{0.87}
\expandafter\def\csname pn@speed@nwH256n4w4B64@ms\endcsname{1.61}
\expandafter\def\csname pn@speed@nwH256n4w4B64@msamort\endcsname{1.62}
\expandafter\def\csname pn@speed@nwH256n4w4B64@maskspct\endcsname{0.8}
\expandafter\def\csname pn@speed@nwH256n4w4B64@vsdense\endcsname{1.49}
\expandafter\def\csname pn@speed@nwH256n4w4B64@vslive\endcsname{1.18}
\expandafter\def\csname pn@speed@nwH256n4w4B64@wgain\endcsname{0.85}
\expandafter\def\csname pn@speed@nwH512n1w1B256@ms\endcsname{1.58}
\expandafter\def\csname pn@speed@nwH512n1w1B256@msamort\endcsname{1.58}
\expandafter\def\csname pn@speed@nwH512n1w1B256@maskspct\endcsname{0.3}
\expandafter\def\csname pn@speed@nwH512n1w1B256@vsdense\endcsname{12.29}
\expandafter\def\csname pn@speed@nwH512n1w1B256@vslive\endcsname{0.99}
\expandafter\def\csname pn@speed@nwH512n1w1B256@wgain\endcsname{1.01}
\expandafter\def\csname pn@speed@nwH512n1w1B64@ms\endcsname{1.16}
\expandafter\def\csname pn@speed@nwH512n1w1B64@msamort\endcsname{1.16}
\expandafter\def\csname pn@speed@nwH512n1w1B64@maskspct\endcsname{0.5}
\expandafter\def\csname pn@speed@nwH512n1w1B64@vsdense\endcsname{5.48}
\expandafter\def\csname pn@speed@nwH512n1w1B64@vslive\endcsname{1.11}
\expandafter\def\csname pn@speed@nwH512n1w1B64@wgain\endcsname{0.90}
\expandafter\def\csname pn@speed@nwH512n1w2B256@ms\endcsname{1.69}
\expandafter\def\csname pn@speed@nwH512n1w2B256@msamort\endcsname{1.70}
\expandafter\def\csname pn@speed@nwH512n1w2B256@maskspct\endcsname{0.4}
\expandafter\def\csname pn@speed@nwH512n1w2B256@vsdense\endcsname{11.43}
\expandafter\def\csname pn@speed@nwH512n1w2B256@vslive\endcsname{1.06}
\expandafter\def\csname pn@speed@nwH512n1w2B256@wgain\endcsname{0.94}
\expandafter\def\csname pn@speed@nwH512n1w2B64@ms\endcsname{1.20}
\expandafter\def\csname pn@speed@nwH512n1w2B64@msamort\endcsname{1.20}
\expandafter\def\csname pn@speed@nwH512n1w2B64@maskspct\endcsname{0.5}
\expandafter\def\csname pn@speed@nwH512n1w2B64@vsdense\endcsname{5.30}
\expandafter\def\csname pn@speed@nwH512n1w2B64@vslive\endcsname{1.15}
\expandafter\def\csname pn@speed@nwH512n1w2B64@wgain\endcsname{0.87}
\expandafter\def\csname pn@speed@nwH512n1w4B256@ms\endcsname{1.90}
\expandafter\def\csname pn@speed@nwH512n1w4B256@msamort\endcsname{1.90}
\expandafter\def\csname pn@speed@nwH512n1w4B256@maskspct\endcsname{0.4}
\expandafter\def\csname pn@speed@nwH512n1w4B256@vsdense\endcsname{10.20}
\expandafter\def\csname pn@speed@nwH512n1w4B256@vslive\endcsname{1.19}
\expandafter\def\csname pn@speed@nwH512n1w4B256@wgain\endcsname{0.84}
\expandafter\def\csname pn@speed@nwH512n1w4B64@ms\endcsname{1.27}
\expandafter\def\csname pn@speed@nwH512n1w4B64@msamort\endcsname{1.27}
\expandafter\def\csname pn@speed@nwH512n1w4B64@maskspct\endcsname{0.6}
\expandafter\def\csname pn@speed@nwH512n1w4B64@vsdense\endcsname{5.00}
\expandafter\def\csname pn@speed@nwH512n1w4B64@vslive\endcsname{1.22}
\expandafter\def\csname pn@speed@nwH512n1w4B64@wgain\endcsname{0.82}
\expandafter\def\csname pn@speed@nwH512n2w1B256@ms\endcsname{2.03}
\expandafter\def\csname pn@speed@nwH512n2w1B256@msamort\endcsname{2.04}
\expandafter\def\csname pn@speed@nwH512n2w1B256@maskspct\endcsname{0.4}
\expandafter\def\csname pn@speed@nwH512n2w1B256@vsdense\endcsname{9.53}
\expandafter\def\csname pn@speed@nwH512n2w1B256@vslive\endcsname{0.75}
\expandafter\def\csname pn@speed@nwH512n2w1B256@wgain\endcsname{1.34}
\expandafter\def\csname pn@speed@nwH512n2w1B64@ms\endcsname{1.31}
\expandafter\def\csname pn@speed@nwH512n2w1B64@msamort\endcsname{1.32}
\expandafter\def\csname pn@speed@nwH512n2w1B64@maskspct\endcsname{0.7}
\expandafter\def\csname pn@speed@nwH512n2w1B64@vsdense\endcsname{4.83}
\expandafter\def\csname pn@speed@nwH512n2w1B64@vslive\endcsname{0.96}
\expandafter\def\csname pn@speed@nwH512n2w1B64@wgain\endcsname{1.05}
\expandafter\def\csname pn@speed@nwH512n2w2B256@ms\endcsname{2.28}
\expandafter\def\csname pn@speed@nwH512n2w2B256@msamort\endcsname{2.30}
\expandafter\def\csname pn@speed@nwH512n2w2B256@maskspct\endcsname{0.5}
\expandafter\def\csname pn@speed@nwH512n2w2B256@vsdense\endcsname{8.46}
\expandafter\def\csname pn@speed@nwH512n2w2B256@vslive\endcsname{0.84}
\expandafter\def\csname pn@speed@nwH512n2w2B256@wgain\endcsname{1.19}
\expandafter\def\csname pn@speed@nwH512n2w2B64@ms\endcsname{1.41}
\expandafter\def\csname pn@speed@nwH512n2w2B64@msamort\endcsname{1.43}
\expandafter\def\csname pn@speed@nwH512n2w2B64@maskspct\endcsname{0.8}
\expandafter\def\csname pn@speed@nwH512n2w2B64@vsdense\endcsname{4.47}
\expandafter\def\csname pn@speed@nwH512n2w2B64@vslive\endcsname{1.03}
\expandafter\def\csname pn@speed@nwH512n2w2B64@wgain\endcsname{0.97}
\expandafter\def\csname pn@speed@nwH512n2w4B256@ms\endcsname{2.84}
\expandafter\def\csname pn@speed@nwH512n2w4B256@msamort\endcsname{2.86}
\expandafter\def\csname pn@speed@nwH512n2w4B256@maskspct\endcsname{0.5}
\expandafter\def\csname pn@speed@nwH512n2w4B256@vsdense\endcsname{6.80}
\expandafter\def\csname pn@speed@nwH512n2w4B256@vslive\endcsname{1.05}
\expandafter\def\csname pn@speed@nwH512n2w4B256@wgain\endcsname{0.95}
\expandafter\def\csname pn@speed@nwH512n2w4B64@ms\endcsname{1.60}
\expandafter\def\csname pn@speed@nwH512n2w4B64@msamort\endcsname{1.62}
\expandafter\def\csname pn@speed@nwH512n2w4B64@maskspct\endcsname{0.9}
\expandafter\def\csname pn@speed@nwH512n2w4B64@vsdense\endcsname{3.94}
\expandafter\def\csname pn@speed@nwH512n2w4B64@vslive\endcsname{1.17}
\expandafter\def\csname pn@speed@nwH512n2w4B64@wgain\endcsname{0.86}
\expandafter\def\csname pn@speed@nwH512n4w1B256@ms\endcsname{3.36}
\expandafter\def\csname pn@speed@nwH512n4w1B256@msamort\endcsname{3.37}
\expandafter\def\csname pn@speed@nwH512n4w1B256@maskspct\endcsname{0.5}
\expandafter\def\csname pn@speed@nwH512n4w1B256@vsdense\endcsname{5.76}
\expandafter\def\csname pn@speed@nwH512n4w1B256@vslive\endcsname{0.54}
\expandafter\def\csname pn@speed@nwH512n4w1B256@wgain\endcsname{1.85}
\expandafter\def\csname pn@speed@nwH512n4w1B64@ms\endcsname{1.74}
\expandafter\def\csname pn@speed@nwH512n4w1B64@msamort\endcsname{1.76}
\expandafter\def\csname pn@speed@nwH512n4w1B64@maskspct\endcsname{1.1}
\expandafter\def\csname pn@speed@nwH512n4w1B64@vsdense\endcsname{3.63}
\expandafter\def\csname pn@speed@nwH512n4w1B64@vslive\endcsname{0.72}
\expandafter\def\csname pn@speed@nwH512n4w1B64@wgain\endcsname{1.39}
\expandafter\def\csname pn@speed@nwH512n4w2B256@ms\endcsname{4.14}
\expandafter\def\csname pn@speed@nwH512n4w2B256@msamort\endcsname{4.17}
\expandafter\def\csname pn@speed@nwH512n4w2B256@maskspct\endcsname{0.7}
\expandafter\def\csname pn@speed@nwH512n4w2B256@vsdense\endcsname{4.66}
\expandafter\def\csname pn@speed@nwH512n4w2B256@vslive\endcsname{0.67}
\expandafter\def\csname pn@speed@nwH512n4w2B256@wgain\endcsname{1.50}
\expandafter\def\csname pn@speed@nwH512n4w2B64@ms\endcsname{2.04}
\expandafter\def\csname pn@speed@nwH512n4w2B64@msamort\endcsname{2.06}
\expandafter\def\csname pn@speed@nwH512n4w2B64@maskspct\endcsname{1.4}
\expandafter\def\csname pn@speed@nwH512n4w2B64@vsdense\endcsname{3.09}
\expandafter\def\csname pn@speed@nwH512n4w2B64@vslive\endcsname{0.84}
\expandafter\def\csname pn@speed@nwH512n4w2B64@wgain\endcsname{1.19}
\expandafter\def\csname pn@speed@nwH512n4w4B256@ms\endcsname{6.01}
\expandafter\def\csname pn@speed@nwH512n4w4B256@msamort\endcsname{6.04}
\expandafter\def\csname pn@speed@nwH512n4w4B256@maskspct\endcsname{0.6}
\expandafter\def\csname pn@speed@nwH512n4w4B256@vsdense\endcsname{3.21}
\expandafter\def\csname pn@speed@nwH512n4w4B256@vslive\endcsname{0.97}
\expandafter\def\csname pn@speed@nwH512n4w4B256@wgain\endcsname{1.03}
\expandafter\def\csname pn@speed@nwH512n4w4B64@ms\endcsname{2.68}
\expandafter\def\csname pn@speed@nwH512n4w4B64@msamort\endcsname{2.71}
\expandafter\def\csname pn@speed@nwH512n4w4B64@maskspct\endcsname{1.3}
\expandafter\def\csname pn@speed@nwH512n4w4B64@vsdense\endcsname{2.35}
\expandafter\def\csname pn@speed@nwH512n4w4B64@vslive\endcsname{1.11}
\expandafter\def\csname pn@speed@nwH512n4w4B64@wgain\endcsname{0.90}
\expandafter\def\csname pn@speed@wH1024n8w1B256@ms\endcsname{28.80}
\expandafter\def\csname pn@speed@wH1024n8w1B256@msamort\endcsname{28.86}
\expandafter\def\csname pn@speed@wH1024n8w1B256@maskspct\endcsname{0.2}
\expandafter\def\csname pn@speed@wH1024n8w1B256@vsdense\endcsname{2.44}
\expandafter\def\csname pn@speed@wH1024n8w1B256@vslive\endcsname{0.41}
\expandafter\def\csname pn@speed@wH1024n8w1B256@wgain\endcsname{2.44}
\expandafter\def\csname pn@speed@wH1024n8w1B64@ms\endcsname{12.71}
\expandafter\def\csname pn@speed@wH1024n8w1B64@msamort\endcsname{12.77}
\expandafter\def\csname pn@speed@wH1024n8w1B64@maskspct\endcsname{0.5}
\expandafter\def\csname pn@speed@wH1024n8w1B64@vsdense\endcsname{1.95}
\expandafter\def\csname pn@speed@wH1024n8w1B64@vslive\endcsname{0.51}
\expandafter\def\csname pn@speed@wH1024n8w1B64@wgain\endcsname{1.96}
\expandafter\def\csname pn@speed@wH1024n8w2B256@ms\endcsname{39.99}
\expandafter\def\csname pn@speed@wH1024n8w2B256@msamort\endcsname{40.11}
\expandafter\def\csname pn@speed@wH1024n8w2B256@maskspct\endcsname{0.3}
\expandafter\def\csname pn@speed@wH1024n8w2B256@vsdense\endcsname{1.76}
\expandafter\def\csname pn@speed@wH1024n8w2B256@vslive\endcsname{0.57}
\expandafter\def\csname pn@speed@wH1024n8w2B256@wgain\endcsname{1.76}
\expandafter\def\csname pn@speed@wH1024n8w2B64@ms\endcsname{16.28}
\expandafter\def\csname pn@speed@wH1024n8w2B64@msamort\endcsname{16.40}
\expandafter\def\csname pn@speed@wH1024n8w2B64@maskspct\endcsname{0.7}
\expandafter\def\csname pn@speed@wH1024n8w2B64@vsdense\endcsname{1.52}
\expandafter\def\csname pn@speed@wH1024n8w2B64@vslive\endcsname{0.65}
\expandafter\def\csname pn@speed@wH1024n8w2B64@wgain\endcsname{1.53}
\expandafter\def\csname pn@speed@wH1024n8w4B256@ms\endcsname{67.70}
\expandafter\def\csname pn@speed@wH1024n8w4B256@msamort\endcsname{67.86}
\expandafter\def\csname pn@speed@wH1024n8w4B256@maskspct\endcsname{0.2}
\expandafter\def\csname pn@speed@wH1024n8w4B256@vsdense\endcsname{1.04}
\expandafter\def\csname pn@speed@wH1024n8w4B256@vslive\endcsname{0.96}
\expandafter\def\csname pn@speed@wH1024n8w4B256@wgain\endcsname{1.04}
\expandafter\def\csname pn@speed@wH1024n8w4B64@ms\endcsname{25.17}
\expandafter\def\csname pn@speed@wH1024n8w4B64@msamort\endcsname{25.34}
\expandafter\def\csname pn@speed@wH1024n8w4B64@maskspct\endcsname{0.7}
\expandafter\def\csname pn@speed@wH1024n8w4B64@vsdense\endcsname{0.98}
\expandafter\def\csname pn@speed@wH1024n8w4B64@vslive\endcsname{1.01}
\expandafter\def\csname pn@speed@wH1024n8w4B64@wgain\endcsname{0.99}
\expandafter\def\csname pn@speed@wH128n8w1B256@ms\endcsname{1.99}
\expandafter\def\csname pn@speed@wH128n8w1B256@msamort\endcsname{2.00}
\expandafter\def\csname pn@speed@wH128n8w1B256@maskspct\endcsname{0.1}
\expandafter\def\csname pn@speed@wH128n8w1B256@vsdense\endcsname{1.36}
\expandafter\def\csname pn@speed@wH128n8w1B256@vslive\endcsname{0.73}
\expandafter\def\csname pn@speed@wH128n8w1B256@wgain\endcsname{1.36}
\expandafter\def\csname pn@speed@wH128n8w1B64@ms\endcsname{1.31}
\expandafter\def\csname pn@speed@wH128n8w1B64@msamort\endcsname{1.31}
\expandafter\def\csname pn@speed@wH128n8w1B64@maskspct\endcsname{0.1}
\expandafter\def\csname pn@speed@wH128n8w1B64@vsdense\endcsname{1.04}
\expandafter\def\csname pn@speed@wH128n8w1B64@vslive\endcsname{0.96}
\expandafter\def\csname pn@speed@wH128n8w1B64@wgain\endcsname{1.05}
\expandafter\def\csname pn@speed@wH128n8w2B256@ms\endcsname{2.29}
\expandafter\def\csname pn@speed@wH128n8w2B256@msamort\endcsname{2.29}
\expandafter\def\csname pn@speed@wH128n8w2B256@maskspct\endcsname{0.2}
\expandafter\def\csname pn@speed@wH128n8w2B256@vsdense\endcsname{1.18}
\expandafter\def\csname pn@speed@wH128n8w2B256@vslive\endcsname{0.84}
\expandafter\def\csname pn@speed@wH128n8w2B256@wgain\endcsname{1.19}
\expandafter\def\csname pn@speed@wH128n8w2B64@ms\endcsname{1.41}
\expandafter\def\csname pn@speed@wH128n8w2B64@msamort\endcsname{1.42}
\expandafter\def\csname pn@speed@wH128n8w2B64@maskspct\endcsname{0.2}
\expandafter\def\csname pn@speed@wH128n8w2B64@vsdense\endcsname{0.97}
\expandafter\def\csname pn@speed@wH128n8w2B64@vslive\endcsname{1.03}
\expandafter\def\csname pn@speed@wH128n8w2B64@wgain\endcsname{0.97}
\expandafter\def\csname pn@speed@wH128n8w4B256@ms\endcsname{2.84}
\expandafter\def\csname pn@speed@wH128n8w4B256@msamort\endcsname{2.85}
\expandafter\def\csname pn@speed@wH128n8w4B256@maskspct\endcsname{0.2}
\expandafter\def\csname pn@speed@wH128n8w4B256@vsdense\endcsname{0.95}
\expandafter\def\csname pn@speed@wH128n8w4B256@vslive\endcsname{1.05}
\expandafter\def\csname pn@speed@wH128n8w4B256@wgain\endcsname{0.95}
\expandafter\def\csname pn@speed@wH128n8w4B64@ms\endcsname{1.61}
\expandafter\def\csname pn@speed@wH128n8w4B64@msamort\endcsname{1.61}
\expandafter\def\csname pn@speed@wH128n8w4B64@maskspct\endcsname{0.3}
\expandafter\def\csname pn@speed@wH128n8w4B64@vsdense\endcsname{0.85}
\expandafter\def\csname pn@speed@wH128n8w4B64@vslive\endcsname{1.18}
\expandafter\def\csname pn@speed@wH128n8w4B64@wgain\endcsname{0.85}
\expandafter\def\csname pn@speed@wH2048n8w1B256@ms\endcsname{118.33}
\expandafter\def\csname pn@speed@wH2048n8w1B256@msamort\endcsname{118.59}
\expandafter\def\csname pn@speed@wH2048n8w1B256@maskspct\endcsname{0.2}
\expandafter\def\csname pn@speed@wH2048n8w1B256@vsdense\endcsname{2.37}
\expandafter\def\csname pn@speed@wH2048n8w1B256@vslive\endcsname{0.42}
\expandafter\def\csname pn@speed@wH2048n8w1B256@wgain\endcsname{2.38}
\expandafter\def\csname pn@speed@wH2048n8w1B64@ms\endcsname{63.49}
\expandafter\def\csname pn@speed@wH2048n8w1B64@msamort\endcsname{63.77}
\expandafter\def\csname pn@speed@wH2048n8w1B64@maskspct\endcsname{0.4}
\expandafter\def\csname pn@speed@wH2048n8w1B64@vsdense\endcsname{1.80}
\expandafter\def\csname pn@speed@wH2048n8w1B64@vslive\endcsname{0.55}
\expandafter\def\csname pn@speed@wH2048n8w1B64@wgain\endcsname{1.81}
\expandafter\def\csname pn@speed@wH2048n8w2B256@ms\endcsname{177.59}
\expandafter\def\csname pn@speed@wH2048n8w2B256@msamort\endcsname{178.05}
\expandafter\def\csname pn@speed@wH2048n8w2B256@maskspct\endcsname{0.3}
\expandafter\def\csname pn@speed@wH2048n8w2B256@vsdense\endcsname{1.58}
\expandafter\def\csname pn@speed@wH2048n8w2B256@vslive\endcsname{0.63}
\expandafter\def\csname pn@speed@wH2048n8w2B256@wgain\endcsname{1.58}
\expandafter\def\csname pn@speed@wH2048n8w2B64@ms\endcsname{77.15}
\expandafter\def\csname pn@speed@wH2048n8w2B64@msamort\endcsname{77.62}
\expandafter\def\csname pn@speed@wH2048n8w2B64@maskspct\endcsname{0.6}
\expandafter\def\csname pn@speed@wH2048n8w2B64@vsdense\endcsname{1.48}
\expandafter\def\csname pn@speed@wH2048n8w2B64@vslive\endcsname{0.67}
\expandafter\def\csname pn@speed@wH2048n8w2B64@wgain\endcsname{1.49}
\expandafter\def\csname pn@speed@wH2048n8w4B256@ms\endcsname{297.22}
\expandafter\def\csname pn@speed@wH2048n8w4B256@msamort\endcsname{297.87}
\expandafter\def\csname pn@speed@wH2048n8w4B256@maskspct\endcsname{0.2}
\expandafter\def\csname pn@speed@wH2048n8w4B256@vsdense\endcsname{0.94}
\expandafter\def\csname pn@speed@wH2048n8w4B256@vslive\endcsname{1.06}
\expandafter\def\csname pn@speed@wH2048n8w4B256@wgain\endcsname{0.95}
\expandafter\def\csname pn@speed@wH2048n8w4B64@ms\endcsname{112.96}
\expandafter\def\csname pn@speed@wH2048n8w4B64@msamort\endcsname{113.61}
\expandafter\def\csname pn@speed@wH2048n8w4B64@maskspct\endcsname{0.6}
\expandafter\def\csname pn@speed@wH2048n8w4B64@vsdense\endcsname{1.01}
\expandafter\def\csname pn@speed@wH2048n8w4B64@vslive\endcsname{0.98}
\expandafter\def\csname pn@speed@wH2048n8w4B64@wgain\endcsname{1.02}
\expandafter\def\csname pn@speed@wH256n8w1B256@ms\endcsname{3.34}
\expandafter\def\csname pn@speed@wH256n8w1B256@msamort\endcsname{3.34}
\expandafter\def\csname pn@speed@wH256n8w1B256@maskspct\endcsname{0.2}
\expandafter\def\csname pn@speed@wH256n8w1B256@vsdense\endcsname{1.86}
\expandafter\def\csname pn@speed@wH256n8w1B256@vslive\endcsname{0.54}
\expandafter\def\csname pn@speed@wH256n8w1B256@wgain\endcsname{1.86}
\expandafter\def\csname pn@speed@wH256n8w1B64@ms\endcsname{1.74}
\expandafter\def\csname pn@speed@wH256n8w1B64@msamort\endcsname{1.74}
\expandafter\def\csname pn@speed@wH256n8w1B64@maskspct\endcsname{0.3}
\expandafter\def\csname pn@speed@wH256n8w1B64@vsdense\endcsname{1.39}
\expandafter\def\csname pn@speed@wH256n8w1B64@vslive\endcsname{0.72}
\expandafter\def\csname pn@speed@wH256n8w1B64@wgain\endcsname{1.39}
\expandafter\def\csname pn@speed@wH256n8w2B256@ms\endcsname{4.36}
\expandafter\def\csname pn@speed@wH256n8w2B256@msamort\endcsname{4.37}
\expandafter\def\csname pn@speed@wH256n8w2B256@maskspct\endcsname{0.2}
\expandafter\def\csname pn@speed@wH256n8w2B256@vsdense\endcsname{1.42}
\expandafter\def\csname pn@speed@wH256n8w2B256@vslive\endcsname{0.70}
\expandafter\def\csname pn@speed@wH256n8w2B256@wgain\endcsname{1.43}
\expandafter\def\csname pn@speed@wH256n8w2B64@ms\endcsname{2.05}
\expandafter\def\csname pn@speed@wH256n8w2B64@msamort\endcsname{2.06}
\expandafter\def\csname pn@speed@wH256n8w2B64@maskspct\endcsname{0.5}
\expandafter\def\csname pn@speed@wH256n8w2B64@vsdense\endcsname{1.18}
\expandafter\def\csname pn@speed@wH256n8w2B64@vslive\endcsname{0.85}
\expandafter\def\csname pn@speed@wH256n8w2B64@wgain\endcsname{1.18}
\expandafter\def\csname pn@speed@wH256n8w4B256@ms\endcsname{6.44}
\expandafter\def\csname pn@speed@wH256n8w4B256@msamort\endcsname{6.46}
\expandafter\def\csname pn@speed@wH256n8w4B256@maskspct\endcsname{0.2}
\expandafter\def\csname pn@speed@wH256n8w4B256@vsdense\endcsname{0.96}
\expandafter\def\csname pn@speed@wH256n8w4B256@vslive\endcsname{1.04}
\expandafter\def\csname pn@speed@wH256n8w4B256@wgain\endcsname{0.96}
\expandafter\def\csname pn@speed@wH256n8w4B64@ms\endcsname{2.69}
\expandafter\def\csname pn@speed@wH256n8w4B64@msamort\endcsname{2.70}
\expandafter\def\csname pn@speed@wH256n8w4B64@maskspct\endcsname{0.5}
\expandafter\def\csname pn@speed@wH256n8w4B64@vsdense\endcsname{0.90}
\expandafter\def\csname pn@speed@wH256n8w4B64@vslive\endcsname{1.11}
\expandafter\def\csname pn@speed@wH256n8w4B64@wgain\endcsname{0.90}
\expandafter\def\csname pn@speed@wH512n8w1B256@ms\endcsname{8.66}
\expandafter\def\csname pn@speed@wH512n8w1B256@msamort\endcsname{8.67}
\expandafter\def\csname pn@speed@wH512n8w1B256@maskspct\endcsname{0.2}
\expandafter\def\csname pn@speed@wH512n8w1B256@vsdense\endcsname{2.24}
\expandafter\def\csname pn@speed@wH512n8w1B256@vslive\endcsname{0.45}
\expandafter\def\csname pn@speed@wH512n8w1B256@wgain\endcsname{2.24}
\expandafter\def\csname pn@speed@wH512n8w1B64@ms\endcsname{3.26}
\expandafter\def\csname pn@speed@wH512n8w1B64@msamort\endcsname{3.27}
\expandafter\def\csname pn@speed@wH512n8w1B64@maskspct\endcsname{0.5}
\expandafter\def\csname pn@speed@wH512n8w1B64@vsdense\endcsname{1.95}
\expandafter\def\csname pn@speed@wH512n8w1B64@vslive\endcsname{0.51}
\expandafter\def\csname pn@speed@wH512n8w1B64@wgain\endcsname{1.96}
\expandafter\def\csname pn@speed@wH512n8w2B256@ms\endcsname{12.48}
\expandafter\def\csname pn@speed@wH512n8w2B256@msamort\endcsname{12.52}
\expandafter\def\csname pn@speed@wH512n8w2B256@maskspct\endcsname{0.3}
\expandafter\def\csname pn@speed@wH512n8w2B256@vsdense\endcsname{1.55}
\expandafter\def\csname pn@speed@wH512n8w2B256@vslive\endcsname{0.64}
\expandafter\def\csname pn@speed@wH512n8w2B256@wgain\endcsname{1.56}
\expandafter\def\csname pn@speed@wH512n8w2B64@ms\endcsname{4.38}
\expandafter\def\csname pn@speed@wH512n8w2B64@msamort\endcsname{4.41}
\expandafter\def\csname pn@speed@wH512n8w2B64@maskspct\endcsname{0.7}
\expandafter\def\csname pn@speed@wH512n8w2B64@vsdense\endcsname{1.44}
\expandafter\def\csname pn@speed@wH512n8w2B64@vslive\endcsname{0.69}
\expandafter\def\csname pn@speed@wH512n8w2B64@wgain\endcsname{1.45}
\expandafter\def\csname pn@speed@wH512n8w4B256@ms\endcsname{17.97}
\expandafter\def\csname pn@speed@wH512n8w4B256@msamort\endcsname{18.02}
\expandafter\def\csname pn@speed@wH512n8w4B256@maskspct\endcsname{0.3}
\expandafter\def\csname pn@speed@wH512n8w4B256@vsdense\endcsname{1.08}
\expandafter\def\csname pn@speed@wH512n8w4B256@vslive\endcsname{0.93}
\expandafter\def\csname pn@speed@wH512n8w4B256@wgain\endcsname{1.08}
\expandafter\def\csname pn@speed@wH512n8w4B64@ms\endcsname{6.67}
\expandafter\def\csname pn@speed@wH512n8w4B64@msamort\endcsname{6.71}
\expandafter\def\csname pn@speed@wH512n8w4B64@maskspct\endcsname{0.7}
\expandafter\def\csname pn@speed@wH512n8w4B64@vsdense\endcsname{0.95}
\expandafter\def\csname pn@speed@wH512n8w4B64@vslive\endcsname{1.05}
\expandafter\def\csname pn@speed@wH512n8w4B64@wgain\endcsname{0.96}
\expandafter\def\csname pn@speed@wH64n8w1B256@ms\endcsname{1.57}
\expandafter\def\csname pn@speed@wH64n8w1B256@msamort\endcsname{1.57}
\expandafter\def\csname pn@speed@wH64n8w1B256@maskspct\endcsname{0.1}
\expandafter\def\csname pn@speed@wH64n8w1B256@vsdense\endcsname{1.01}
\expandafter\def\csname pn@speed@wH64n8w1B256@vslive\endcsname{0.99}
\expandafter\def\csname pn@speed@wH64n8w1B256@wgain\endcsname{1.01}
\expandafter\def\csname pn@speed@wH64n8w1B64@ms\endcsname{1.16}
\expandafter\def\csname pn@speed@wH64n8w1B64@msamort\endcsname{1.16}
\expandafter\def\csname pn@speed@wH64n8w1B64@maskspct\endcsname{0.1}
\expandafter\def\csname pn@speed@wH64n8w1B64@vsdense\endcsname{0.89}
\expandafter\def\csname pn@speed@wH64n8w1B64@vslive\endcsname{1.12}
\expandafter\def\csname pn@speed@wH64n8w1B64@wgain\endcsname{0.89}
\expandafter\def\csname pn@speed@wH64n8w2B256@ms\endcsname{1.69}
\expandafter\def\csname pn@speed@wH64n8w2B256@msamort\endcsname{1.69}
\expandafter\def\csname pn@speed@wH64n8w2B256@maskspct\endcsname{0.1}
\expandafter\def\csname pn@speed@wH64n8w2B256@vsdense\endcsname{0.94}
\expandafter\def\csname pn@speed@wH64n8w2B256@vslive\endcsname{1.06}
\expandafter\def\csname pn@speed@wH64n8w2B256@wgain\endcsname{0.94}
\expandafter\def\csname pn@speed@wH64n8w2B64@ms\endcsname{1.19}
\expandafter\def\csname pn@speed@wH64n8w2B64@msamort\endcsname{1.19}
\expandafter\def\csname pn@speed@wH64n8w2B64@maskspct\endcsname{0.1}
\expandafter\def\csname pn@speed@wH64n8w2B64@vsdense\endcsname{0.87}
\expandafter\def\csname pn@speed@wH64n8w2B64@vslive\endcsname{1.15}
\expandafter\def\csname pn@speed@wH64n8w2B64@wgain\endcsname{0.87}
\expandafter\def\csname pn@speed@wH64n8w4B256@ms\endcsname{1.92}
\expandafter\def\csname pn@speed@wH64n8w4B256@msamort\endcsname{1.92}
\expandafter\def\csname pn@speed@wH64n8w4B256@maskspct\endcsname{0.1}
\expandafter\def\csname pn@speed@wH64n8w4B256@vsdense\endcsname{0.83}
\expandafter\def\csname pn@speed@wH64n8w4B256@vslive\endcsname{1.21}
\expandafter\def\csname pn@speed@wH64n8w4B256@wgain\endcsname{0.83}
\expandafter\def\csname pn@speed@wH64n8w4B64@ms\endcsname{1.27}
\expandafter\def\csname pn@speed@wH64n8w4B64@msamort\endcsname{1.27}
\expandafter\def\csname pn@speed@wH64n8w4B64@maskspct\endcsname{0.2}
\expandafter\def\csname pn@speed@wH64n8w4B64@vsdense\endcsname{0.82}
\expandafter\def\csname pn@speed@wH64n8w4B64@vslive\endcsname{1.22}
\expandafter\def\csname pn@speed@wH64n8w4B64@wgain\endcsname{0.82}
\expandafter\def\csname pn@speed@floor64@ms\endcsname{1.04}
\expandafter\def\csname pn@speed@floor256@ms\endcsname{1.56}
}{}
\IfFileExists{revision2/tables/wsparse_numbers.tex}{
\expandafter\def\csname ws@actALD\endcsname{66}
\expandafter\def\csname ws@actALS2\endcsname{65}
\expandafter\def\csname ws@actALS4\endcsname{62}
\expandafter\def\csname ws@actCLD\endcsname{53}
\expandafter\def\csname ws@actCLS2\endcsname{60}
\expandafter\def\csname ws@actCLS4\endcsname{57}
\expandafter\def\csname ws@actDa\endcsname{92}
\expandafter\def\csname ws@actDb\endcsname{89}
\expandafter\def\csname ws@actDe\endcsname{71}
\expandafter\def\csname ws@actDiffMaxS2\endcsname{17}
\expandafter\def\csname ws@actDiffMaxS4\endcsname{6}
\expandafter\def\csname ws@actDiffMinS2\endcsname{-5}
\expandafter\def\csname ws@actDiffMinS4\endcsname{-3}
\expandafter\def\csname ws@actS2a\endcsname{92}
\expandafter\def\csname ws@actS2b\endcsname{89}
\expandafter\def\csname ws@actS2e\endcsname{73}
\expandafter\def\csname ws@actS4a\endcsname{91}
\expandafter\def\csname ws@actS4b\endcsname{88}
\expandafter\def\csname ws@actS4e\endcsname{72}
\expandafter\def\csname ws@actSigS2\endcsname{4}
\expandafter\def\csname ws@actSigS4\endcsname{2}
\expandafter\def\csname ws@deadD\endcsname{14}
\expandafter\def\csname ws@deadS2\endcsname{10}
\expandafter\def\csname ws@deadS4\endcsname{13}
\expandafter\def\csname ws@fauActorD\endcsname{21}
\expandafter\def\csname ws@fauActorS2\endcsname{42}
\expandafter\def\csname ws@fauActorS4\endcsname{31}
\expandafter\def\csname ws@fauCriticD\endcsname{40}
\expandafter\def\csname ws@fauCriticS2\endcsname{55}
\expandafter\def\csname ws@fauCriticS4\endcsname{47}
\expandafter\def\csname ws@fauDa\endcsname{50}
\expandafter\def\csname ws@fauDb\endcsname{44}
\expandafter\def\csname ws@fauDe\endcsname{33}
\expandafter\def\csname ws@fauDiffMaxS2\endcsname{24}
\expandafter\def\csname ws@fauDiffMaxS4\endcsname{10}
\expandafter\def\csname ws@fauDiffMinS2\endcsname{14}
\expandafter\def\csname ws@fauDiffMinS4\endcsname{6}
\expandafter\def\csname ws@fauHigherS2\endcsname{6}
\expandafter\def\csname ws@fauHigherS4\endcsname{6}
\expandafter\def\csname ws@fauMaxPS2\endcsname{<0.001}
\expandafter\def\csname ws@fauMaxPS4\endcsname{<0.001}
\expandafter\def\csname ws@fauS2a\endcsname{58}
\expandafter\def\csname ws@fauS2b\endcsname{54}
\expandafter\def\csname ws@fauS2e\endcsname{51}
\expandafter\def\csname ws@fauS4a\endcsname{54}
\expandafter\def\csname ws@fauS4b\endcsname{48}
\expandafter\def\csname ws@fauS4e\endcsname{42}
}{}
\providecommand{\ws}[1]{\ifcsname ws@#1\endcsname\csname ws@#1\endcsname\else\textcolor{red}{??}\fi}
\providecommand{\pn}[3]{\ifcsname pn@#1@#2@#3\endcsname\csname pn@#1@#2@#3\endcsname\else\textcolor{red}{??}\fi}

\newcommand{\TBD}[1]{\textcolor{red}{#1}}

\usepackage{styles/scitepress/SCITEPRESS}     
\begin{document}

\title{Wide Sparse Networks at the Speed of Narrow Dense Ones:\\$N{:}M$ Activation and Weight Sparsity for Off-Policy Reinforcement Learning}

\author{\authorname{Isam Vrce \sup{1}\orcidAuthor{0009-0000-1722-2812}, Andreas Kassler\sup{1}\orcidAuthor{0000-0002-9446-8143} and Gökçe Aydos\sup{2}\orcidAuthor{0000-0002-4183-9086}}
\affiliation{\sup{1}Deggendorf Institute of Technology, Dieter-Görlitz-Platz 1, Deggendorf, Germany}
\affiliation{\sup{2}Department of Engineering Technology, Technical University of Denmark, Ballerup, Denmark}
\email{\{isam.vrce, andreas.kassler\}@th-deg.de, gokay@dtu.dk}
}


\abstract{Off-policy agents accumulate dormant units during training. In TD3 on six MuJoCo tasks, 57\,\% of the units of a dense 1\,024-unit network and about half of the second-layer units of the standard 256-unit network end training active. With $N{:}M$ weights from the start, more activations stay positive, a sign of preserved plasticity, but dormant units remain about as common. We remove them instead of reviving them. Batch-shared $N{:}M$ neuron masks keep the $N$ most active of every $M$ units, and transposable $N{:}M$ weight masks sparsify the resulting compact block. Measured in wall-clock time on one CPU core, a masked network trains at the cost of a dense network of its live width. With a fixed $4{:}8$ level, a 512-unit network trains half the parameters of dense 256-unit TD3 in 1.1 times its time at equal batch size, with the return of the dense reference (batch 256) on three tasks, higher on one, lower on two. Sparsity grown from a dense start ends with 12-37\,\% of the dense parameters, loses no return significantly on four tasks against dense TD3 at batch 64, and in two configurations runs on average 8 and 17\,\% faster after 1M steps.}

\onecolumn \maketitle \normalsize \setcounter{footnote}{0} \vfill

\section{\uppercase{Introduction}}
\label{sec:introduction}

Off-policy actor-critic algorithms such as TD3~\cite{fujimoto2018addressing} and SAC~\cite{haarnoja2018soft} perform one or more gradient updates of several neural networks per environment step. In continuous control these networks are multilayer perceptrons with two hidden layers. Wider networks, suitably regularized, can learn better~\cite{nauman2024bro,lee2025simba}, but the cost of a hidden layer grows with the square of its width.

Much of this width is not used. During training, deep RL networks accumulate dormant units whose activation is close to zero~\cite{sokar2023dormant} and lose capacity and plasticity~\cite{lyle2022capacity,nikishin2022primacy,dohare2024loss}; trained networks in other domains are also sparse in their activations~\cite{li2023lazy,mirzadeh2024relu}. We measure this in TD3 (Section~\ref{sec:activity}): at the end of training only 57\,\% of the hidden units of a dense agent with 1\,024 units per layer are active, and only 53-66\,\% of the second-layer units of the standard 256-unit agent. The inactive units are computed in every update, although most of them could have been left out. Most units that end active were active early in training, and units with zero activation can be pruned from SAC during training without loss of return~\cite[App.~B]{sokar2023dormant}. Sparse training does not remove the problem. With $N{:}M$ weight masks from the first update, more activations stay positive (\ws{fauS2e}\,\% with $2{:}8$ and \ws{fauS4e}\,\% with $4{:}8$ weights against \ws{fauDe}\,\% at the end of the dense training), a sign of preserved plasticity, but on average about as many units end dormant as in the dense network (\ws{actS2e} and \ws{actS4e} against \ws{actDe}\,\% active): weight sparsity keeps more activations positive without reducing the share of units that contribute little. There are two ways to respond. Dormant units can be revived, as ReDo and other plasticity methods do~\cite{sokar2023dormant,nikishin2022primacy,dohare2024loss}, to restore the expressivity of the network and raise its return. We take the other way. We remove dormant units from training, with a criterion related to the dormancy score of ReDo, to make every update cheaper.

Leaving units out saves time only if the work becomes regular. We impose $N{:}M$ sparsity on the activations: a neuron mask keeps $N$ of every $M$ consecutive units of a hidden layer so that the live units form a compact block and the work of a hidden-to-hidden layer falls with the square of the live fraction. The level $N$ can be fixed from the start, or the sparsity can grow. The network starts dense, and a layer gives up one unit of every group whenever these units carry little of its output, so that $N$ falls as units fall out of use. The $N{:}M$ structure is justified by how active units are distributed. Within a layer, they are spread over the units like a random permutation. Inside the block, transposable $N{:}M$ weight masks~\cite{hubara2021accelerated} make the forward product and the input gradient regular gathers. Accelerator designs that exploit structured sparsity in weights and activations and sparse tensor cores accelerate $2{:}4$ weights~\cite{mishra2021accelerating}; a hardware accelerator for our scheme is future work, and this paper evaluates its software implementation on a commodity CPU.

Our contributions are:
\begin{itemize}[leftmargin=*,nosep]
\item \textbf{A measurement of unit activity in TD3} on six MuJoCo tasks, which shows that only about half of the hidden units of a wide agent are active at the end of training, that the active ones are largely identifiable early, that they are spread uniformly over the units of a layer, and that $N{:}M$ weight sparsity from the start keeps more activations positive but leaves about as many units dormant (Section~\ref{sec:activity}).
\item \textbf{$N{:}M$ activation and weight sparsity for training} at a fixed level or with sparsity that grows during training from a dense start (Section~\ref{sec:method}), and \textbf{its software accelerator} on one CPU core: packed AVX2 kernels for any $N{:}M$ with $M\in\{4,8,16\}$.
\item \textbf{Speedups across sparsity levels} for TD3 updates of networks of 256 to 2\,048 units, and end-to-end training times and returns (eight seeds) on six tasks (Section~\ref{sec:results}). The central result is that wide sparse networks train as fast as narrower dense ones: a network costs about as much as a dense network of its live width, and $2{:}8$ or $1{:}8$ weight masks reduce the cost of large blocks further. Growing sparsity ends with networks that train 12-37\,\% of the dense parameters and, against dense TD3 at the same batch size, loses no return significantly on four of six tasks (it loses 10-29\,\% on HalfCheetah and Hopper) and becomes faster than dense training in its second million steps on five of six tasks (Section~\ref{sec:growing}).
\end{itemize}
The paper is about execution speed. We report measured wall-clock training time, not parameter or FLOP counts. The selection of units and weights is deterministic and simple. We chose the fixed configurations, start, spacing of the cuts, thresholds, and we did not tune the hyperparameters of TD3. We report returns to check that the speedup does not come with a significant loss of return.

\section{\uppercase{Related Work}}
\label{sec:related}

\textbf{Inactive units and activation sparsity.} Deep RL agents accumulate dormant units and lose capacity and plasticity~\cite{lyle2022capacity,nikishin2022primacy,dohare2024loss}. Neuroplastic Expansion grows TD3 networks and prunes dormant units~\cite{liu2025neuroplastic}, ReDo recycles dormant units~\cite{sokar2023dormant}. These methods revive or replace units to keep the network learning. We remove units to save computation. Gradual pruning raises the sparsity of weights during training along a fixed schedule~\cite{zhu2017prune}. Our scheme starts with N:M sparse weights and all units live. Unit sparsity grows by removing units only when they carry little of a layer's output. Outside RL, trained Transformers activate only a few percent of their MLP units per input~\cite{li2023lazy}, which ReLU-based language models exploit for inference~\cite{mirzadeh2024relu,liu2023deja}, and SLIDE computes only units selected per sample with hashing~\cite{chen2020slide}. 

\textbf{Structured sparsity in hardware.} Sparse tensor cores execute $2{:}4$ weights~\cite{mishra2021accelerating}, and CPU matrix engines can be extended for $N{:}M$ weights~\cite{jeong2023vegeta}. S2TA enforces density-bound blocks on weights and activations, with activations pruned by a top-$N$ choice at run time~\cite{liu2022s2ta}. For training, $2{:}4$ weights have accelerated Transformer pre-training on GPUs~\cite{hu2024accelerating}, $2{:}4$ activations the Transformer's feed-forward layers~\cite{haziza2025activation}, and an FPGA accelerator trains with bidirectional $N{:}M$ weight masks~\cite{fang2024sat}. Backpropagation multiplies by the transpose of the forward operand, so it needs $N{:}M$ structure along columns too: transposable~\cite{hubara2021accelerated} and bi-directional masks~\cite{zhang2023bi} provide it. Commodity x86 CPUs have no hardware support for $N{:}M$ sparsity, and unstructured sparse kernels need high sparsity to beat dense libraries~\cite{gale2020sparse,nikdan2023sparseprop}.

\textbf{Sparse DRL.} Sparse networks can match or exceed dense ones in DRL~\cite{graesser2022state,obandoceron2024pruned,ma2025network}, dynamic sparse training adapts the topology during training~\cite{sokar2021dynamic,tan2022rlx2,grooten2023automatic}, and RNM-TD3 trains all TD3 networks under $N{:}M$ weight masks~\cite{vrce2026rnmtd3}. These works count parameters or operations, not time. With a fixed number of parameters, width matters more than density~\cite{golubeva2021wider}, which motivates wide sparse networks if they can be trained as fast as narrow dense ones.

\section{\uppercase{Inactive Units in TD3}}
\label{sec:activity}

\begin{figure}[t]
\centering
\includegraphics[width=\columnwidth]{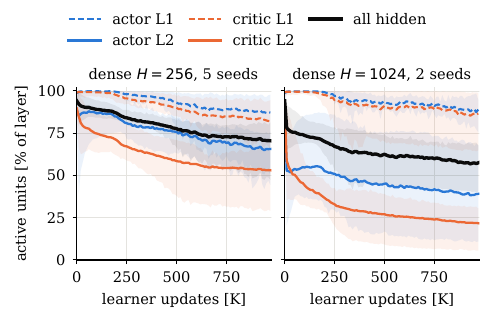}
\caption{Active units (score above 0.1 of the layer mean) over learner updates, mean over six tasks. Dense TD3 with $H=256$ and $H=1024$; L1, L2: first and second hidden layer, critic: mean of both critics.}
\label{fig:activity}
\end{figure}

\begin{table}[t]
\caption{Units at the end of training: active and dead (score zero) share per hidden layer, mean over six tasks.}
\label{tab:activity}
\centering
\resizebox{\columnwidth}{!}{\footnotesize
\begin{tabular}{@{}lcccc@{}}
\toprule
 & \multicolumn{2}{c}{dense $H{=}256$} & \multicolumn{2}{c}{dense $H{=}1024$} \\
\cmidrule(lr){2-3}\cmidrule(lr){4-5}
layer & active [\%] & dead [\%] & active [\%] & dead [\%] \\
\midrule
actor L1 & 87 [50--98] & 3 & 89 [76--95] & 2 \\
actor L2 & 66 [44--76] & 19 & 39 [11--68] & 54 \\
critic L1 & 82 [66--95] & 2 & 87 [65--99] & 3 \\
critic L2 & 53 [29--67] & 28 & 22 [6--30] & 62 \\
\midrule
all hidden & 71 [47--81] & 14 & 57 [41--68] & 31 \\
\bottomrule
\end{tabular}
}
\end{table}

We trained dense TD3 with $H=256$ units per hidden layer and $H=1024$ for 1M steps on six MuJoCo tasks (setup in Section~\ref{sec:setup}). As for dormant neurons~\cite{sokar2023dormant}, a unit is \emph{active} if its score exceeds 0.1 of the mean score of its layer and \emph{dead} if its score is zero. 

\textbf{Only about half of the units of a wide agent end active.} At the end of training, 57\,\% of the hidden units of the $H=1024$ agent are active (41-68\,\% across tasks) and 31\,\% are dead (Table~\ref{tab:activity}). The second layers are used least: 39\,\% of the actor's and 22\,\% of the critics' second-layer units are active. The standard $H=256$ agent keeps 71\,\% of its hidden units active, but only 66\,\% of the actor's and 53\,\% of the critics' second-layer units. First layers stay 82-89\,\% active in both widths. Activity falls during training (Figure~\ref{fig:activity}): from 94\,\% of all hidden units at the first update to 57\,\% for $H=1024$ and 71\,\% for $H=256$, and the second layers of $H=1024$ lose a third of their active units within the first 10k updates.

\textbf{The active units are identifiable early.} Of the second-layer units of $H=1024$ that are active at the end, 81\,\% were active after 10k and 87\,\% after 100k updates, against 57\,\% and 48\,\% expected if the active set were redrawn at random. A network that left out units of low activation early in training would therefore have kept most of the units that end up doing the work.

\begin{figure}[t]
\centering
\includegraphics[width=\columnwidth]{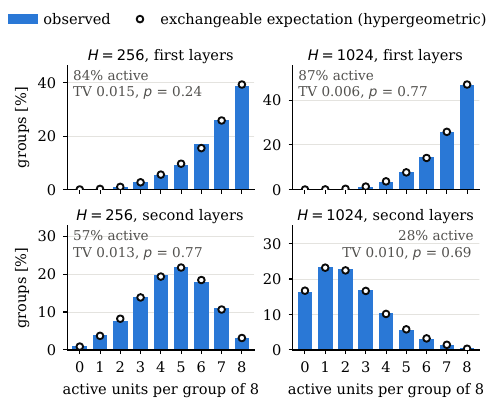}
\caption{Active units per group of eight consecutive units at the end of training, pooled over tasks, seeds and the first or second layers of actor and critics (panels; bars), against the expectation if active units were placed at random (hypergeometric, circles). TV: total-variation distance, $p$: permutation test.}
\label{fig:uniformity}
\end{figure}

\textbf{Active units are spread uniformly over a layer.} An $N{:}M$ mask works well if every group of $M$ consecutive units holds about the same number of active units. The number of active units per group of eight follows the hypergeometric distribution expected for a random placement (Figure~\ref{fig:uniformity}; total-variation distance 0.010 for the second layers of $H=1024$ and 0.013 for $H=256$, permutation $p=0.69$ and $0.77$), and a permutation test of the variance of the counts in all hidden layers finds no clustering (Fisher's combined $p=0.70$ and $1.00$). An $N{:}M$ mask therefore loses only what chance dictates against an unconstrained choice. Applied to the trained second layers of $H=1024$, a $4{:}8$ mask can keep 92\,\% of the active units and 99.1\,\% of the layer's activation, and a $2{:}8$ mask 93.0\,\% of the activation. In the 57\,\% active second layers of $H=256$, a $4{:}8$ mask keeps 77\,\% of the active units and 93.8\,\% of the activation. Activity is not uniform across layers, however (Table~\ref{tab:activity}).

\begin{table}[t]
\caption{Hidden units of $H=256$ agents (all units in use, $B=256$, five seeds per task) with dense weights and with $2{:}8$ or $4{:}8$ weight masks from the first update: share of positive activations (FAU) and of active units (score above 0.1 of the layer mean) after 10k and 1M steps, and dead units at the end.}
\label{tab:wsparse}
\centering
\resizebox{\columnwidth}{!}{\footnotesize\IfFileExists{revision2/tables/wsparse.tex}{
\begin{tabular}{l cc cc c}
\toprule
 & \multicolumn{2}{c}{FAU [\%]} & \multicolumn{2}{c}{active [\%]} & dead [\%]\\
\cmidrule(lr){2-3}\cmidrule(lr){4-5}
weights & 10k & 1M & 10k & 1M & 1M\\
\midrule
dense & 50 & 33 {\scriptsize[23--38]} & 92 & 71 {\scriptsize[47--81]} & 14 {\scriptsize[5--27]}\\
$2{:}8$ & 58 & 51 {\scriptsize[46--53]} & 92 & 73 {\scriptsize[65--80]} & 10 {\scriptsize[3--14]}\\
$4{:}8$ & 54 & 42 {\scriptsize[32--49]} & 91 & 72 {\scriptsize[53--81]} & 13 {\scriptsize[6--23]}\\
\bottomrule
\end{tabular}
}{\TBD{table pending}}}
\end{table}

\textbf{Weight sparsity keeps activations positive but does not prevent dormant units.} We repeated the $H=256$ runs with $2{:}8$ and with $4{:}8$ weight masks from the first update and all units in use. Besides the share of active units in Sokar's sense (its complement are the \emph{dormant} units, with a score of at most 0.1 of the layer mean), Table~\ref{tab:wsparse} gives the share of positive activations, the fraction of (state, unit) pairs on which a unit's ReLU output is positive, often called the fraction of active units (FAU) in plasticity studies~\cite{ma2024revisiting}; it counts the ReLUs that pass a gradient, but not how much a unit contributes to its layer's output. Under weight sparsity the two measures diverge. All three networks start with half of their activations positive, but with $2{:}8$ weights the share rises to \ws{fauS2a}\,\% within 10k updates and ends at \ws{fauS2e}\,\%, against \ws{fauDa} and \ws{fauDe}\,\% with dense weights. With $4{:}8$ weights the effect is about half as large: \ws{fauS4e}\,\% at the end, so the sparser the weights, the more activations stay positive. Yet with $2{:}8$ weights the share of active units changes little on average (\ws{actS2e} against \ws{actDe}\,\%). With $4{:}8$ weights, \ws{actS4e}\,\% of the units are active and \ws{deadS4}\,\% dead at the end. Sparse weights thus keep more activations positive, a sign of preserved plasticity, but the share of units that contribute almost nothing to their layer's output barely changes. Rather than reviving dead units, we remove them from the computation.

\section{\uppercase{N:M Activation and Weight Sparsity}}
\label{sec:method}

\textbf{TD3 workload.} TD3 trains an actor $\mu_\theta$ and twin critics $Q_{\phi_1},Q_{\phi_2}$ with target copies updated by Polyak averaging~\cite{fujimoto2018addressing}. Per environment step, the actor selects an action for one state and $\rho$ updates follow. Each samples $B$ transitions, updates both critics, and every second update also the actor and all targets. Every network has two hidden layers of width $H$. For a layer $Y=XW^\top$ with $W\in\mathbb{R}^{O\times I}$ and upstream gradient $G$, the backward pass computes $\partial W=G^\top X$ and, unless $X$ is data, $\partial X=GW$.

\textbf{Activation (neuron) masks.} A neuron mask keeps $N_a$ of every $M_a$ consecutive units of a hidden layer. The live units of a layer form a compact block. Masks are selected when learning starts and refreshed every $K_a$ updates. Each hidden layer is scored on 256 replay samples, and in every group the $N_a$ units with the highest mean ReLU activation remain.

\textbf{Weight masks.} Inside the block, a weight mask keeps $N_w$ of every $M_w$ weights of the input and hidden-to-hidden layers; output layers stay dense. We use row-and-column (transposable) masks~\cite{hubara2021accelerated}: every row and every column of each $M_w\times M_w$ tile keeps $N_w$ survivors, so the transpose is again $N{:}M$ sparse. Selection is by magnitude. Masks are re-selected every $K_w$ environment steps and after each neuron refresh. Only surviving weights and their moments are updated, and pruned weights may return.

\textbf{Fixed and growing activation sparsity.} The neuron masks above keep a fixed $N_a{:}M_a$ from the start of training. Only the choice of the live units changes at refreshes. With growing sparsity, all units are live at the start, and each hidden layer of each network gives up units as they fall out of use. From environment step 50k on, after every neuron refresh, the live units of each hidden layer are scored on 1\,024 replay samples. The candidates are the least active live unit of every group of $M_a=8$. The contribution of a unit is its mean ReLU activation times the norm of its outgoing weights in the next layer (under the weight mask). If the candidates together carry less than a share $\varepsilon$ of the layer's total contribution, the layer is \emph{cut} from $N_a{:}8$ to $(N_a-1){:}8$. The criterion is relative to the layer. A layer is cut at most once per 25k environment steps and never below $1{:}8$. A cut changes the shape of the blocks, the optimizers and Polyak averaging keep their step counts, and all weight masks of the network are re-selected. The rule needs one forward pass on the scoring samples per refresh.

All selections are deterministic functions of the current weights and replay samples. We do not study better criteria or schedules here. We write a configuration as, e.g., H512 $4{:}8$/$4{:}8$w B64: $H=512$, $4{:}8$ neuron masks (256 live units per hidden layer), $4{:}8$ weight masks on the block and batch size 64, with $\rho=1$; H384 grow-$1\,\%$ denotes growing sparsity at $H=384$ with $\varepsilon=1\,\%$.

\section{\uppercase{Software Accelerator}}
\label{sec:accelerator}

\begin{figure}[t]
\centering
\includegraphics[width=\columnwidth]{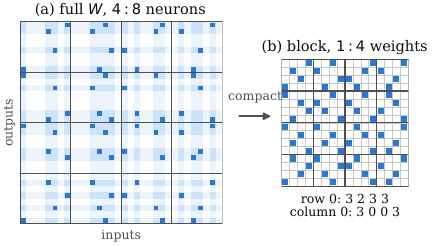}
\caption{(a) Weight of a hidden-to-hidden layer with $H=32$ and $4{:}8$ neuron masks on both sides; live rows and columns are shaded. (b) Only the block of live units is trained; inside the block, every row and column of each $4\times4$ tile keeps one weight ($1{:}4$).}
\label{fig:schematic}
\end{figure}

The software accelerator implements the data layout and sparse operations that we plan for a hardware unit for this scheme, on a single x86 core with AVX2/FMA in FP32. Figure~\ref{fig:schematic} summarizes the layout. 

\textbf{Implementation.} Each masked layer stores the block of its live outputs and inputs as its trainable tensor, together with the matching blocks of its bias, Adam moments and target copy. The full tensors keep the frozen values of inactive units, and no kernel of a training step touches an inactive unit. At a neuron refresh, a C++ routine writes back the slots whose unit changes, gathers the entering units into the same tensors and settles their target entries in closed form. Each block slot stays assigned to one group of $M_a$ units, so a refresh never changes the shape of a block. A cut removes units and therefore changes the shape: it writes back all slots, settles the targets and gathers new, smaller blocks. For every row and group of $M_w$ inputs, the local positions of the $N_w$ survivors are stored with $\lceil\log_2 M_w\rceil$ bits, and a second stream lists the survivors of every column, so the forward product and $\partial W$ run along rows and the input gradient along columns without a second copy of the values. Each weight-masked layer is a custom operator implemented through PyTorch's C++ autograd interface~\cite{paszke2019pytorch}.

\section{\uppercase{Experimental Setup}}
\label{sec:setup}

\textbf{Platform and training.} All measurements use single cores of a two-socket AMD EPYC 75F3 server (Zen~3, AVX2/FMA, 16 complexes of four cores with 32\,MiB of shared L3 each), FP32, one thread per process, PyTorch~2.12 with MKL, and the MuJoCo~\cite{mujoco} tasks. TD3 uses the hyperparameters of the public implementation~\cite{fujimoto2018addressing}: Adam~\cite{Kingma2014AdamAM} with learning rate $3\cdot10^{-4}$, discount 0.99, $\tau=0.005$, target policy noise 0.2 (clipped at 0.5), exploration noise 0.1, policy delay two and 25k random warm-up steps; unlike it, the replay buffer holds 200k transitions and weights are He-uniform scaled by $1/2$ (actor output layer $U(\pm3\cdot10^{-3})$, zero biases). Neuron masks are refreshed every $K_a=1000$ updates and weight masks every $K_w=1000$ steps. Evaluation averages ten episodes of the deterministic policy with fixed seeds every 10k steps. In the comparison of fixed levels, tasks run for 1M, the runs with growing sparsity and their dense reference run for 2M steps on every task.

\textbf{Speed across sparsity levels.} A benchmark times one TD3 update of the training program, on a replay of 25k random Ant transitions, for 136 combinations (cells) of width (64--2\,048 units), neuron mask, weight mask and batch size ($B\in\{64,256\}$). We report the median over processes, with the neuron refresh and the weight-mask selection amortized over the 1\,000 updates between them.

\textbf{Training runs.} We compare dense TD3 with $H=256$ and $B=256$, dense TD3 with $B=64$, and H512 $4{:}8$/$4{:}8$w B64, on all six tasks, eight seeds each. Each configuration is timed by repeating seed~1 alone on an idle L3 complex, which reproduces its computation bit for bit. Times are wall-clock times of whole runs, which include mask maintenance and also the environment steps and evaluation. The return of a seed is the mean of its last ten evaluations.

\textbf{Growing sparsity.} H384 grow-$1\,\%$ and H512 grow-$3\,\%$ use $2{:}8$ weight masks, $B=64$ and the mask settings above, and train for 2M steps on all six tasks (eight seeds). The reference is dense TD3 with $H=256$ at the same batch size, $B=64$, also trained for 2M steps (eight seeds). At 1M steps, dense TD3 with $B=256$ reaches 2-13\,\% more return on five tasks and 75\,\% more on Swimmer. Speedups are ratios of wall-clock time without evaluation over the same environment steps: 30k-1M for the first million, 1M-2M for the second and 30k-2M for the whole run, which leaves out the 25k random warm-up steps.

\section{\uppercase{Results}}
\label{sec:results}

\subsection{Speed across Sparsity Levels}
\label{sec:speed}

\begin{figure*}[t]
\centering
\includegraphics[width=\textwidth]{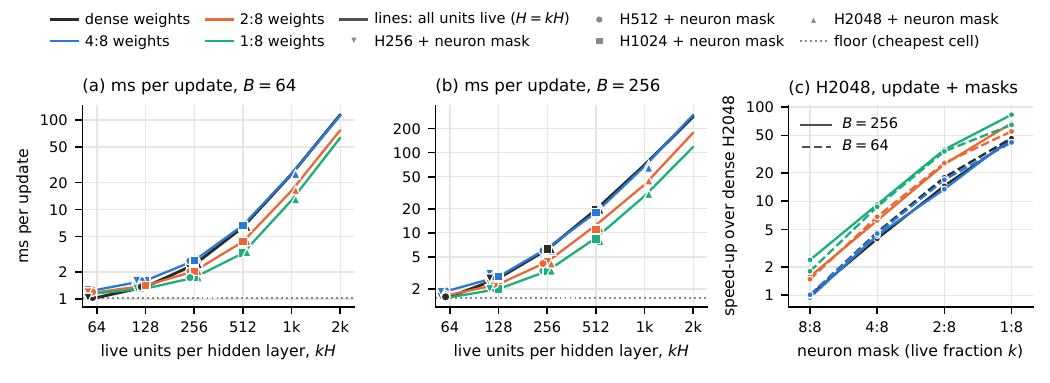}
\caption{Cost of a TD3 update (median of 15-16 processes, each alone on an L3 complex). (a, b) Milliseconds per update over the live units per hidden layer $kH$ for $B=64$ and $B=256$: lines are networks with all units live ($H=kH$) and dense or $N{:}M$ weights, markers are wider networks with neuron masks of the same live width (shape: $H$). (c) Speedup of update plus amortized mask maintenance over dense H2048 by neuron and weight mask.}
\label{fig:speed}
\end{figure*}

Figure~\ref{fig:speed} shows the cost of an update across sparsity levels.

\textbf{Neuron masks: the cost follows the live width.} With dense weights in the block, a network of width $H$ with live fraction $k$ costs as much per update as a dense network of width $kH$. Against dense TD3 of the same width, the speedup thus grows with the square of $1/k$ once the hidden layers dominate the update: at $B=256$, $2{:}8$ and $1{:}8$ masks make an H2048 update 14.6 and 45.0 times faster, and $4{:}8$ masks an H512 update 3.12 times. The markers in Figure~\ref{fig:speed}a,b lie on the dense line of their live width.

\textbf{Weight masks: faster where products dominate.} $N{:}M$ weights inside the block reduce the cost further once the block is large enough. In H512 with all units live, $1{:}8$ weights make an update \pn{speed}{wH512n8w1B64}{vsdense} and \pn{speed}{wH512n8w1B256}{vsdense} times faster than dense weights at $B=64$ and $B=256$, and $2{:}8$ weights \pn{speed}{wH512n8w2B64}{vsdense} and \pn{speed}{wH512n8w2B256}{vsdense} times; at 1\,024 live units, $1{:}8$ weights gain up to \pn{speed}{wH1024n8w1B256}{wgain}$\times$. Combined with neuron masks, the gains multiply: H2048 with $2{:}8$ neurons and $1{:}8$ weights updates 33.8 ($B=64$) and 35.3 ($B=256$) times faster than dense H2048, and with $1{:}8$ neurons up to 82.9 times. At 50\,\% weight density, the software kernels are about as fast as the dense MKL products: $4{:}8$ weights change the speed of an update by a factor of 0.82-1.09 over all cells.

\textbf{Wide sparse networks at the speed of narrow dense ones.} The central consequence is that width no longer sets the cost. H512 with $4{:}8$ neurons, H1024 with $2{:}8$ and H2048 with $1{:}8$ all update as fast as dense H256 (\pn{speed}{nH512n4w8B64}{msamort}, \pn{speed}{nH1024n2w8B64}{msamort} and \pn{speed}{nH2048n1w8B64}{msamort}\,ms against \pn{speed}{dH256n8w8B64}{ms}\,ms at $B=64$). With weight masks, wider networks become cheaper than narrower dense ones: H1024 $2{:}8$/$2{:}8$w costs \pn{speed}{nwH1024n2w2B64}{msamort}\,ms per update at $B=64$, 14\,\% less than dense H256, and H2048 $2{:}8$/$1{:}8$w, eight times as wide as dense H256, costs \pn{speed}{nwH2048n2w1B256}{msamort}\,ms at $B=256$, 0.41 of dense H512 of the same live width and 1.28 times dense H256. H512 $4{:}8$/$4{:}8$w, which trains half the parameters of dense H256, costs \pn{speed}{nwH512n4w4B64}{msamort} against \pn{speed}{dH256n8w8B64}{ms}\,ms at $B=64$ and \pn{speed}{nwH512n4w4B256}{msamort} against \pn{speed}{dH256n8w8B256}{ms}\,ms at $B=256$.

\subsection{Training Time and Return}
\label{sec:training}

\begin{table*}[t]
\caption{Six MuJoCo tasks, eight seeds per configuration: hours to the end of training (Ant 2M steps, other tasks 1M), final return (mean $\pm$ standard deviation over seeds of the mean of the last ten evaluations), and ratio of the mean return of H512 $4{:}8$/$4{:}8$w B64 to dense TD3 with $H=256$ at $B=256$ and $B=64$ (in parentheses: Holm-corrected Welch $p$ over the twelve comparisons). H512 $4{:}8$/$4{:}8$w trains 0.51 of the parameters of dense H256 (145k vs.\ 285k on Ant) but stores 2.8-3.9 times as many.}
\label{tab:training}
\centering
\setlength{\tabcolsep}{4pt}
{\footnotesize
\begin{tabular}{@{}lrrrrrrrr@{}}
\toprule
 & \multicolumn{3}{c}{hours} & \multicolumn{3}{c}{final return} & \multicolumn{2}{c}{ratio of H512 to dense} \\
\cmidrule(lr){2-4}\cmidrule(lr){5-7}\cmidrule(l){8-9}
task & dense B256 & dense B64 & H512 & dense B256 & dense B64 & H512 & B256 & B64 \\
\midrule
Ant & \pn{Ant}{Dref}{t_end} & \pn{Ant}{Dsmall}{t_end} & \pn{Ant}{Cmid}{t_end} & 5\,024\,$\pm$\,471 & 4\,699\,$\pm$\,1\,134 & 5\,043\,$\pm$\,977 & 1.00 (1.00) & 1.07 (1.00) \\
HalfCheetah & \pn{HalfCheetah}{Dref}{t_end} & \pn{HalfCheetah}{Dsmall}{t_end} & \pn{HalfCheetah}{Cmid}{t_end} & 11\,314\,$\pm$\,321 & 10\,935\,$\pm$\,448 & 10\,308\,$\pm$\,965 & 0.91 (0.22) & 0.94 (0.76) \\
Hopper & \pn{Hopper}{Dref}{t_end} & \pn{Hopper}{Dsmall}{t_end} & \pn{Hopper}{Cmid}{t_end} & 3\,246\,$\pm$\,292 & 3\,173\,$\pm$\,288 & 2\,702\,$\pm$\,504 & 0.83 (0.22) & 0.85 (0.34) \\
Walker2d & \pn{Walker2d}{Dref}{t_end} & \pn{Walker2d}{Dsmall}{t_end} & \pn{Walker2d}{Cmid}{t_end} & 4\,296\,$\pm$\,556 & 3\,999\,$\pm$\,417 & 4\,285\,$\pm$\,571 & 1.00 (1.00) & 1.07 (1.00) \\
Swimmer & \pn{Swimmer}{Dref}{t_end} & \pn{Swimmer}{Dsmall}{t_end} & \pn{Swimmer}{Cmid}{t_end} & 87\,$\pm$\,34 & 50\,$\pm$\,4 & 153\,$\pm$\,97 & 1.76 (0.73) & 3.07 (0.22) \\
Humanoid & \pn{Humanoid}{Dref}{t_end} & \pn{Humanoid}{Dsmall}{t_end} & \pn{Humanoid}{Cmid}{t_end} & 4\,765\,$\pm$\,491 & 4\,397\,$\pm$\,250 & 4\,753\,$\pm$\,259 & 1.00 (1.00) & 1.08 (0.17) \\
\bottomrule
\end{tabular}
}
\end{table*}

Table~\ref{tab:training} gives the training times and returns. With $4{:}8$ neuron masks, H512 trains the same 256 live units per hidden layer as dense H256, and its $4{:}8$ weight masks halve the trained weights. It finishes training in \pn{Ant}{Cmid}{t_end}\,h on Ant and in \pn{HalfCheetah}{Cmid}{t_end}-\pn{Humanoid}{Cmid}{t_end}\,h on the other tasks, against \pn{Ant}{Dref}{t_end}\,h and \pn{HalfCheetah}{Dref}{t_end}-\pn{Humanoid}{Dref}{t_end}\,h for dense TD3 at $B=256$ (1.99-2.16$\times$ faster) and \pn{Ant}{Dsmall}{t_end}\,h and \pn{HalfCheetah}{Dsmall}{t_end}-\pn{Humanoid}{Dsmall}{t_end}\,h for dense TD3 at $B=64$, which is 9-13\,\% faster. Without tuning beyond the choice of this configuration the return of H512 $4{:}8$/$4{:}8$w B64 equals that of dense TD3 at $B=256$ on Ant, Walker2d and Humanoid, is higher on Swimmer, and is lower on HalfCheetah (by 9\,\%) and Hopper (by 17\,\%).

\subsection{Growing Activation Sparsity}
\label{sec:growing}

\begin{table*}[t]
\caption{Growing sparsity, 2M steps, eight seeds per configuration: live hidden units at the end of training (share of the configuration's own width) and trained parameters (relative to dense H256), ratio of the mean final return to dense TD3 with $H=256$ and $B=64$ (95\,\% bootstrap interval; bold: Holm-corrected Welch $p<0.05$ over the twelve comparisons), and speedup over dense H256 B64 in wall-clock time without evaluation over environment steps 30k-1M (1st M) and 1M-2M (2nd M).}
\label{tab:growing}
\centering
\setlength{\tabcolsep}{3.5pt}
{\footnotesize\begin{tabular}{l rrrrr rrrrr}
\toprule
 & \multicolumn{5}{c}{H384 grow-$1\,\%$} & \multicolumn{5}{c}{H512 grow-$3\,\%$}\\
\cmidrule(lr){2-6}\cmidrule(lr){7-11}
Task & live & param. & return & 1st M & 2nd M & live & param. & return & 1st M & 2nd M\\
\midrule
Ant & 77\,\% & 33\,\% & 0.99 {\scriptsize[0.79, 1.25]} & 0.90 & 1.03 & 52\,\% & 28\,\% & 1.02 {\scriptsize[0.83, 1.27]} & 0.88 & 1.09\\
HalfCheetah & 82\,\% & 37\,\% & \textbf{0.90} {\scriptsize[0.86, 0.94]} & 0.89 & 0.92 & 58\,\% & 33\,\% & \textbf{0.82} {\scriptsize[0.74, 0.87]} & 0.87 & 0.99\\
Hopper & 70\,\% & 27\,\% & \textbf{0.77} {\scriptsize[0.71, 0.84]} & 0.96 & 1.02 & 48\,\% & 23\,\% & \textbf{0.71} {\scriptsize[0.61, 0.79]} & 0.97 & 1.09\\
Humanoid & 52\,\% & 18\,\% & 1.09 {\scriptsize[1.03, 1.14]} & 1.04 & 1.32 & 34\,\% & 15\,\% & 1.08 {\scriptsize[1.02, 1.14]} & 1.06 & 1.47\\
Swimmer & 50\,\% & 15\,\% & \textbf{1.77} {\scriptsize[1.46, 2.01]} & 1.06 & 1.23 & 34\,\% & 12\,\% & 1.76 {\scriptsize[1.12, 2.79]} & 1.10 & 1.39\\
Walker2d & 75\,\% & 32\,\% & 1.02 {\scriptsize[0.90, 1.15]} & 0.88 & 1.01 & 57\,\% & 32\,\% & 1.08 {\scriptsize[0.97, 1.21]} & 0.87 & 1.05\\
\midrule
Geo.\ mean & & & & 0.95 & 1.08 & & & & 0.95 & 1.17\\
\bottomrule
\end{tabular}
}
\end{table*}

Table~\ref{tab:growing} summarizes the growing scheme.

\textbf{The networks end sparse.} Most cuts come early: 80\,\% (H384) and 91\,\% (H512) of them fall in the first million steps. At 2M steps, H384 grow-$1\,\%$ keeps 50-82\,\% of its hidden units live and trains 15-37\,\% of the parameters of dense H256, and H512 grow-$3\,\%$ keeps 34-58\,\% of its units and trains 12-33\,\%. Second layers lose more units than first layers, as their activity suggests (Section~\ref{sec:activity}).

\textbf{Return: no significant loss on four tasks.} Against dense TD3 at the same batch size, both configurations lose no return significantly on Ant, Walker2d, Humanoid and Swimmer (ratios 0.99-1.77 compared with dense). The return is significantly higher on Swimmer for H384, and on Humanoid. On HalfCheetah and Hopper both configurations lose return, the two tasks on which the fixed H512 $4{:}8$/$4{:}8$w also loses (Section~\ref{sec:training}).

\textbf{Speed: slower while the network is wide, faster once it is sparse.} A growing network starts with more live units than dense H256 and pays for it: over the first million steps it runs at 0.87-1.10 times the speed of dense H256 B64 (geometric mean 0.95 for both configurations). As units are removed, the cost per step falls below that of dense H256: over the second million steps the speedup is 1.08 (H384) and 1.17 (H512) in the geometric mean, up to 1.32 and 1.47 on Humanoid and 1.23 and 1.39 on Swimmer, and 1.10 and 1.18 over the last 500k steps. In the second million steps both are faster than dense training on five of six tasks. Over the whole 2M steps the geometric means are 1.01 and 1.05. The gain grows with the length of training. On HalfCheetah, whose first layers lose the fewest units (99 and 71\,\% live at the end), the scheme is slower than dense training throughout (0.92 and 0.99 in the second million steps).

\textbf{Every cut perturbs training.} Over 10k-step windows that contain a cut, the evaluation return changes on average by $-3$ to $-13\,\%$ of the run's mean return (per task and configuration), against $+0.5$ to $+1.9\,\%$ in windows without a cut. Most of the perturbation comes from the weight masks rather than from the removed units, which carry less than $\varepsilon$ of the layer's output. The block stores the live units group by group, so a step from $N_a$ to $N_a-1$ shifts every group and regroups the $M_w\times M_w$ tiles of the row-and-column weight masks over the whole layer. Re-selected under the new tiling, the masks drop weights that were in use and reactivate weights that had been pruned, with their stale frozen values. 

\section{\uppercase{Discussion and Conclusions}}
\label{sec:discussion}

\textbf{Removing dormant units makes width affordable.} Only about half of the hidden units of a wide TD3 agent, and of the second-layer units of the standard one, end training active, and $N{:}M$ weight sparsity from the start keeps more activations positive but leaves about as many units dormant. Instead of reviving dormant units to regain expressivity, we leave them out of the computation. $N{:}M$ neuron masks exploit this at a small cost in the selection. The software accelerator turns this into wall-clock time on a single CPU core, and weight masks add up to \pn{speed}{wH1024n8w1B256}{wgain}$\times$ on large blocks.

\textbf{What wide sparse networks buy, and which one to use.} At the same batch size and about the same training time as dense H256, H512 $4{:}8$/$4{:}8$w trains with half the parameters of dense H256 and reaches its return or more on four of six tasks. The growing networks behave alike: they lose no return significantly on four of six tasks and become faster than dense training as training progresses. What sparsity buys today is cost: dormant units are not computed, and the width of a network no longer sets the cost of training it, so wider networks, which can learn better with suitable regularization~\cite{nauman2024bro,lee2025simba}, become affordable to study on a regular CPU. We did not study how to train these wider networks better; we only show that they can be trained on a regular CPU at the speed of narrow dense ones, which makes such studies, and new algorithms for them, affordable. On hardware that executes $N{:}M$ products natively, the same networks could train faster than dense ones. On one CPU core, we therefore recommend dense H256 at $B=64$ when only speed matters, H512 $4{:}8$/$4{:}8$w when a wider network should cost no more than the narrow one, and growing sparsity for long runs, where its speedup grows, most clearly on Humanoid, where it trains faster and reaches a higher mean return than dense training.

\textbf{Fixed or growing sparsity.} A fixed level is set once and costs the same from the first update. Growing sparsity sets the level per layer during training, but needs a threshold, a start and a spacing of the cuts. It ends with networks that train 12--37\,\% of the dense parameters, and its speed grows with the length of training, but it pays for the dense start in the first million steps.

\textbf{What a hardware accelerator could add.} The software kernels gain from weight masks only where the products dominate and only at low density: $4{:}8$ weights, which halve the trained parameters, run only about as fast as dense MKL. Sparse tensor cores double the peak throughput of $2{:}4$ products~\cite{mishra2021accelerating}, proposed CPU matrix-engine extensions reach 3.7 times for $1{:}4$ in simulation~\cite{jeong2023vegeta}, and accelerator designs exploit structured activation sparsity as well~\cite{liu2022s2ta}. A hardware unit that implements our packed row and column streams and the compact block layout could therefore turn the $4{:}8$ weights of H512 into a twofold saving in its block products, which the software cannot deliver. The $2{:}8$ weights of the growing scheme, which a software gather barely accelerates in blocks of a few hundred units, would gain as well. We expect larger speedups from it, but this remains to be shown; implementing the scheme in hardware is our next step.

\textbf{Scope and limitations.} This paper is about execution speed. Units and weights are selected by simple deterministic rules (top-$N$ mean activation, magnitude, and a contribution threshold for the growing scheme), refreshed on one schedule, and all hyperparameters except the batch size are those of dense TD3; we did not search systematically for better selection criteria, schedules or per-layer sparsity, which is the subject of future work. Growing sparsity was evaluated at two widths with one threshold each, for 2M steps and against the dense reference at $B=64$. The returns show that the speedup does not require giving up learning on most tasks, not that the configuration is optimal: H512 $4{:}8$/$4{:}8$w B64 loses 9 and 17\,\% on HalfCheetah and Hopper. Sokar's threshold is relative to the layer mean, and dead units are counted on 256 replay states. Activity differs strongly between layers, which the fixed uniform $N{:}M$ masks ignore; growing sparsity adapts the level per layer. We accelerate single-threaded FP32 training on one x86 core with AVX2; GPUs were not evaluated. TD3 is the only algorithm we measured, but SAC has the same structure.

\textbf{Conclusion.} Dormant units appear in dense and in $N{:}M$ weight-sparse TD3 alike, so we remove them from the computation instead of reviving them. With $N{:}M$ neuron masks and transposable weight masks, a network costs on one CPU core what a dense network of its live width costs: H512 with $4{:}8$ neurons and $4{:}8$ weights trains half the parameters of dense H256 within 13\,\% of its time at equal batch size and matches its return on four of six tasks, and H2048 with $2{:}8$ neurons and $1{:}8$ weights updates 35.3 times faster than dense H2048. Growing the sparsity from a dense start yields networks with 12--37\,\% of the dense parameters that lose no return significantly on four of six tasks and train on average 1.08 and 1.17 times as fast as dense TD3 in their second million steps. A cut-stable block layout, which avoids the perturbation of every cut, and the hardware accelerator are our next steps.

\section*{\uppercase{Acknowledgements}}
Parts of this work were supported by the project EFBL, funded by the Bavarian State Ministry for Science and the Arts, and by the High-Tech Agenda of Bavaria.

The text of this paper was drafted with the large language model Claude~\cite{anthropic2026claude} under the direction of the authors, who revised it. The authors checked all results and the text and take full responsibility for the content.

\bibliographystyle{styles/scitepress/apalike}
{\small
\bibliography{ICAART2027_revision2}}

@article{mishra2021accelerating,
  title   = {Accelerating sparse deep neural networks},
  author  = {Mishra, Asit and Latorre, Jorge Albericio and Pool, Jeff and Stosic, Darko and Stosic, Dusan and Venkatesh, Ganesh and Yu, Chong and Micikevicius, Paulius},
  journal = {arXiv preprint arXiv:2104.08378},
  year    = {2021}
}

@inproceedings{zhang2023bi,
  title     = {Bi-directional Masks for Efficient {N:M} Sparse Training},
  author    = {Zhang, Yuxin and Luo, Yiting and Lin, Mingbao and Zhong, Yunshan and Xie, Jingjing and Chao, Fei and Ji, Rongrong},
  booktitle = {Proceedings of the 40th International Conference on Machine Learning (ICML)},
  volume    = {202},
  pages     = {41488--41497},
  publisher = {PMLR},
  year      = {2023}
}

@inproceedings{sokar2021dynamic,
  title     = {Dynamic Sparse Training for Deep Reinforcement Learning},
  author    = {Sokar, Ghada and Mocanu, Elena and Mocanu, Decebal Constantin and Pechenizkiy, Mykola and Stone, Peter},
  booktitle = {Proceedings of the Thirty-First International Joint Conference on Artificial Intelligence ({IJCAI})},
  pages     = {3437--3443},
  year      = {2022}
}

@inproceedings{tan2022rlx2,
  title     = {{RLx2}: Training a Sparse Deep Reinforcement Learning Model from Scratch},
  author    = {Tan, Yiqin and Hu, Pihe and Pan, Ling and Huang, Jiatai and Huang, Longbo},
  booktitle = {International Conference on Learning Representations ({ICLR})},
  year      = {2023}
}

@inproceedings{graesser2022state,
  title     = {The State of Sparse Training in Deep Reinforcement Learning},
  author    = {Graesser, Laura and Evci, Utku and Elsen, Erich and Castro, Pablo Samuel},
  booktitle = {Proceedings of the 39th International Conference on Machine Learning (ICML)},
  volume    = {162},
  pages     = {7766--7792},
  publisher = {PMLR},
  year      = {2022}
}

@inproceedings{sokar2023dormant,
  title     = {The Dormant Neuron Phenomenon in Deep Reinforcement Learning},
  author    = {Sokar, Ghada and Agarwal, Rishabh and Castro, Pablo Samuel and Evci, Utku},
  booktitle = {Proceedings of the 40th International Conference on Machine Learning (ICML)},
  volume    = {202},
  pages     = {32145--32168},
  publisher = {PMLR},
  year      = {2023}
}

@inproceedings{mujoco,
  author    = {Todorov, Emanuel and Erez, Tom and Tassa, Yuval},
  title     = {{MuJoCo}: A physics engine for model-based control},
  booktitle = {2012 IEEE/RSJ International Conference on Intelligent Robots and Systems (IROS)},
  pages     = {5026--5033},
  publisher = {IEEE},
  year      = {2012},
  doi       = {10.1109/IROS.2012.6386109}
}

@inproceedings{Kingma2014AdamAM,
  title     = {Adam: A Method for Stochastic Optimization},
  author    = {Kingma, Diederik P. and Ba, Jimmy},
  booktitle = {International Conference on Learning Representations ({ICLR})},
  year      = {2015}
}

@inproceedings{vrce2026rnmtd3,
  title     = {{RNM-TD3}: {N:M} Semi-Structured Sparse Reinforcement Learning from Scratch},
  author    = {Vrce, Isam and Kassler, Andreas and Aydos, G{\"o}k{\c{c}}e},
  booktitle = {Proceedings of the 18th International Conference on Agents and Artificial Intelligence ({ICAART})},
  volume    = {3},
  pages     = {2105--2114},
  publisher = {SciTePress},
  year      = {2026},
  doi       = {10.5220/0014489400004052}
}

@inproceedings{fujimoto2018addressing,
  title     = {Addressing Function Approximation Error in Actor-Critic Methods},
  author    = {Fujimoto, Scott and van Hoof, Herke and Meger, David},
  booktitle = {Proceedings of the 35th International Conference on Machine Learning (ICML)},
  volume    = {80},
  pages     = {1587--1596},
  publisher = {PMLR},
  year      = {2018}
}

@inproceedings{haarnoja2018soft,
  title     = {Soft Actor-Critic: Off-Policy Maximum Entropy Deep Reinforcement Learning with a Stochastic Actor},
  author    = {Haarnoja, Tuomas and Zhou, Aurick and Abbeel, Pieter and Levine, Sergey},
  booktitle = {Proceedings of the 35th International Conference on Machine Learning (ICML)},
  volume    = {80},
  pages     = {1861--1870},
  publisher = {PMLR},
  year      = {2018}
}

@inproceedings{hubara2021accelerated,
  title     = {Accelerated Sparse Neural Training: A Provable and Efficient Method to Find {N:M} Transposable Masks},
  author    = {Hubara, Itay and Chmiel, Brian and Island, Moshe and Banner, Ron and Naor, Joseph and Soudry, Daniel},
  booktitle = {Advances in Neural Information Processing Systems (NeurIPS)},
  volume    = {34},
  pages     = {21099--21111},
  year      = {2021}
}

@inproceedings{hu2024accelerating,
  title     = {Accelerating {Transformer} Pre-training with 2:4 Sparsity},
  author    = {Hu, Yuezhou and Zhao, Kang and Huang, Weiyu and Chen, Jianfei and Zhu, Jun},
  booktitle = {Proceedings of the 41st International Conference on Machine Learning (ICML)},
  volume    = {235},
  pages     = {19531--19543},
  publisher = {PMLR},
  year      = {2024}
}

@inproceedings{gale2020sparse,
  title     = {Sparse {GPU} Kernels for Deep Learning},
  author    = {Gale, Trevor and Zaharia, Matei and Young, Cliff and Elsen, Erich},
  booktitle = {SC20: International Conference for High Performance Computing, Networking, Storage and Analysis},
  pages     = {1--14},
  year      = {2020}
}

@article{dohare2024loss,
  title   = {Loss of plasticity in deep continual learning},
  author  = {Dohare, Shibhansh and Hernandez-Garcia, J. Fernando and Lan, Qingfeng and Rahman, Parash and Mahmood, A. Rupam and Sutton, Richard S.},
  journal = {Nature},
  volume  = {632},
  number  = {8026},
  pages   = {768--774},
  year    = {2024},
  doi     = {10.1038/s41586-024-07711-7}
}

@inproceedings{grooten2023automatic,
  title     = {Automatic Noise Filtering with Dynamic Sparse Training in Deep Reinforcement Learning},
  author    = {Grooten, Bram and Sokar, Ghada and Dohare, Shibhansh and Mocanu, Elena and Taylor, Matthew E. and Pechenizkiy, Mykola and Mocanu, Decebal Constantin},
  booktitle = {Proceedings of the 22nd International Conference on Autonomous Agents and Multiagent Systems ({AAMAS})},
  pages     = {1932--1941},
  year      = {2023}
}

@inproceedings{paszke2019pytorch,
  title     = {{PyTorch}: An Imperative Style, High-Performance Deep Learning Library},
  author    = {Paszke, Adam and Gross, Sam and Massa, Francisco and Lerer, Adam and Bradbury, James and Chanan, Gregory and others},
  booktitle = {Advances in Neural Information Processing Systems (NeurIPS)},
  volume    = {32},
  year      = {2019}
}

@inproceedings{liu2023deja,
  title     = {{Deja Vu}: Contextual Sparsity for Efficient {LLMs} at Inference Time},
  author    = {Liu, Zichang and Wang, Jue and Dao, Tri and Zhou, Tianyi and Yuan, Binhang and Song, Zhao and Shrivastava, Anshumali and Zhang, Ce and Tian, Yuandong and R{\'e}, Christopher and Chen, Beidi},
  booktitle = {Proceedings of the 40th International Conference on Machine Learning (ICML)},
  volume    = {202},
  pages     = {22137--22176},
  publisher = {PMLR},
  year      = {2023}
}

@inproceedings{obandoceron2024pruned,
  title     = {In value-based deep reinforcement learning, a pruned network is a good network},
  author    = {{Obando Ceron}, Johan Samir and Courville, Aaron and Castro, Pablo Samuel},
  booktitle = {Proceedings of the 41st International Conference on Machine Learning (ICML)},
  volume    = {235},
  pages     = {38495--38519},
  publisher = {PMLR},
  year      = {2024},
  url       = {https://proceedings.mlr.press/v235/obando-ceron24a.html}
}

@inproceedings{nikishin2022primacy,
  title     = {The Primacy Bias in Deep Reinforcement Learning},
  author    = {Nikishin, Evgenii and Schwarzer, Max and D'Oro, Pierluca and Bacon, Pierre-Luc and Courville, Aaron},
  booktitle = {Proceedings of the 39th International Conference on Machine Learning (ICML)},
  volume    = {162},
  pages     = {16828--16847},
  publisher = {PMLR},
  year      = {2022}
}

@inproceedings{lyle2022capacity,
  title     = {Understanding and Preventing Capacity Loss in Reinforcement Learning},
  author    = {Lyle, Clare and Rowland, Mark and Dabney, Will},
  booktitle = {International Conference on Learning Representations (ICLR)},
  year      = {2022}
}

@inproceedings{nauman2024bro,
  title     = {Bigger, Regularized, Optimistic: Scaling for Compute and Sample Efficient Continuous Control},
  author    = {Nauman, Michal and Ostaszewski, Mateusz and Jankowski, Krzysztof and Mi{\l}o{\'s}, Piotr and Cygan, Marek},
  booktitle = {Advances in Neural Information Processing Systems (NeurIPS)},
  volume    = {37},
  pages     = {113038--113071},
  year      = {2024}
}

@inproceedings{lee2025simba,
  title     = {{SimBa}: Simplicity Bias for Scaling Up Parameters in Deep Reinforcement Learning},
  author    = {Lee, Hojoon and Hwang, Dongyoon and Kim, Donghu and Kim, Hyunseung and Tai, Jun Jet and Subramanian, Kaushik and Wurman, Peter R. and Choo, Jaegul and Stone, Peter and Seno, Takuma},
  booktitle = {International Conference on Learning Representations (ICLR)},
  year      = {2025}
}

@inproceedings{chen2020slide,
  title     = {{SLIDE}: In Defense of Smart Algorithms over Hardware Acceleration for Large-Scale Deep Learning Systems},
  author    = {Chen, Beidi and Medini, Tharun and Farwell, James and Gobriel, Sameh and Tai, Charlie and Shrivastava, Anshumali},
  booktitle = {Proceedings of Machine Learning and Systems (MLSys)},
  volume    = {2},
  pages     = {291--306},
  year      = {2020}
}

@inproceedings{nikdan2023sparseprop,
  author    = {Nikdan, Mahdi and Pegolotti, Tommaso and Iofinova, Eugenia and Kurtic, Eldar and Alistarh, Dan},
  title     = {{SparseProp}: Efficient Sparse Backpropagation for Faster Training of Neural Networks at the Edge},
  booktitle = {Proceedings of the 40th International Conference on Machine Learning (ICML)},
  volume    = {202},
  pages     = {26215--26227},
  publisher = {PMLR},
  year      = {2023}
}

@inproceedings{liu2022s2ta,
  title     = {{S2TA}: Exploiting Structured Sparsity for Energy-Efficient Mobile {CNN} Acceleration},
  author    = {Liu, Zhi-Gang and Whatmough, Paul N. and Zhu, Yuhao and Mattina, Matthew},
  booktitle = {2022 IEEE International Symposium on High-Performance Computer Architecture (HPCA)},
  pages     = {573--586},
  publisher = {IEEE},
  year      = {2022},
  doi       = {10.1109/HPCA53966.2022.00049}
}

@inproceedings{haziza2025activation,
  title     = {Accelerating {Transformer} Inference and Training with 2:4 Activation Sparsity},
  author    = {Haziza, Daniel and Chou, Timothy and Choudhary, Dhruv and Wehrstedt, Luca and Massa, Francisco and Yu, Jiecao and Jeong, Geonhwa and Rao, Supriya and Labatut, Patrick and Cai, Jesse},
  booktitle = {ICLR 2025 Workshop on Sparsity in {LLMs} ({SLLM})},
  year      = {2025},
  note      = {arXiv:2503.16672}
}

@inproceedings{li2023lazy,
  title     = {The Lazy Neuron Phenomenon: On Emergence of Activation Sparsity in {Transformers}},
  author    = {Li, Zonglin and You, Chong and Bhojanapalli, Srinadh and Li, Daliang and Rawat, Ankit Singh and Reddi, Sashank J. and Ye, Ke and Chern, Felix and Yu, Felix and Guo, Ruiqi and Kumar, Sanjiv},
  booktitle = {International Conference on Learning Representations (ICLR)},
  year      = {2023}
}

@inproceedings{mirzadeh2024relu,
  title     = {{ReLU} Strikes Back: Exploiting Activation Sparsity in Large Language Models},
  author    = {Mirzadeh, Iman and Alizadeh-Vahid, Keivan and Mehta, Sachin and del Mundo, Carlo C. and Tuzel, Oncel and Samei, Golnoosh and Rastegari, Mohammad and Farajtabar, Mehrdad},
  booktitle = {International Conference on Learning Representations (ICLR)},
  year      = {2024}
}

@inproceedings{golubeva2021wider,
  title     = {Are wider nets better given the same number of parameters?},
  author    = {Golubeva, Anna and Neyshabur, Behnam and Gur-Ari, Guy},
  booktitle = {International Conference on Learning Representations (ICLR)},
  year      = {2021}
}

@inproceedings{liu2025neuroplastic,
  title     = {Neuroplastic Expansion in Deep Reinforcement Learning},
  author    = {Liu, Jiashun and {Obando Ceron}, Johan S. and Courville, Aaron and Pan, Ling},
  booktitle = {International Conference on Learning Representations (ICLR)},
  year      = {2025}
}

@inproceedings{ma2025network,
  title     = {Network Sparsity Unlocks the Scaling Potential of Deep Reinforcement Learning},
  author    = {Ma, Guozheng and Li, Lu and Wang, Zilin and Shen, Li and Bacon, Pierre-Luc and Tao, Dacheng},
  booktitle = {Proceedings of the 42nd International Conference on Machine Learning (ICML)},
  volume    = {267},
  pages     = {42009--42029},
  publisher = {PMLR},
  year      = {2025}
}

@inproceedings{jeong2023vegeta,
  title     = {{VEGETA}: Vertically-Integrated Extensions for Sparse/Dense {GEMM} Tile Acceleration on {CPUs}},
  author    = {Jeong, Geonhwa and Damani, Sana and Bambhaniya, Abhimanyu Rajeshkumar and Qin, Eric and Hughes, Christopher J. and Subramoney, Sreenivas and Kim, Hyesoon and Krishna, Tushar},
  booktitle = {2023 IEEE International Symposium on High-Performance Computer Architecture (HPCA)},
  pages     = {259--272},
  publisher = {IEEE},
  year      = {2023},
  doi       = {10.1109/HPCA56546.2023.10071058}
}

@article{fang2024sat,
  title     = {Efficient {N:M} Sparse {DNN} Training Using Algorithm, Architecture, and Dataflow Co-Design},
  author    = {Fang, Chao and Sun, Wei and Zhou, Aojun and Wang, Zhongfeng},
  journal   = {IEEE Transactions on Computer-Aided Design of Integrated Circuits and Systems},
  volume    = {43},
  number    = {2},
  pages     = {506--519},
  year      = {2024},
  doi       = {10.1109/TCAD.2023.3317789}
}

@article{zhu2017prune,
  author  = {Zhu, Michael and Gupta, Suyog},
  title   = {To Prune, or Not to Prune: Exploring the Efficacy of Pruning for Model Compression},
  journal = {arXiv preprint arXiv:1710.01878},
  year    = {2017}
}

@inproceedings{ma2024revisiting,
  title     = {Revisiting Plasticity in Visual Reinforcement Learning: Data, Modules and Training Stages},
  author    = {Ma, Guozheng and Li, Lu and Zhang, Sen and Liu, Zixuan and Wang, Zhen and Chen, Yixin and Shen, Li and Wang, Xueqian and Tao, Dacheng},
  booktitle = {International Conference on Learning Representations (ICLR)},
  year      = {2024}
}

@misc{anthropic2026claude,
  author       = {{Anthropic}},
  title        = {Claude},
  year         = {2026},
  howpublished = {Large language model, https://www.anthropic.com/claude, used through Claude Code}
}

\end{document}